%% file: main.tex
\pdfoutput=1
\documentclass[twoside,11pt]{article}

\usepackage{amsmath}
\usepackage{amsthm}
\usepackage[preprint]{jmlr2e}

\usepackage[T1]{fontenc}
\usepackage{lmodern}
\usepackage{microtype}
\usepackage{booktabs}
\usepackage{array}

\input{macros}

\hypersetup{pdftitle={The Price of Exact Shapley Values: Lower Bounds by Interaction Order, Deterministic Rules, and ArraySHAP},
  pdfauthor={Gonzalo Uribarri and Antonis Matakos}}

\jmlrheading{}{2026}{1--\pageref{LastPage}}{}{}{}{Gonzalo Uribarri and Antonis Matakos}
\ShortHeadings{The Price of Exact Shapley Values}{Uribarri and Matakos}
\firstpageno{1}

\begin{document}

\title{The Price of Exact Shapley Values:\\
Lower Bounds by Interaction Order,\\
Deterministic Rules, and ArraySHAP}

\author{\name Gonzalo Uribarri \email gonzalo.uribarri@dsv.su.se \\
       \addr MIDAS, Department of Computer and Systems Sciences\\
       Stockholm University\\
       Sweden
       \AND
       \name Antonis Matakos \email antonis.matakos@dsv.su.se \\
       \addr MIDAS, Department of Computer and Systems Sciences\\
       Stockholm University\\
       Sweden}

\editor{}

\maketitle

\begin{abstract}%
Shapley values explain a prediction by giving each feature its share, but exact values take the
model's output on all $2^n$ coalitions of $n$ features. Far fewer suffice when only small groups of
features interact, as in shallow boosted trees. We determine how few. For every method that sees the
model through coalition values, even an adaptive one, exact Shapley values need about $n^2/2$
evaluations when at most three features interact and $n^2$ when at most four; exact pairwise
interaction indices cost what values cost one order higher. Closed-form rules on the coalitions with
few features present or few absent attain these bounds within a factor $1+O(1/n)$. Adding one
orthogonal array, a fixed table of balanced coalitions, gives ArraySHAP, deterministic and exact
when at most four features interact. When larger groups interact, its squared error at equal cost was
2.8 to over 3,000 times smaller than for the best of 13 sampling and regression estimators in all
32 tabular settings, up to 101 features, and 6.7 and 2.0 times smaller for a text and an image
classifier. The same evaluations give pair interaction indices with 8 to 740 times smaller squared
error than shapiq's best estimator. Open-source code is available.
\end{abstract}


\input{sections/01_introduction}
\input{sections/02_games}
\input{sections/03_cost}
\input{sections/04_endlayer}
\input{sections/05_hybrid}
\input{sections/06_interactions}
\input{sections/07_accuracy}
\input{sections/08_choosing}
\input{sections/09_related}
\input{sections/10_conclusion}

\vskip 0pt plus 6\baselineskip\penalty-200\vskip 0pt plus -6\baselineskip
\acks{\textbf{Use of AI tools.} The authors used Claude (Anthropic), a large language model, throughout
this work: to help develop and check proofs, to help write the code, and to help write the
manuscript. The authors take full responsibility for the content of this work.}

\appendix
\input{appendix/appendix}

\input{references}
\end{document}

%% file: sections/01_introduction.tex
\section{Introduction}\label{sec:intro}

\subsection{One Explanation and What It Costs}\label{sec:intro-example}

\begin{figure}[!t]
\centering
\includegraphics[width=\linewidth]{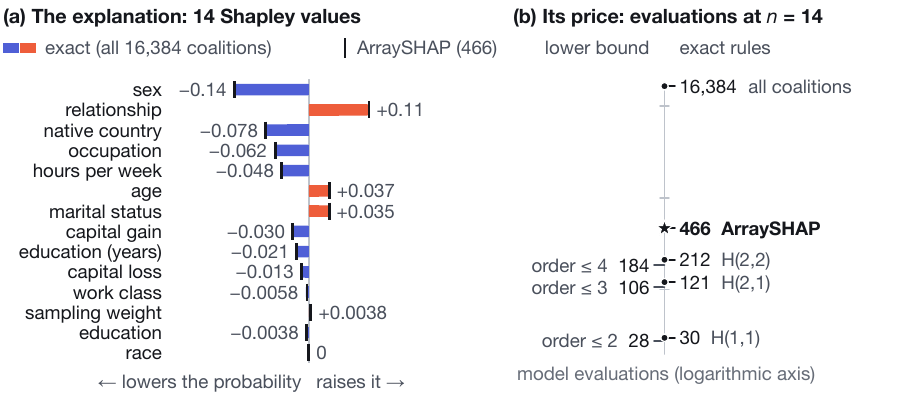}
\caption{One explanation and its price (the running example's network, one person).
(a)~Exact Shapley values from all 16,384 coalitions (bars) and ArraySHAP's values from 466
(ticks) agree within about 2\%, top five in order. (b)~Evaluations (logarithmic axis): the lower
bounds for exactness (Section~\ref{sec:cost}) when at most two, three or four features interact
(order ${\le}\,2$,~3,~4), the end-layer rules $H(a,b)$, exact there from coalitions with few features
present or absent (Section~\ref{sec:endlayer}), ArraySHAP (Section~\ref{sec:hybrid}) and all
coalitions.}
\label{fig:price}
\end{figure}

Consider a neural network trained on the Adult census data. For one person it predicts a
probability of 0.016 of an income above \$50{,}000, where the average prediction is 0.232. Which
of the 14 features pull this prediction down, and by how much? The Shapley value
\citep{shapley1953}, on which SHAP explanations rest \citep{lundberg2017}, answers with a weighted
average. For each feature we take the change in the model's output when that feature joins a
coalition of the other features, and we average this change over all such coalitions, with weights
that depend only on the size of the coalition. To give a coalition a value, we average the model's
output over 20 \emph{background rows}, which are other people in the data, taking the coalition's
features from the person and the remaining features from each background row in turn. The values
of all coalitions for one explanation form its \emph{game}. In this example we evaluated all
$2^{14}=16{,}384$ coalitions, so the exact answer is known (Figure~\ref{fig:price}a), and every
error we report for it is measured rather than estimated. With 101 features there would be
$2.5\cdot10^{30}$ coalitions, and any practical method can evaluate only a few of them.

How many coalitions must a method evaluate? For an arbitrary model, all of them. A group of
features, however, interacts only when together they add something to the output that no smaller
part of the group adds, and in many models only small groups do. We call the size of the largest
interacting group the model's \emph{interaction order}. Boosted trees of depth~$d$, for instance,
have order at most~$d$ when we explain their output before the link function, which for a
classifier is the log-odds and not the probability (Section~\ref{sec:order}). If the order is at
most~$t$, how many coalitions must a method evaluate to return exact Shapley values, and which
methods need no more than that? We ask this question for methods that see the model only through
the values of coalitions.

The answer is a short ladder (Table~\ref{tab:ledger}). When the order is two, exact Shapley values
need $2n$ evaluations, a classical fact from experimental design. They need about $n^2/2$ when the
order is three, and about $n^2$ when it is four. These counts hold even for a method that chooses
each coalition after seeing the values of the earlier ones (Section~\ref{sec:cost},
Theorem~\ref{thm:cost}). Exact pairwise interaction indices sit one rung higher
(Theorem~\ref{thm:intercost}). Rules with closed-form weights that read only the \emph{end
layers}, that is, the coalitions with few features present or few absent, pay these prices up to a
factor that tends to one (Section~\ref{sec:endlayer}).

\input{tables/01_ledger}

Our network is not that simple, since groups of up to ten of its features interact. For models
like this one our rule, \emph{ArraySHAP}, adds to the end layers one fixed table of coalitions
taken from experimental design, an orthogonal array (Section~\ref{sec:hybrid}). ArraySHAP remains
exact on order four, and the array makes it more accurate when larger groups interact. Over the 30
persons we explained on this network, the median relative error\footnote{The length of the error
vector divided by that of the vector of exact values (Section~\ref{sec:eval-protocol}).} was 20\%
for $H(2,2)$, which reads the same end layers, and 2.4\% for ArraySHAP (Table~\ref{tab:boundary}).
For the person of Figure~\ref{fig:price}, ArraySHAP came within about 2\% with 466 evaluations and
kept the top five features in order, and the check of Section~\ref{sec:int-pairs} showed that
larger groups interact. On depth-four boosted trees fitted to the same data, which have order at
most four, its values were exact for all 30 persons, as Theorem~\ref{thm:oa} guarantees.

\subsection{When High Accuracy Pays}\label{sec:intro-pays}

High accuracy pays first when the game is fixed. On every model of order at most~$t$, a rule exact
on order~$t$ returns the exact Shapley values of the game that the user defines, and if that game does not
change, the estimator is the explanation's only source of error. The game stays the same when the
background rows are chosen once and kept, or when features are removed in a deterministic way, as
when we blur an image region or delete a sentence. On such games, for a text and an image
classifier, ArraySHAP was more accurate than the best of 13 estimators at its budget
(Section~\ref{sec:media-game}). High accuracy also pays for interaction indices, which come from the
same evaluations (Section~\ref{sec:int-pairs}).

\input{tables/01_boundary}

For a rough estimate, however, with a relative error of about 10\%, sampling and regression
estimators reached the target with no more evaluations than the rules in 54 of 58 tabular settings
(all 40 tree settings and the 18 black-box ones in which larger groups interact), and in most tree
settings they did so down to 1\% (Section~\ref{sec:eval-target}).
A sampled background makes the game depend on the sample, and the predictions already made can
estimate the resulting standard error (Section~\ref{sec:exact}).

\subsection{Contributions, and What Is Not New}\label{sec:intro-new}

{\setlength{\topsep}{3pt}\setlength{\partopsep}{0pt}\setlength{\parskip}{0pt}%
\begin{enumerate}\setlength{\itemsep}{1pt}\setlength{\parsep}{0pt}
\item \emph{The price of exactness (Section~\ref{sec:cost}).} We prove how many coalition values any
  method needs for exact Shapley values when at most $t$ features interact. The answer is $2n$ for
  $t=2$, a classical result, about $n^2/2$ for $t=3$, and about $n^2$ for $t=4$
  (Theorem~\ref{thm:cost}). The bound also holds for methods that adapt their choices to the values they have seen, and for
  randomised methods with zero error, so no later method of this kind can be cheaper. Exact
  interaction indices follow the same ladder, one rung higher for each further feature in the group
  (Theorem~\ref{thm:intercost}).
\item \emph{Rules that pay this price and no more (Section~\ref{sec:endlayer}).} The end-layer
  rules $H(a,b)$ are explicit weighted sums over the coalitions with at most $a$ features present
  or at most $b$ absent. Each of them is exact on order $a+b$. When $a$ and $b$ are as equal as
  possible, its cost is within a factor $1+O(1/n)$ of the bound, so the bounds are tight to leading
  order, and on every other model its error is known in closed form (Theorems~\ref{thm:endlayer}
  and~\ref{thm:beyond}). After the shift of Section~\ref{sec:hyb-shift}, which makes the values add
  up, each rule is a least-squares regression of order $a+b$ on its coalitions
  (Proposition~\ref{prop:regression}).
\item \emph{ArraySHAP (Section~\ref{sec:hybrid})}, the method we recommend. It adds to the end
  layers one orthogonal array that all features share, and it shifts its values so that they add up
  to the prediction minus the average prediction, as exact values do. It is deterministic and needs
  no sampling, no regression fit and no tuning. It is exact on every model in which no group of more
  than four features interacts, which we call its class, and on every other model its error splits
  into two parts that we characterise (Theorem~\ref{thm:oa}). Along the way we find that the
  fractional-factorial rule of \citet{zhou2026}, FFD-RD, is Simpson's rule of numerical integration
  with a separate array for each feature.
\item \emph{Interactions from the same evaluations (Section~\ref{sec:interactions},
  Appendix~\ref{sec:media-cards}).} With no further evaluation, each value splits into what the
  feature does alone, in pairs and in larger groups, and the pair interaction indices are exact on
  order three (Propositions~\ref{prop:split} and~\ref{prop:pairs}). In addition, a check, when it
  fires, proves that a group of five or more features interacts (Section~\ref{sec:int-pairs}).
\item \emph{Evidence with exact ground truth (Section~\ref{sec:eval},
  Appendix~\ref{appx:experiments}).}
  We compare the rules with 13 estimators against exactly known values, on tree ensembles,
  networks, kernel machines and nearest-neighbour models with 12 to 101 features, on text and image
  models, and on synthetic games of controlled interaction order (Section~\ref{sec:eval-limits}).
  At equal cost, ArraySHAP's squared error was 2.8 to over 3{,}000 times smaller than that of the
  best of these estimators in all 32 tabular settings in which larger groups interact, and 6.7 and
  2.0 times smaller on the text and the image classifier. Its pair index (Section~\ref{sec:int-pairs})
  had a squared error 8 to 740 times smaller than that of the best estimator of shapiq
  \citep{shapiq2024}. The experiments also show where the advantage ends: at rough accuracy, where
  sampling is as cheap, and on games dominated by very large groups.
\end{enumerate}}
We have implemented all the rules in the open-source Python library shapcub
(Section~\ref{sec:choose}).

Several of these pieces are known, and we credit each again where we use it. The bound $2n$ for
order two is the classical minimum size of designs of resolution~IV, and the bound $n^2-n+2$ for
pairs on order three is Webb's bound for resolution~VI \citep{webb1968,margolin1969b}. It is
also known that adaptivity does not help on linear problems \citep{traub1988}.
$H(1,1)$ is the identity behind paired sampling \citep{deng1994,plischke2021,mayer2025}, the view
of the Shapley value as an integral is due to \citet{owen1972}, and \citet{zhou2026} proved that
FFD-RD is exact on order four. Paired kADD-SHAP on the coalitions of $H(1,1)$ and $H(2,2)$ is
exact on the rules' class \citep{pelegrina2023,fumagalli2026odd}, and
Section~\ref{sec:end-regression} shows when it coincides with the shifted rule itself. The shift,
finally, is the additive efficient normalisation of game theory, and Section~\ref{sec:hyb-shift}
gives its credits.

The paper is organised as follows. Section~\ref{sec:games} gives the background, and
Sections~\ref{sec:cost} to~\ref{sec:interactions} hold our four results: the lower bounds, the
exact rules for low interaction orders, the rule for an unknown or higher order, and the
interactions that come from the same evaluations. Each of these sections says in plain words what
its theorems mean and why they matter, and a reader can skip the formal statements.
Section~\ref{sec:eval} holds all the evidence, Section~\ref{sec:choose} turns it into a choice of
method, Section~\ref{sec:related} relates our results to earlier work, and
Section~\ref{sec:limitations} collects the limitations and concludes. A reader who wants only the
method and the evidence can read Algorithm~\ref{alg:hybrid}, Figure~\ref{fig:glance},
Table~\ref{tab:headline}, Sections~\ref{sec:eval} and~\ref{sec:choose}, and two appendices: the
worked examples (Appendix~\ref{sec:media-cards}) and the experimental protocol with the numbers of
every setting (Appendix~\ref{appx:experiments}). We prove every theorem and proposition in the
appendices, and we have also checked each of them by computation, mostly in exact arithmetic
(Appendix~\ref{appx:guide-checks}).

%% file: tables/01_ledger.tex
\begin{table}[!t]
\centering\small
\setlength{\tabcolsep}{4pt}
\begin{tabular*}{\linewidth}{@{\extracolsep{\fill}}l c l r r r@{}}
\toprule
 & exact & & \multicolumn{3}{c}{evaluations} \\ \cmidrule(l){4-6}
 & to order & status & $n=14$ & $n=30$ & $n=101$ \\
\midrule
\multicolumn{6}{@{}l}{\emph{Lower bound for exact Shapley values (Section~\ref{sec:cost-values}, Theorem~\ref{thm:cost})}}\\
\quad order 2 & -- & classical & 28 & 60 & 202 \\
\quad order 3 & -- & \textbf{new} & 106 & 466 & 5{,}152 \\
\quad order 4 & -- & \textbf{new} & 184 & 872 & 10{,}102 \\
\quad order 5 & -- & \textbf{new} & 470 & 4{,}526 & 171{,}802 \\
\multicolumn{6}{@{}l}{\emph{Lower bound for exact pair indices (Section~\ref{sec:cost-inter}, Theorem~\ref{thm:intercost})}}\\
\quad order 3$^\dagger$ & -- & classical & 184 & 872 & 10{,}102 \\
\quad order 4 & -- & \textbf{new} & 470 & 4{,}526 & 171{,}802 \\
\midrule
\multicolumn{6}{@{}l}{\emph{Rules on the end layers, exact for low orders (Section~\ref{sec:endlayer}; kADD-SHAP: Section~\ref{sec:end-regression})}}\\
\quad $H(1,1)$ & 2 & classical & 30 & 62 & 204 \\
\quad $H(2,1)$ & 3 & \textbf{new} & 121 & 497 & 5{,}254 \\
\quad $H(2,2)$ & 4 & \textbf{new} & 212 & 932 & 10{,}304 \\
\quad $H(3,2)$ & 5 & \textbf{new} & 576 & 4{,}992 & 176{,}954$^\ast$ \\
\quad paired kADD-SHAP, same coalitions & 2; 4 & published & 30; 212 & 62; 932 & 204; 10{,}304 \\
\multicolumn{6}{@{}l}{\emph{Rules with an orthogonal array (Section~\ref{sec:hybrid})}}\\
\quad Simpson rule, shared array & 4 & variant & 284 & 2{,}108 & 32{,}970 \\
\quad FFD-RD \citep{zhou2026} & 4 & published & 472--480 & 1{,}984 & 26{,}112 \\
\quad \textbf{ArraySHAP} & 4 & \textbf{new} & 466 & 2{,}978 & 43{,}070 \\
\midrule
all coalitions & every & -- & 16{,}384 & $1.1\cdot10^{9}$ & $2.5\cdot10^{30}$ \\
\bottomrule
\end{tabular*}
\par\smallskip{\raggedright\footnotesize
Exact to order: on every model of at most that order.
$^\dagger$\,Webb's bound for designs of resolution~VI \citep{webb1968}; new here as the exact minimum.
$^\ast$\,Design size, not run. Paired kADD-SHAP: orders 2 and 3 on the coalitions of $H(1,1)$ and
$H(2,2)$. FFD-RD's count at $n=14$ varies with its random arrays. In the tree and black-box settings
(a data set with a model) where larger groups interact, ArraySHAP was more accurate than $H(2,2)$,
the Simpson rule and FFD-RD at these costs (Section~\ref{sec:eval}).\par}
\caption{Results at a glance, in evaluations (one coalition value each). Top: lower
bounds, what every exact method needs at least, for Shapley values and for pair indices
(Section~\ref{sec:cost}). Below: what each rule pays, on the end layers
(Section~\ref{sec:endlayer}) or with an orthogonal array (Section~\ref{sec:hybrid}). Status:
classical, long known; published, in the work cited; variant, a
published rule that we change; \textbf{new}, first given here.}
\label{tab:ledger}
\end{table}

%% file: tables/01_boundary.tex
\begin{table}[!t]
\centering\footnotesize
\setlength{\tabcolsep}{3pt}
\begin{tabular}{@{}>{\raggedright\arraybackslash}p{4.2cm} >{\centering\arraybackslash}p{2.45cm}
  >{\centering\arraybackslash}p{1.95cm} >{\centering\arraybackslash}p{1.7cm}
  >{\centering\arraybackslash}p{2.15cm} >{\centering\arraybackslash}p{1.6cm}@{}}
\toprule
 & cost of exactness on order 4 & error when larger groups interact & pair index, same evaluations &
 zero for a feature without effect & error (\%), running example \\
\midrule
antithetic sampling & order 2 only$^c$ & variance & n.s. & \checkmark$^c$ & 16 \\
KernelSHAP; Leverage SHAP & n.s. & n.s. & n.s. & n.s. & 10; 9.6 \\
RegressionMSR; SVARM & n.s. & n.s. & n.s. & n.s. & 7.2; 15 \\
kADD-SHAP-3, paired & $n^2{+}n{+}2$ in shapiq$^a$ & as $H(2,2)^a$ & n.s. & n.s. & 20 \\
PolySHAP; OddSHAP & n.s. & n.s. & n.s. & n.s. & 10; 6.5 \\
FFD-RD \citep{zhou2026} & $\le4n^2{-}4$ & two parts$^b$ & n.s. & no$^f$ & 8.2 \\
\cmidrule{1-6}
$H(2,2)$ & $n^2{+}n{+}2$ & closed form$^d$ & order 3 & no$^f$ & 20 \\
\textbf{ArraySHAP} & $n^2{+}n{+}2$ + array & two parts$^b$ & order 3 & no$^e$ & \textbf{2.4} \\
\bottomrule
\end{tabular}
\par\smallskip{\raggedright\footnotesize
$^a$\,Paired coalitions make this fit of order three exact on order four \citep{fumagalli2026odd}. In shapiq~1.8.0 its sampler fills the coalitions of $H(2,2)$ at this budget; with the Shapley kernel and $v(\emptyset)$, $v(N)$ fitted exactly it returns the values of $H(2,2)$ after the shift (Proposition~\ref{prop:regression}), approximately with shapiq's draw-count weights (Online Appendix~2).
$^b$\,A part due to the rule's weights, in closed form, plus a part due to the array (Theorem~\ref{thm:oa}).
$^c$\,Online Appendix~1. $^d$\,Theorem~\ref{thm:beyond}. $^e$\,Only beyond order four: at most 2.7\% of the largest exact value on the tree and black-box benchmarks (Section~\ref{sec:eval-source}).
$^f$\,Zero before the shift only (Section~\ref{sec:hyb-error}).\par}
\caption{What was known about the estimators in use and what the rules of this paper add.
\checkmark: established by the result cited; no: shown false by it; n.s.: not
studied, in the estimator's paper or by us. Values after the shift that makes them add up
(Algorithm~\ref{alg:hybrid}). Last column: median relative error of 30 persons on the running
example's network, at ArraySHAP's budget (FFD-RD, $H(2,2)$: their own).}
\label{tab:boundary}
\end{table}

%% file: sections/02_games.tex
\section{Background: Explanations as Games}\label{sec:games}

This section sets out the preliminaries. In it we fix our unit of cost and the background's standard error
(Section~\ref{sec:exact}), and we recall the interaction order (Section~\ref{sec:order}) and a
feature's profile (Section~\ref{sec:area}).

\subsection{Coalitions, Value Functions and What ``Exact'' Means}\label{sec:exact}

Our unit of cost is the evaluation of one coalition. A coalition $S$ is a set of
features. To obtain its value $v(S)$, we take the features in $S$ from the instance and the others
from one background row, compute the model's output, and average this output over the $B$
background rows. This is the marginal, or interventional, imputation of KernelSHAP
\citep{lundberg2017}. The values of all $2^n$ coalitions form the game. The value $v(\emptyset)$ is the
average prediction over the background rows, and it need not be zero. One evaluation costs $B$
predictions, whatever the method. In the running example, with 20 background rows, ArraySHAP's 466
evaluations amount to 9{,}320 predictions.

By exact we mean exact for this game, the one defined by the given background rows or, for images
and text, by how a feature is removed (Section~\ref{sec:media}). Other rows define another
game. How much the sample of rows matters can be estimated at no extra cost, as we now explain.
Every rule in this paper is linear: its output is a fixed weighted sum of
coalition values. The game on $B$ rows is the mean of the $B$ games that each use one background
row, and so a linear rule applied to it returns the mean of its outputs on these one-row games.
When the rows are drawn independently, the standard deviation of these $B$ outputs, divided by
$\sqrt B$, estimates the standard error that the sample of rows adds. This estimate needs no
prediction beyond those already made (Online Appendix~1).

We use the marginal game. A conditional value function, which draws the absent features given the
present ones, can be supplied instead as the user's game. Our question, how many evaluations
exact values need, concerns value-query methods, which see the model only through coalition values.
Algorithms that read the model's structure, such as the path-based algorithms for trees
\citep{lundberg2020}, fall outside it. They give exact values for trees of any size, and this makes
trees our test bed (Section~\ref{sec:eval}).

\subsection{Interaction Order}\label{sec:order}

The interaction order counts how many features act together in a game, and it sets what
exactness costs. To define it we need the dividend of a group $T$ of features, which is what the
group adds beyond all its subgroups \citep{harsanyi1963}:
\begin{equation}\label{eq:dividend}
  m(T)=\sum_{S\subseteq T}(-1)^{\abs T-\abs S}\,v(S),\qquad\text{equivalently}\qquad
  v(S)=\sum_{T\subseteq S}m(T):
\end{equation}
in words, a coalition's value is the sum of the dividends of the groups it contains. The interaction
order of a game is the size of the largest group with a non-zero dividend
\citep[games of order at most $t$ are called $t$-additive by][]{grabisch1997}. A model built only
from pairwise products of features, for instance, has order two. Boosted trees of depth~$d$ have
order at most~$d$, provided that the output we explain is the sum of their leaf values, taken
before any link function, and that the game is the marginal one of Section~\ref{sec:exact}. To see
why, fix one background row. Whether the input built from the instance and that row reaches a given
leaf depends only on which of the at most $d$ features on the leaf's path are in $S$. Each leaf
therefore adds dividends only to groups of these features, and neither the sum over leaves nor the
average over rows raises the order. In the running example, groups of up to ten features interact,
and the dividends of larger groups are zero up to rounding error. The depth-four boosted trees of
Section~\ref{sec:intro}, trained on the same data, have order at most four.

\begin{figure}[t]
\centering
\includegraphics[width=\linewidth]{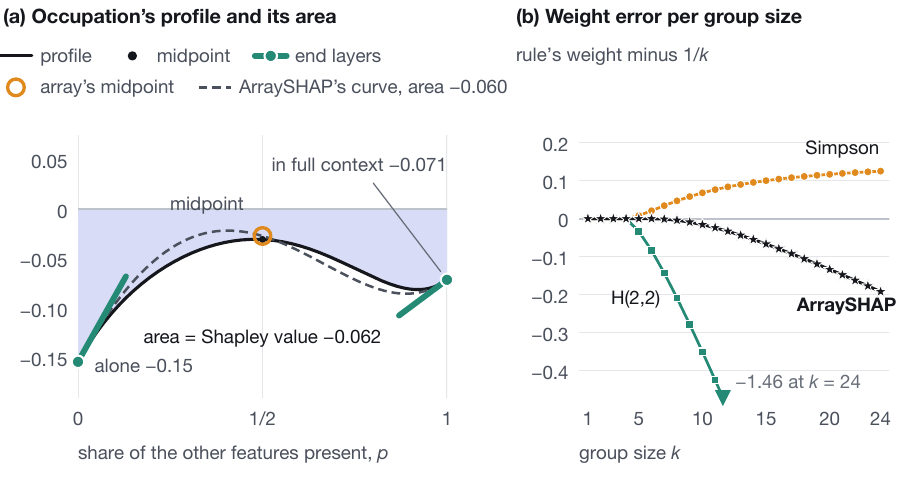}
\caption{The Shapley value as the area under a feature's profile. (a)~Occupation's profile in the
running example, its expected gain when each other feature is present with probability $p$.
Marked are the heights and slopes at both ends (end-layer rules), the midpoint (orthogonal array)
and ArraySHAP's curve through them (area: its value before the shift,
Section~\ref{sec:hyb-shift}). (b)~Each rule's weight on the dividend of a group of $k$ interacting
features, minus the Shapley weight $1/k$: the error of Sections~\ref{sec:end-beyond}
and~\ref{sec:hyb-error}, without the array part that an estimated midpoint adds.}
\label{fig:profile}
\end{figure}

\subsection{The Shapley Value as an Area}\label{sec:area}

Each feature's Shapley value is the area under one curve, and the rules of this paper read a few
points of it. To build the curve for a feature $i$, we put every other feature into a coalition
$S_p$ independently with probability $p$, and we record the expected gain in the output when feature $i$ is added. As
$p$ runs from 0 to 1 this gain traces the feature's \emph{profile}, from the effect of $i$ alone
($p=0$) to its effect in full context ($p=1$). \citet{owen1972} showed that
\begin{equation}\label{eq:owen}
  g_i(p)=\EE\bigl[v(S_p\cup\{i\})-v(S_p)\bigr]=\sum_{T\ni i}m(T)\,p^{\abs T-1},\qquad
  \phi_i=\int_0^1g_i(p)\dd p=\sum_{T\ni i}\frac{m(T)}{\abs T}.
\end{equation}
Thus $\phi_i$ is the area under the profile, and each group's dividend is shared equally among its
members. The height at $p=\tfrac12$, which we call the \emph{midpoint}, is the Banzhaf value
\citep{owen1975}. In the running example (Figure~\ref{fig:profile}a), occupation's profile starts
at $-0.15$, so occupation alone lowers the output. Its area, the Shapley value, is $-0.06$.

On a game of order $t$, the profile is a polynomial of degree at most $t-1$, and so $t$ numbers
fix it. For order four it is a cubic, fixed by its heights and slopes at the two ends. Our rules
are quadrature rules, which give a curve's area as a weighted sum of its heights and slopes. Here
we read these heights and slopes from coalition values. The same integral underlies multilinear sampling
\citep{okhrati2021} and quadrature for product games \citep{quadrashap2026}. End-layer rules
(Section~\ref{sec:endlayer}) read the profile near its two ends, and ArraySHAP
(Section~\ref{sec:hybrid}) adds the midpoint. Before we come to either, Section~\ref{sec:cost}
asks what any exact method must pay.

%% file: sections/03_cost.tex
\section{Lower Bounds: What Exactness Costs}\label{sec:cost}

Our first result is a lower bound.
Suppose a method is exact whenever at most four features interact. Could it explain the depth-four
boosted trees of Section~\ref{sec:intro}, with the same 14 features, from 50 coalitions, even if it
chooses each coalition after seeing the earlier values? It cannot. On every such model it evaluates
at least 184. With fewer coalitions, some game of order at most four is zero on every evaluated
coalition. The method therefore cannot see this game, yet adding it to the explained game changes the
Shapley values. Pair indices obey the same bound one order higher.

\subsection{Shapley Values}\label{sec:cost-values}

\begin{informal}
If a method sees the model only through coalition values and is exact for all features on every
model of interaction order at most $t$, it must evaluate at least $2n$ coalitions when $t$ is two,
about $n^2/2$ when $t$ is three, and about $n^2$ when $t$ is four. This holds even when the method
chooses each coalition after seeing the earlier values, and even when it is random but never wrong.
\end{informal}

\begin{theorem}[What an interaction order costs]
Let $2\le t\le n$\label{thm:cost} and
\begin{equation}\label{eq:R}
  R(n,t)=\max\Bigl\{\ \sum_{j=0}^{\lceil t/2\rceil}\binom nj\ ,\ \
  2\sum_{j=0}^{\lfloor t/2\rfloor}\binom{n-1}{j}\ \Bigr\}.
\end{equation}
A game is an arbitrary real function $v$ on the coalitions of $n$ features ($v(\emptyset)$ is not
assumed known); it has order at most $t$ if no group of more than $t$ features has a non-zero
dividend. A method may choose each coalition as a function of the exact values received so far; a
randomised method draws such a method at random, and has zero error if on every game of order at
most $t$ it returns the Shapley values with probability one.
\begin{enumerate}
\item[(a)] Every deterministic, possibly adaptive, method that returns the Shapley values of all
features for every game of order at most $t$ evaluates at least $R(n,t)$ distinct coalitions on
every such game; a randomised method with zero error does so with probability one.
\item[(b)] $R(n,t)$ equals the expression of Rao's lower bound on the number of rows of a binary
orthogonal array with $n$ columns and strength $t+1$ (for $t=n$ no such array exists, and the
statement concerns the expression only); the maximum is the second term for even $t$ and the first
for odd $t$. In particular $R(n,2)=2n$, $R(n,3)=\binom n2+n+1$ and $R(n,4)=n^2-n+2$.
\end{enumerate}
\end{theorem}

The proof rests on one observation. A method cannot tell two games apart if they agree on every
coalition it evaluated, because it receives the same values and so makes the same choices. A game of
order at most $t$ that is zero on all these coalitions can thus be added to the explained game
without the method seeing it. An exact method must therefore leave no room for such a game with a
non-zero Shapley value to hide, and the bound counts the coalitions this takes.

Take order two first, and fix a feature $i$. Consider the functions made of a constant plus one
coefficient for each other feature present. Each has $n$ coefficients. If fewer than $n$ evaluated
coalitions contain $i$, we have fewer equations than unknowns, so one such function that is not zero
vanishes on all of them. Let the game equal this function when $i$ is present and zero otherwise.
This game has order two, and its dividends are the constant, on $i$ alone, and each coefficient, on
a pair with $i$. It is zero on every evaluated coalition, and yet some of its Shapley values are not
zero. Each other feature receives half of its coefficient, and if all these are zero, $i$ receives
the constant. The mirror game, equal to such a function when $i$ is absent and zero otherwise, also
has order two. So each feature must be present in at least $n$ evaluated coalitions and absent from
at least $n$, which makes $2n$ in all.

On order $t$ the same argument runs with polynomials of degree up to $\lfloor t/2\rfloor$ in the
other features, with one coefficient for each group of at most $\lfloor t/2\rfloor$ of them. This
gives the second term of Equation~\ref{eq:R}. The first term comes from telling apart all games of
order $\lceil t/2\rceil$ (Appendix~\ref{appx:cost}).

For a user, Theorem~\ref{thm:cost} fixes what a budget can guarantee. At 14 features, exactness
costs at least 28, 106 and 184 evaluations for orders two, three and four, so a budget of 50 buys
order two and no more. For anyone who designs or compares estimators, the theorem sets a floor that
no later method of this kind goes below. The end-layer rules reach this floor up to a factor that
tends to one (Section~\ref{sec:endlayer}), so we know the least cost of exactness to leading order.
The floor applies to the values of all features together. We can, however, obtain a single feature's value for
one power of $n$ less (Online Appendix~1), and approximation is not bound by the floor
(Section~\ref{sec:eval}).

The expression is Rao's bound \citep{rao1947} on the size of orthogonal arrays of strength $t+1$,
that is, tables of coalitions balanced on any $t+1$ features (Section~\ref{sec:hyb-rules}), and our
proof is a count of the same kind. For order two the theorem is classical. The number $2n$ is the
minimum size of designs of resolution~IV, the designs that keep main effects apart from two-factor
interactions \citep{webb1968,margolin1969a,margolin1969b}. It is also known that adaptive choices do
not help on linear problems \citep{traub1988}. For order three and above we have not found an
earlier statement.

\subsection{Interaction Indices: One Rung Up}\label{sec:cost-inter}

We now ask the same question of interactions. The Shapley interaction index of a pair
\citep{grabischroubens1999}, the pair index $I_{ij}$, averages the interaction of two features over
coalitions of the others. This interaction is the change in the output when both features join,
minus the changes when each joins alone. The index of a larger group averages, in the same way, what
the group adds beyond its parts.

\begin{informal}
Exact pair indices on every model of order at most $t$ need at least the evaluations that
Theorem~\ref{thm:cost} requires for values on order $t+1$, and each further feature in the group adds
one more order. The end layers supply these indices at nearly this price, and for pairs on order three the
bound is attained.
\end{informal}

\begin{theorem}[What an interaction index costs]\label{thm:intercost}
Let $1\le l\le t\le n$, with games and methods as in Theorem~\ref{thm:cost}; $R(n,t+l-1)$ is the
formula of Equation~\ref{eq:R} evaluated at $t+l-1$, also when $t+l-1$ is $1$ or exceeds $n$, and the
indices of size $l$ are the Shapley interaction indices of all groups of $l$ features.
\begin{enumerate}
\item[(a)] Every deterministic, possibly adaptive, method that returns all indices of size $l$ for
every game of order at most $t$ evaluates at least $R(n,t+l-1)$ distinct coalitions on every such
game; a randomised method with zero error does so with probability one. In particular, for $n\ge4$,
all pair indices on games of order at most four need at least $(n^3+5n+6)/6$ coalitions.
\item[(b)] Let $t\ge l+1$, $a=\lfloor(t+l)/2\rfloor$, $b=\lfloor(t+l-1)/2\rfloor$, and let $D(a,b)$ be
the coalitions of size at most $a$ or at least $n-b$. Every index of size $l$ equals, on every
game of order at most $t$, a linear combination of the values $v(S)$, $S\in D(a,b)$, with weights
in closed form, those of an end-layer rule (Appendix~\ref{appx:cost}). If $n\ge t+l$, then $D(a,b)$
has at most $\bigl(1+\frac a{n-a}\bigr)R(n,t+l-1)$ coalitions; so for fixed $l$ and $t$ the least
number of coalitions that determines all indices of size $l$ on these games is
$R(n,t+l-1)\,(1+O(1/n))$ as $n\to\infty$, that is $n^u/u!\,(1+O(1/n))$ for even $t+l$ and
$2n^u/u!\,(1+O(1/n))$ for odd $t+l$, with $u=\lfloor(t+l)/2\rfloor$.
\item[(c)] For $l=2$, $t=3$ and $n\ge5$ that least number is exactly $R(n,4)=n^2-n+2$, attained
by the coalitions of sizes $0$, $2$, $n-2$ and $n$.
\end{enumerate}
\end{theorem}

Part~(a) is proved like Theorem~\ref{thm:cost}, whose observation holds for any linear target.
Part~(b) shows where the extra rung comes from. A pair's index is the area under the pair's profile,
built like a feature's (Section~\ref{sec:area}). On order four this profile is a quadratic, so three
readings fix it instead of a feature's four. Each reading, however, reaches one
coalition size further. The pair's height at the left end, its interaction with all other features
absent, needs two features present, where a feature's height needs one. So the three readings need
the coalitions of $H(3,2)$ (Section~\ref{sec:endlayer}), the rule that is exact for values on order
five. Part~(c) rests on mirror symmetry. On order three a pair's index does not change when we
average each coalition's value with that of its complement. This average has order two, because the
terms of groups of three cancel, and so the coalitions of sizes 0, 2, $n-2$ and $n$ fix it
(Appendix~\ref{appx:cost}).

For interactions, this means that exact pair indices on order four need about $n^3/6$ coalitions,
470 in the running example, where values need about $n^2$. No rule at about $n^2$ evaluations is
therefore exact for pairs beyond order three, the order that the pair rules of
Section~\ref{sec:int-pairs} reach. The lower bound of part~(a) also holds for every index that
averages a group's profile with some weight strictly inside the interval, and the Banzhaf interaction
index is one of them (Remark~\ref{app:rem-intercost} in Appendix~\ref{appx:cost}).

Two pieces are already known. When the model's order equals the group's size, the index is the
group's dividend. For pairs on order three, $n^2-n+2$ is also the bound of \citet{webb1968} for
designs of resolution~VI, which estimate main effects and pair interactions. We have not found an
earlier statement of the exact cost of the pair indices alone, nor of the other bounds of
Theorem~\ref{thm:intercost}.

\begin{closing}
For an explanation, this means that a value guaranteed exact whenever at most $t$ features interact
rests on at least the evaluations of Theorem~\ref{thm:cost}, whatever the method. A pair index with
the same guarantee rests on at least those of Theorem~\ref{thm:intercost}. The rules of
Section~\ref{sec:endlayer}, as we show next, need little more.
\end{closing}

%% file: sections/04_endlayer.tex
\section{Exact Values for Low Interaction Orders: The End-Layer Rules}\label{sec:endlayer}

This section gives our second result: exactness at a price close to the lower bound of
Section~\ref{sec:cost} comes from the coalitions at the two ends. Take the running example. The 212
coalitions with at most two features present or at most two absent give each feature four numbers,
and a fixed weighted sum of these numbers is the feature's exact Shapley value whenever at most four
features interact.

\subsection{Exact Rules from the Ends of the Curve}\label{sec:end-exact}

For $a,b\ge1$, we call end layers of the rule $H(a,b)$ the coalitions with at most $a$ features
present or at most $b$ features absent. There are $2n+2$ of them for $H(1,1)$ and $n^2+n+2$ for
$H(2,2)$.

From the end layers of $H(2,2)$ each feature~$i$ gets four numbers. We call them \emph{readings} of
its profile, and Figure~\ref{fig:profile}a marks them for occupation. \emph{Alone} is
$v(\{i\})-v(\emptyset)$, the height of the profile at its left end. \emph{In full context} is
$v(N)-v(N\sm i)$, the height at the right end, where $N$ is the set of all features.
\emph{Pairs at the bottom} takes the interaction of $i$ and~$j$ when every other feature is absent,
and adds it up over the other features~$j$. It is the slope of the profile at the left end.
\emph{Pairs at the top} is the same sum with every other feature present, the slope at the right
end:
\begin{equation}\label{eq:slope}
\begin{aligned}
  g_i'(0)&=\textstyle\sum_{j\ne i}\bigl[v(\{i,j\})-v(\{i\})-v(\{j\})+v(\emptyset)\bigr],\\
  g_i'(1)&=\textstyle\sum_{j\ne i}\bigl[v(N)-v(N\sm i)-v(N\sm j)+v(N\sm\{i,j\})\bigr].
\end{aligned}
\end{equation}

The end-layer rule $H(a,b)$ is a weighted sum of $a$ readings at the left end of the profile, namely
its height and its first $a-1$ derivatives, and of $b$ readings at the right end. The weights are
fixed by $a$ and~$b$ (Definition~\ref{app:H} in Appendix~\ref{appx:endlayer}). We call this sum the
rule's \emph{raw value}, and Section~\ref{sec:hyb-shift} shifts it so that the values add up. For
example, $H(1,1)$ is the mean of alone and in full context, the classical identity behind paired
sampling (Section~\ref{sec:intro-new}). $H(2,1)$ is $\tfrac23$ of alone plus $\tfrac16$ of
pairs at the bottom plus $\tfrac13$ of in full context. And $H(2,2)$ is $H(1,1)$ plus $\tfrac1{12}$
of pairs at the bottom minus $\tfrac1{12}$ of pairs at the top.

\begin{informal}
The rule $H(a,b)$ returns the exact Shapley value of every feature whenever no group of more than
$a+b$ features interacts. No rule on its coalitions can do the same once groups of $a+b+1$ features
interact. When $a$ and $b$ are as equal as possible, the rule costs the lower bound of
Theorem~\ref{thm:cost} times a factor that tends to one as $n$ grows.
\end{informal}

\begin{theorem}[End-layer rules]\label{thm:endlayer}
Let $a,b\ge1$, $t=a+b$ and $n>t$, and let $D(a,b)$ be the set of coalitions $S$ with $\abs S\le a$ or
$\abs S\ge n-b$.
\begin{enumerate}
\item[(i)] $H(a,b)$ is exact for every feature on every game of interaction order at most~$t$, and
reads only the coalitions of $D(a,b)$.
\item[(ii)] For the balanced rule, $a=\lceil t/2\rceil$ and $b=\lfloor t/2\rfloor$, the excess
$\abs{D(a,b)}-R(n,t)$ over the bound of Theorem~\ref{thm:cost} is
$2\sum_{j\le t/2-1}\binom{n-1}j$ for even~$t$ and $\sum_{j\le(t-1)/2}\binom nj$ for odd~$t$; hence
$\abs{D(a,b)}/R(n,t)=1+O(1/n)$ as $n\to\infty$ with $t$ fixed.
\item[(iii)] If $n\ge a+b+2$, then for no feature is there a linear rule on $D(a,b)$ that is exact
on every game of interaction order at most $a+b+1$.
\end{enumerate}
\end{theorem}

The proof rests on a classical fact about polynomials. On order~$t$ the profile is a polynomial of
degree at most $t-1$ (Section~\ref{sec:area}), and its $t$ coefficients are fixed by the $t=a+b$
readings of $H(a,b)$ at the two ends. This is Hermite interpolation. The rule returns the area under
this polynomial, and on order four the two heights and the two slopes of Figure~\ref{fig:profile}a
fix a cubic. The derivatives also explain why the rule reads only the end layers. The $k$-th derivative at
the left end is built from interactions of $k+1$ features with all others absent, so it reads only
coalitions with at most $k+1$ features present. At the right end it reads only coalitions with at
most $k+1$ features absent. For part~(iii), some game of order $a+b+1$ is zero on the rule's
coalitions but has a non-zero Shapley value, so no rule on these coalitions can tell it from the
zero game (Appendix~\ref{appx:endlayer}).

Theorem~\ref{thm:endlayer} means that we know the price of exactness. The lower bounds of
Table~\ref{tab:ledger} are the true prices, up to a factor that tends to one. At 101 features,
exactness on order four costs at least 10{,}102 evaluations, and $H(2,2)$ pays 10{,}304.

\subsection{Outside the Class: Errors Known in Advance}\label{sec:end-beyond}

We call the models of order at most $a+b$ the class of the rule $H(a,b)$. Outside its class the rule
errs by an amount known in closed form. In the running example a group of ten features interacts.
Its dividend has weight $\tfrac1{10}$ in each member's Shapley value, but weight $-\tfrac14$ in the
raw value of $H(2,2)$ (Figure~\ref{fig:profile}b).

\begin{informal}
The rule $H(a,b)$ gives the dividend of each group larger than $a+b$ a weight that differs from the
Shapley weight by a constant. This constant depends only on the rule and the size of the group, and
the error of every value, and of their sum, follows from it. A threshold model outputs one when at
least a given number of features is present and zero otherwise, as in a majority vote. For such a
model the rule's raw value is zero for every feature when that number is above $a$ and at most
$n-b$.
\end{informal}

\begin{theorem}[Error of an end-layer rule]\label{thm:beyond}
Let $a,b\ge1$, $t=a+b<n$, let $v$ be any game with dividends $m(T)$, and let $\hat\phi_i$ be the
raw value that $H(a,b)$ returns for feature~$i$.
\begin{enumerate}
\item[(i)] $\hat\phi_i-\phi_i=\sum_{T\ni i,\ \abs T>t}m(T)\,e_{a,b}(\abs T)$, where for $k>t$
\[
  e_{a,b}(k)=(-1)^{b+1}\,\frac{a!}{(a+b)!}\cdot\frac{(k-a-1)(k-a-2)\cdots(k-a-b)}{k};
\]
for example $e_{1,1}(k)=\frac{k-2}{2k}$, $e_{2,1}(k)=\frac{k-3}{3k}$ and
$e_{2,2}(k)=-\frac{(k-3)(k-4)}{12k}$.
\item[(ii)] The efficiency gap is
$\sum_i\hat\phi_i-\bigl(v(N)-v(\emptyset)\bigr)=\sum_{k=t+1}^n k\,e_{a,b}(k)\sum_{\abs T=k}m(T)$.
\item[(iii)] For the threshold game, $v(S)=1$ if $\abs S\ge q$ and $v(S)=0$ otherwise, with
$a<q\le n-b$: $\hat\phi_i=0$ for every feature, whereas $\phi_i=1/n$.
\end{enumerate}
\end{theorem}

The proof rests on the same picture. A group of $k$ features adds to the profile of each member its
dividend times a single power, $p^{k-1}$, whose area is $1/k$ (Equation~\ref{eq:owen}). When
$k>a+b$, the end readings no longer fix this term. The rule applied to $p^{k-1}$ returns a number
fixed by the rule and~$k$, and the error is the dividend times the difference between that number
and $1/k$, which is the constant of part~(i). Part~(ii) adds part~(i) over the features, since exact
values add up to $v(N)-v(\emptyset)$. In part~(iii) the game is constant near both ends, so every
reading is zero (Appendix~\ref{appx:endlayer}).

Theorem~\ref{thm:beyond} means that the model's large groups alone set the error of an end-layer
rule. Only groups larger than $a+b$ contribute, each with its dividend times a constant fixed by the
rule and the size of the group (Figure~\ref{fig:profile}b). This constant stays below $\tfrac13$ for
$H(2,1)$ and grows like $-k/12$ for $H(2,2)$. Part~(iii) shows what the rules cannot see. For a
threshold model whose threshold lies beyond the end layers, every raw value is zero, and the shift of
Section~\ref{sec:hyb-shift} gives every feature the same value. This is exact for the threshold on
all features of part~(iii), and wrong when the threshold counts only some of the features (Online
Appendix~2).

\subsection{The End-Layer Rules as Regressions}\label{sec:end-regression}

\begin{informal}
kADD-SHAP \citep{pelegrina2023} in shapiq \citep{shapiq2024} requests exactly the coalitions of
$H(1,1)$ and $H(2,2)$ when it is given their budgets. At orders two and three, with paired
coalitions, it is also exact on the two classes \citep{fumagalli2026odd}. More is true. After the
shift of Section~\ref{sec:hyb-shift}, an end-layer rule is a least-squares regression on its
coalitions, and this holds on every game.
\end{informal}

\begin{proposition}[A regression on the end layers]\label{prop:regression}
Let $a,b\ge1$, $n>a+b$, and $\omega_s>0$ for the sizes $s$ of the coalitions $S\ne\emptyset,N$ of
$D(a,b)$. A \emph{fit of order~$d$} of a game $v$ minimises
$\sum_S\omega_{\abs S}\bigl(v(S)-g(S)\bigr)^2$ over these coalitions among the games $g$ of
interaction order at most~$d$ with $g(\emptyset)=v(\emptyset)$ and $g(N)=v(N)$. For every game,
every fit of order $a+b$ has as Shapley values the values of $H(a,b)$ after the shift, its raw
values minus one $n$-th of their efficiency gap; if $a=b$ and $\omega_s=\omega_{n-s}$, so has
every fit of order $2a-1$. Hence KernelSHAP on the coalitions of $H(1,1)$ and kADD-SHAP of order
three or four on those of $H(2,2)$, with Shapley-kernel weights and $v(\emptyset)$, $v(N)$
matched exactly, return these rules' shifted values.
\end{proposition}

The proof rests on two facts. First, the fitted game has an order on which the rule is exact, and
the rule reads only the end layers. So the regression's answer is the rule applied to the fitted
values. Since the rule is linear, this equals the rule's own answer minus what the rule
makes of the residual, the part of the end-layer values that the fit misses. Second, a
least-squares residual is orthogonal to every pattern that the fit could have absorbed, that is, to
every game of the fitted order that is zero at $\emptyset$ and $N$. Now take regression weights that
depend only on the size of a coalition. Then the way the rule tells two features apart is such a
pattern, because the difference of their weights in the rule, divided by the regression's weight,
is on the end layers a game of this kind. So on the residual the rule gives every feature the same
number. Finally, the rule's values on the fitted game add up exactly. The residual therefore carries
the whole efficiency gap, and that common number is one $n$-th of it
(Appendix~\ref{appx:endlayer-regression}).

Proposition~\ref{prop:regression} means that, on every game, KernelSHAP on the coalitions of
$H(1,1)$ is $H(1,1)$ after the shift, and kADD-SHAP of order three or four on those of $H(2,2)$ is
$H(2,2)$ after the shift, when the fit uses the Shapley kernel and matches $v(\emptyset)$ and $v(N)$
exactly. These regressions are thus formulas, with no sampling, no linear system and no weights to
choose, and Theorem~\ref{thm:beyond} gives their error. In the 26 tree and black-box settings
outside the class, $H(2,2)$ after the shift and kADD-SHAP of order three with the Shapley kernel on
its coalitions had the same error to seven digits. The identity fails without the shift, or for
$H(2,1)$ at order two with $n\ge5$, and with shapiq's draw-count weights it holds only approximately
(Online Appendices~1 and~2).

\begin{closing}
For an explanation, this means that the values of an end-layer rule are exact whenever the
interaction order is at most $a+b$. This is the case under $H(2,2)$ for boosted trees of depth at
most four, explained on the sum of their leaf values (Section~\ref{sec:order}). Outside the class,
the raw values need not add up to the prediction minus the average prediction. Their efficiency gap
costs no new evaluation, and a non-zero gap proves that the model lies outside the class. For such
models the accuracy of ArraySHAP (Section~\ref{sec:hybrid}) does not come from end-layer weights,
on which rule and regression agree (Proposition~\ref{prop:regression} and the 26 settings above).
It comes from an orthogonal array, which reads each profile in the middle.
\end{closing}

%% file: sections/05_hybrid.tex
\section{Unknown or Higher Interaction Orders: ArraySHAP}\label{sec:hybrid}

\begin{figure}[t]
\centering
\includegraphics[width=\linewidth]{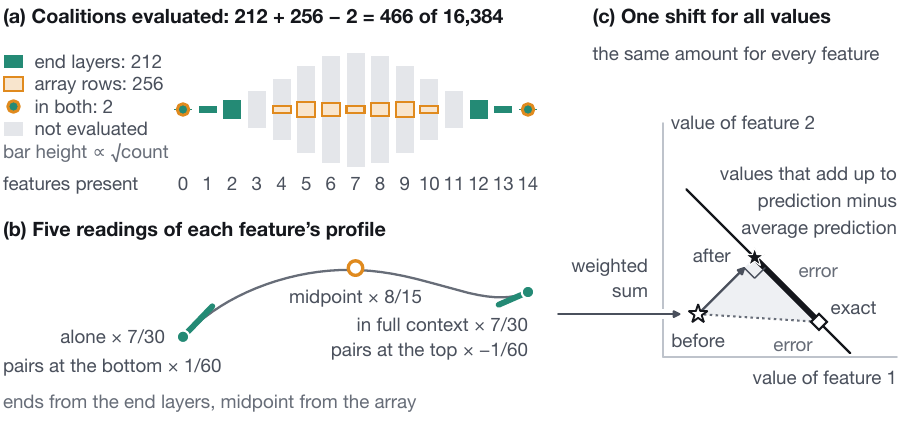}
\caption{ArraySHAP, $n=14$. (a)~Evaluated: the end layers (at most two features present or
absent) and the rows of one orthogonal array, a table of balanced coalitions: 466 of 16,384.
(b)~Five readings of each feature's profile, its expected gain as the share of other features
present runs from none to all (Figure~\ref{fig:profile}). Their weighted sum, the raw value,
estimates its area, the Shapley value. (c)~One equal shift makes the values add up to the
prediction minus the average prediction, and never raises their summed squared error.}
\label{fig:glance}
\end{figure}

In this section we give our third result, and the method we recommend: a rule for models whose
interaction order is unknown or high. The rule has three ingredients. The end layers of
Section~\ref{sec:endlayer} give each feature the heights and the slopes at the two ends of its
profile. One orthogonal array, a fixed table of coalitions balanced for all features at once, gives
each feature a fifth reading, taken in the middle of its profile, where the end layers see nothing.
Finally, we shift all values by the same amount, so that they add up to the prediction minus the
average prediction, as exact Shapley values do. The rule is exact whenever at most four features
interact. When larger groups interact, the array is there to keep it accurate
(Section~\ref{sec:eval}). In the running example the rule costs 466 of the 16{,}384 coalitions, and
nothing in it is sampled, fitted or tuned.

\subsection{The Rule: Five Readings and a Shift}\label{sec:hyb-rules}

An \emph{orthogonal array of strength~$s$} is a balanced table of coalitions, one coalition per
row, in which every on/off pattern of any $s$ features occurs in the same number of rows. It
follows that the rows with a given feature and the rows without it show the other features in the
same balanced mix, so one table is a fair sample of contexts for every feature at once. We take the
mean value of the rows with the feature and subtract that of the rows without it. This estimates
the \emph{midpoint} of the feature's profile, that is, the expected gain from the feature when
every other feature is present with probability one half (Section~\ref{sec:area}), and it equals
the midpoint whenever the interaction order is below~$s$ \citep{hss1999,mee2009}. Arrays of
strength~5 are built from error-correcting codes \citep{hammons1994}. Ours have between $n^2$ and
$8n^2$ rows for 10 to 512 features: 256 rows for 12 to 16 features, as in the running example,
2{,}048 for 30 features, and 32{,}768 for 79 and 101 (Remark~\ref{app:rem-arrays-used}). No such
array can have fewer than $n^2-n+2$ rows, by Theorem~\ref{thm:cost}(b).

If we weight the two end heights and the array's midpoint by $\tfrac16$, $\tfrac23$, $\tfrac16$,
the weights of Simpson's quadrature rule, we get \emph{the Simpson rule}. Our rule adds the two
slopes. Its \emph{raw value} for a feature is the weighted sum of the five readings, with the
weights that give the exact area under every polynomial of degree up to five. The shift then
subtracts the same amount from every raw value (Section~\ref{sec:hyb-shift}). We call the resulting
rule \emph{ArraySHAP}, after the one orthogonal array that it adds to the end-layer readings.
Algorithm~\ref{alg:hybrid} gives the complete rule, and Figure~\ref{fig:glance} shows it.

\begin{algorithm}[!b]
\small
\hrule\vspace{5pt}
The value $v(S)$ of a coalition $S$ is the model's output with the features of $S$ taken from the
explained instance and the others from a background row, averaged over the background rows.
\begin{enumerate}\setlength{\itemsep}{1pt}
\item Evaluate the end layers, every coalition with at most two features present or two absent:
  $n^2+n+2$ coalitions.
\item Evaluate the rows of an orthogonal array of strength 5 with one column per feature: a table of
  coalitions in which every on/off pattern of any five features occurs equally often
  (Section~\ref{sec:hyb-rules}).
\item For each feature $i$ compute five readings from these values: \emph{alone},
  $v(\{i\})-v(\emptyset)$; \emph{in full context}, $v(N)-v(N\sm i)$, with $N$ all features;
  \emph{pairs at the bottom} and \emph{at the top}, the sum over $j\ne i$ of the interaction of $i$
  and $j$ with all other features absent, and with all present; \emph{midpoint}, the mean value of
  the array rows that contain $i$ minus that of the rows that do not.
\item Raw value of $i$, the weighted sum of the five readings:\\
  $\tfrac{7}{30}\,(\text{alone}+\text{in full context})
  +\tfrac{1}{60}\,(\text{pairs at the bottom}-\text{pairs at the top})+\tfrac{8}{15}\,\text{midpoint}$.
\item Shift: return each raw value minus $\text{gap}/n$, with gap the sum of the raw values minus
  $v(N)-v(\emptyset)$.
\end{enumerate}
\vspace{2pt}\hrule
\caption{ArraySHAP for one explanation; nothing is sampled, fitted or tuned. The interaction
of $i$ and $j$ in a coalition $S$ of other features is
$v(S\cup\{i,j\})-v(S\cup\{i\})-v(S\cup\{j\})+v(S)$. Cost: end layers plus array rows, the
coalitions in both counted once (Figure~\ref{fig:glance}a). The values add up to the prediction
minus the average prediction and are exact when at most four features interact.}
\label{alg:hybrid}
\end{algorithm}

\begin{informal}
With an array of strength~5, the Simpson rule and ArraySHAP are exact whenever no group of more
than four features interacts. FFD-RD is Simpson's rule with an array for each feature.
\end{informal}

\begin{theorem}[The Simpson rule, the published rule and ArraySHAP]\label{thm:oa}
Let $A$ be an orthogonal array of strength $s$ with $N_A$ rows and one column for each of the $n$
features, and let $\hat g_i(\tfrac12)=\frac{2}{N_A}\sum_{S\in A}\pm v(S)$, with $+$ when $i\in S$, be
its estimate of the midpoint $g_i(\tfrac12)$. The raw value $\hat\phi_i$ of a rule is its weighted
sum of readings, before the shift.
\begin{enumerate}\setlength{\itemsep}{2pt}\setlength{\parskip}{0pt}
\item[(a)] The raw value of the Simpson rule,
$\hat\phi_i^{\Simp}=\frac16\bigl[g_i(0)+4\,\hat g_i(\tfrac12)+g_i(1)\bigr]$, is exact on order
$\min(s-1,4)$; for $s=5$ it needs at most $N_A+2n+2$ evaluations.
\item[(b)] The raw value of ArraySHAP,
$\hat\phi_i^{\Hyb}=\tfrac7{30}\bigl[g_i(0)+g_i(1)\bigr]+\tfrac1{60}\bigl[g_i'(0)-g_i'(1)\bigr]
+\tfrac8{15}\,\hat g_i(\tfrac12)$,
is exact on order $\min(s-1,6)$; for $s=5$ it needs at most $N_A+n^2+n+2$
evaluations.
\item[(c)] For every game,
\begin{align*}
  \hat\phi_i^{\Simp}-\phi_i&=\textstyle\sum_{T\ni i,\ \abs T\ge5}m(T)\,e_{\Simp}(\abs T)
    +\tfrac23\bigl(\hat g_i(\tfrac12)-g_i(\tfrac12)\bigr),\\
  \hat\phi_i^{\Hyb}-\phi_i&=\textstyle\sum_{T\ni i,\ \abs T\ge7}m(T)\,e_{\Hyb}(\abs T)
    +\tfrac8{15}\bigl(\hat g_i(\tfrac12)-g_i(\tfrac12)\bigr),
\end{align*}
where $e_{\Simp}(k)=\frac16+\frac43\,2^{-k}-\frac1k$ and
$e_{\Hyb}(k)=\frac7{30}-\frac{k-1}{60}+\frac{16}{15}\,2^{-k}-\frac1k$. The array term
$\hat g_i(\tfrac12)-g_i(\tfrac12)$ is zero on every game of order at most $s-1$; on every game it is
a linear combination, fixed by the array, of the dividends of groups of at least $s$ features
(Appendix~\ref{appx:hybrid}).
\item[(d)] Let $n\ge4$ and $h$ be the least integer with $2^h+1\ge n$. For every game the rule of
Algorithm~1 of \citet{zhou2026}, written out in Equation~\ref{app:eq-ffd}, equals $\frac16\bigl[g_i(0)+4\,\bar g_i+g_i(1)\bigr]$, where
$\bar g_i$ is the mean marginal contribution of $i$ over a fold-over array (each row with its
complement) of strength~3 on the other features, one array for each feature, with $2^{h+1}$ rows, among them $\emptyset$ and the coalition of
all other features; in particular it is exact on order four.
\item[(e)] For a null feature $i$, one whose addition changes no coalition's value, the raw values
of the Simpson rule and ArraySHAP are
$\tfrac23\,\hat g_i(\tfrac12)$ and $\tfrac8{15}\,\hat g_i(\tfrac12)$. If $n\ge6$ and $A$ has
strength~5 but not strength~6, some game of interaction order five has a null feature for which both
are non-zero, and for which the value of ArraySHAP is still non-zero after the shift.
\item[(f)] For either rule let $\mathrm{gap}=\sum_j\hat\phi_j-\bigl(v(N)-v(\emptyset)\bigr)$. The
values after the shift, $\tilde\phi_i=\hat\phi_i-\mathrm{gap}/n$, add up to $v(N)-v(\emptyset)$ on
every game, are exact on the orders of (a) and (b), and err by the error of (c) minus its mean over
the $n$ features.
\end{enumerate}
\end{theorem}

The proof rests on numerical integration. On order~$t$ a profile is a polynomial of degree $t-1$
(Section~\ref{sec:area}). Simpson's three readings fix a quadratic, and ArraySHAP's five fix a
quartic. Their weights are symmetric about the middle, so the next power, which is odd about the
middle, also gets its true area, zero. The two rules are therefore exact up to degree three and
five. The array's midpoint is exact when $t$ is below the strength, because each group with an
effect, together with the explained feature, then has at most $s$ features, and the array balances
every pattern of $s$ columns. Part~(f) holds because exact values add up to $v(N)-v(\emptyset)$, so
the gap is the sum of the errors of the raw values, and it is zero where they are exact
(Appendix~\ref{appx:hybrid}).

Theorem~\ref{thm:oa} means that the array costs nothing in exactness. On every model of order at
most four, ArraySHAP's values are exact, just as those of $H(2,2)$ are. The array raises the
cost, to 2 to 9 times the lower bound for order four when there are 10 to 512 features, and in
return it buys accuracy outside the class. It reads every profile in the middle, and one array
serves all features, whereas FFD-RD spends its evaluations on one array for each feature and reads
no slopes. Section~\ref{sec:eval-source} measures what the shared array and the slopes buy.
FFD-RD's exactness on order four and its fold-over arrays are due to \citet{zhou2026}, and the
identity of part~(d) is new.

\subsection{The Shift: Values That Add Up}\label{sec:hyb-shift}

Exact Shapley values add up to $v(N)-v(\emptyset)$, the prediction minus the average prediction, a
property known as the local accuracy of SHAP \citep{lundberg2017}. The raw values of a rule need
not. We call their sum minus $v(N)-v(\emptyset)$ the efficiency gap, and the shift subtracts one
$n$-th of the gap from every raw value, at no further evaluation. This is the additive efficient
normalisation of game theory \citep{hammer1992,ruiz1998}. FastSHAP applies it to the output of its
network, with a proof that it cannot increase the squared error \citep{jethani2022fastshap}. In
fact the summed squared error falls by exactly $\mathrm{gap}^2/n$ (Lemma~\ref{lem:shift} in
Appendix~\ref{appx:hybrid-shift}). For any estimates $\hat\phi_i$ of the Shapley values $\phi_i$,
with $\mathrm{gap}$ and $\tilde\phi_i$ as in Theorem~\ref{thm:oa}(f),
\begin{equation}\label{eq:shift}
  \sum_{i}\bigl(\tilde\phi_i-\phi_i\bigr)^2=\sum_{i}\bigl(\hat\phi_i-\phi_i\bigr)^2-\frac{\mathrm{gap}^2}{n}.
\end{equation}

The proof rests on a picture (Figure~\ref{fig:glance}c). The exact values lie on the hyperplane of
vectors that add up to $v(N)-v(\emptyset)$, and the shift moves an estimate onto this hyperplane at
a right angle. Equation~\ref{eq:shift} is then Pythagoras' theorem. So the shift is safe for every
estimator, and it keeps exact values exact. The adaptive correction of FFD-RD rescales its values
instead \citep[Algorithm~2]{zhou2026}. We shift because the shifted rule is a fixed weighted sum of
coalition values, whereas rescaling is not a projection, and it fails when the values sum to about
zero.

ArraySHAP also damps noise. Suppose that every evaluated coalition value carries independent noise
of the same variance. Then each of ArraySHAP's values has that variance times a factor that we know
in closed form (Proposition~\ref{prop:noise} in Appendix~\ref{appx:hybrid-shift}). With our arrays
the factor stays below one up to 58 features, so each value is less noisy than a single coalition
value. For the 14 features of the running example the factor is 0.023, and at 12 to 16, 30, 79 and
101 features it is 11 to 56 times smaller than the factor of $H(2,2)$ after the shift. It grows like
$n^2/1800$, and reaches 4.0 at 101 features.

\subsection{Two Sources of Error, and a Feature Without Effect}\label{sec:hyb-error}

Outside its class, ArraySHAP's error has the two parts of Theorem~\ref{thm:oa}(c), and the shift
takes from each part its mean over the features. The first is the \emph{quadrature part}, the error
of the five readings on the terms of the profile of degree six or more. These terms come from
groups of seven or more features (Figure~\ref{fig:profile}b). In absolute value the constants of
the quadrature part are at most a fifth of those of $H(2,2)$ for every group size~$k$, and they grow
like $k/60$; from groups of 19 on, they exceed Simpson's. The second is the \emph{array part},
which is $\tfrac8{15}$ times the error of the estimated midpoint. It comes from groups of five or
more features, even from groups without the explained feature. Such a group, together with that
feature, makes six columns of the array, and an array of strength~5 balances only five at a time.
How large the array part is depends on the array and on the game, and Section~\ref{sec:eval-source}
measures it.

The running example shows the array part on its own, and also the one cost of the shift. The
person's race is the same as in all 20 background rows, so \emph{race} is a null feature of this
game. Its exact value and its four end-layer readings are zero. Yet its raw value is
$-6.5\cdot10^{-4}$, all of it array error by Theorem~\ref{thm:oa}(e), and the shift takes it to
$-1.1\cdot10^{-3}$, further from zero. This is the cost of the shift: a feature without effect
receives $-\mathrm{gap}/n$ even from an end-layer rule, whose raw value for it is zero.
Section~\ref{sec:eval-source} gives the sizes of this cost, and the squared error still falls
(Appendix~\ref{appx:exp-further}).

\begin{closing}
For an explanation, this means that ArraySHAP's values are the game's exact Shapley values
whenever at most four features interact, and always add up to the prediction minus the average
prediction. When larger groups interact, the values are estimates, to be read together with the
check of the interaction order (Section~\ref{sec:int-pairs}). A small non-zero value then does not
prove an effect. No theorem tells us how good these estimates are, but the experiments do. At
equal cost, ArraySHAP was more accurate than the best of 13 sampling and regression estimators in all 32 tabular settings in which larger groups interact
(Section~\ref{sec:eval}, Table~\ref{tab:headline}). Before we turn to the experiments,
Section~\ref{sec:interactions} draws more from the same evaluations.
\end{closing}

%% file: sections/06_interactions.tex
\section{Interactions from the Same Evaluations}\label{sec:interactions}

Our fourth result costs no further evaluation, because ArraySHAP's evaluations hold more than its
values. A Shapley value can hide how a feature acts. In the running example, occupation's value of
$-0.06$ is $-0.15$ alone, $+0.33$ in pairs and $-0.24$ in larger groups (Figure~\ref{fig:worked}).
We read the first two parts directly, for every model, and the same evaluations estimate how pairs
interact and feed a check of the interaction order.

\subsection{Alone, in Pairs, in Larger Groups}\label{sec:int-split}

\begin{figure}[t]
\centering
\includegraphics[width=\linewidth]{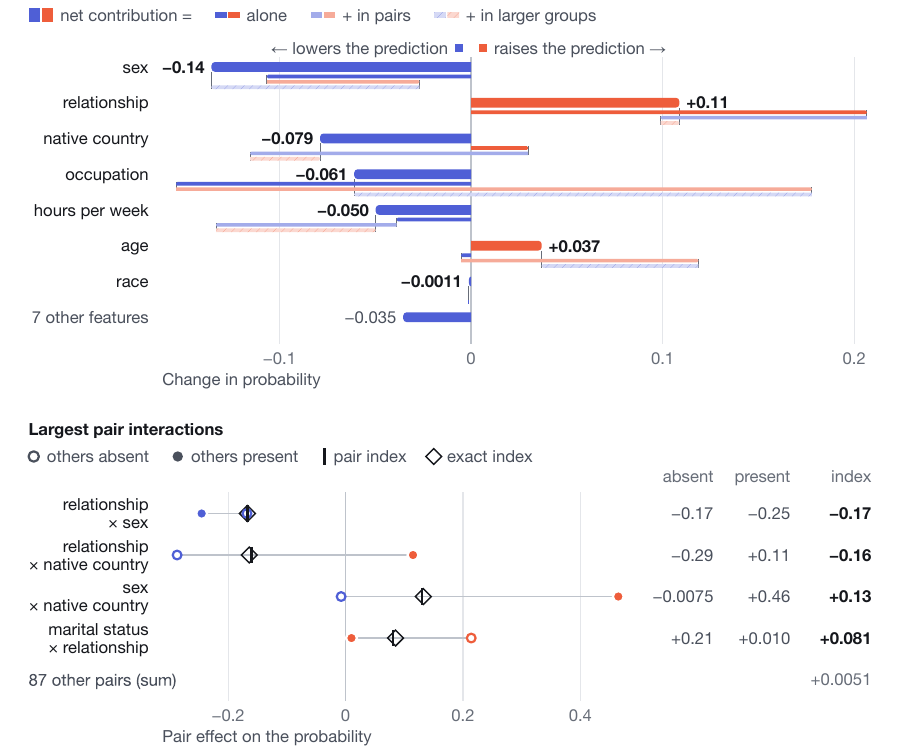}
\caption{The running example (a network on census data, one person) explained with interactions
from ArraySHAP's evaluations. Top: for the six largest values and race, ArraySHAP's value (bar) and
its three chained parts: alone, in pairs, in larger groups. Bottom: for the four pairs with the
largest index, the interaction with all other features absent (open circle) and present (filled
circle), ArraySHAP's pair index (tick) and the exact index from all coalitions (diamond).}
\label{fig:worked}
\end{figure}

ArraySHAP evaluates every coalition with at most two features present, and their values split each
Shapley value into three parts. The part \emph{alone} is $v(\{i\})-v(\emptyset)$.
The part \emph{in pairs} collects, from each other feature~$j$, half of what the pair adds beyond
its two features, which is $v(\{i,j\})-v(\{i\})-v(\{j\})+v(\emptyset)$. The other half goes to $j$.
The part \emph{in larger groups} is the rest, the value minus the first two parts. We call a
pair's interaction with all other features absent, and its interaction with all of them present,
the two \emph{ends} of the pair (Figure~\ref{fig:worked}, bottom). The part in pairs uses only the
first end, whereas the pair index $I_{ij}$ of Section~\ref{sec:cost-inter} averages the interaction
over all coalitions of the other features.

\begin{informal}
For every model, we read the parts alone and in pairs, and both ends of every pair, from the end
layers. The part in larger groups therefore carries the whole error of an estimated value. The pair
indices of a feature add up to its effect in full context minus its effect alone.
\end{informal}

\begin{proposition}[Order split and row sums]\label{prop:split}
For features $i\ne j$ let $g_{ij}(p)=\sum_{T\supseteq\{i,j\}}m(T)\,p^{\abs T-2}$, so that
$I_{ij}=\int_0^1g_{ij}(p)\dd p=\sum_{T\supseteq\{i,j\}}m(T)/(\abs T-1)$. For every game $v$ and every
feature $i$:
\begin{enumerate}
\item[(a)] $\phi_i=m(\{i\})+\frac12\sum_{j\ne i}m(\{i,j\})+\rho_i$ with
$\rho_i=\sum_{T\ni i,\ \abs T\ge3}m(T)/\abs T$, where $m(\{i\})=g_i(0)$ and
$\sum_{j\ne i}m(\{i,j\})=g_i'(0)$ are read from the coalitions of size at most $2$; for any estimate
$\hat\phi_i$, $\hat\rho_i=\hat\phi_i-g_i(0)-\frac12g_i'(0)$ has exactly the error $\hat\phi_i-\phi_i$.
\item[(b)] $\sum_{j\ne i}I_{ij}=g_i(1)-g_i(0)=\bigl[v(N)-v(N\sm i)\bigr]-\bigl[v(\{i\})-v(\emptyset)\bigr]$.
\item[(c)] $g_{ij}(0)=m(\{i,j\})$ and $g_{ij}(1)=v(N)-v(N\sm i)-v(N\sm j)+v(N\sm\{i,j\})$.
\end{enumerate}
\end{proposition}

The idea is that of Figure~\ref{fig:profile}, where the value is the area under the profile. We
split the profile into three curves: a constant at its height at the left end, a straight line from
zero with its slope there, and the rest. The area of the first curve is the part alone. The area of
the second is half that slope, which is the part in pairs, and the area of the third is the part in
larger groups. Part~(b) holds because the slope of a feature's profile is the sum of its pairs'
profiles. Their areas, the pair indices, therefore add up to the profile's rise from one end to the
other (Appendix~\ref{appx:interactions}).

The shift of Algorithm~\ref{alg:hybrid} keeps what is measured apart from what is estimated. It
leaves the first two parts unchanged and goes wholly into the part in larger groups, so the parts of
all features add up as the values do. In the running example, the parts alone carry 20\% of the
total absolute size of the parts, those in pairs 48\% and those in larger groups 33\%, each rounded.

\subsection{Pair Interactions, and a Check of the Interaction Order}\label{sec:int-pairs}

From the same evaluations we get two estimates of the pair index $I_{ij}$: the mean of the pair's
two ends, and the \emph{array estimate}, which applies Simpson's rule to the ends and the array's
midpoint.

\begin{informal}
Both estimates are exact for every model of interaction order at most three, the array estimate
when its array has strength five. On order four the array estimate needs strength six, and no rule
on the end layers of $H(2,2)$ is exact.
\end{informal}

\begin{proposition}[Pair rules]\label{prop:pairs}
Let $g_{ij}$ be as in Proposition~\ref{prop:split} and
$\hat I^{\,\mathrm{mid}}_{ij}=\frac12\bigl[g_{ij}(0)+g_{ij}(1)\bigr]$, a linear rule on the set
$D(2,2)$ of coalitions with at most two features present or absent.
\begin{enumerate}
\item[(a)] For every game,
$\hat I^{\,\mathrm{mid}}_{ij}-I_{ij}=\sum_{T\supseteq\{i,j\},\ \abs T\ge4}m(T)\,\frac{\abs T-3}{2(\abs T-1)}$;
so $\hat I^{\,\mathrm{mid}}_{ij}$ is exact on every game of interaction order at most $3$, and is $0$
when $i$ is a null feature.
\item[(b)] If $n\ge6$, no linear combination of the values on $D(2,2)$ equals $I_{ij}$ on every game
of interaction order at most $4$.
\item[(c)] For an array $A$ of $N_A$ coalitions with a column for every feature, the Simpson pair
rule $\hat I^{\,A}_{ij}=\frac16\bigl[g_{ij}(0)+4\,\hat g_{ij}(A)+g_{ij}(1)\bigr]$, with midpoint
$\hat g_{ij}(A)=\frac4{N_A}\sum_{S\in A}(-1)^{\abs{S\cap\{i,j\}}}\,v(S)$, is exact on every game of
interaction order at most $3$ for all pairs ($n\ge5$) if and only if $A$ has strength at least $5$,
and on every game of interaction order at most $4$ ($n\ge6$) if and only if it has strength at
least~$6$.
\end{enumerate}
\end{proposition}

To see why, we build a pair's profile as we built a feature's (Section~\ref{sec:area}). On order
three it is a straight line between the two ends, so their mean is its area. The array estimate is exact
when the array balances the pair with every interacting group of others, $t+2$ features at once
(Appendix~\ref{appx:interactions}).

Pair indices are thus exact one order below the values. Outside this class the array estimate is the
more accurate of the two (Section~\ref{sec:eval-inter}), and ArraySHAP's pair index starts from it.
To the array estimate of each $I_{ij}$ the pair index adds the amount $\delta_i+\delta_j$, where, for $n\ge3$,
$\delta_i=\bigl(r_i-r/(2n-2)\bigr)/(n-2)$. Here $r_i$ is what feature $i$'s estimates lack to add up
to its effect in full context minus its effect alone, and $r$ is the sum of the $r_i$. This is the
smallest change that makes the indices of each feature add up as Proposition~\ref{prop:split}(b)
requires. Like the shift, this orthogonal projection never increases the squared error, and it
leaves an exact estimate unchanged (Lemma~\ref{app:rowsum} in Appendix~\ref{appx:interactions}).

From ArraySHAP's raw values, the check of the interaction order computes two quantities that vanish
on order four, where ArraySHAP and $H(2,2)$ are exact. One is the efficiency gap. The other, for each feature, is ArraySHAP's raw value minus that of $H(2,2)$, which compares the array's
midpoint with the one the end layers predict for a cubic profile. The check fires when either
quantity exceeds the rounding level, and it then proves that in this game a group of five or more
features interacts, so the values are estimates. It does not measure the size of the error, because
the shift removes the part of the error that the gap measures (Equation~\ref{eq:shift}). Nor can any
check certify exactness, since a model can differ from one of order four only on coalitions that
were never evaluated (Online Appendix~1). Section~\ref{sec:eval-inter} reports how the pair index
and the check fared on the benchmarks.

Two worked examples in Appendix~\ref{sec:media-cards} show what an explanation with interactions adds
on two large models. In a photograph of two cats, the cats are complementary for the question ``How
many cats?'' and redundant for ``Is there a cat?'', with pair indices of $+15.6$ and $-5.32$. In
eight sentences of notes, the three sentences that together answer the question form the largest
triple, with an index of $+1.93$, although one of them has a Shapley value of only $-0.03$.

\begin{closing}
For an explanation, this means that we can take the parts alone and in pairs, and the ends of each
pair, at face value for every model. The part in larger groups is exact on order four, and the pair
index on order three. When the check fires, both are estimates. How good such estimates are is an
empirical question, and we take it up in Section~\ref{sec:eval}.
\end{closing}

%% file: sections/07_accuracy.tex
\section{Experiments: Accuracy and Cost When Larger Groups Interact}\label{sec:eval}

In this section we turn from what is proved to what is measured. When groups of five or more
features interact, Theorem~\ref{thm:oa} gives the form of ArraySHAP's error but not its size, which
is what we measure. At equal cost, ArraySHAP was more accurate than the best of 13 sampling and
regression estimators in all 32 tabular settings of this kind, with 12 to 101 features
(Figure~\ref{fig:regime}). The same held on a text and an image classifier
(Table~\ref{tab:headline}). Every estimator ran with ArraySHAP's number of evaluations, and we
scored all of them after the same shift, against exact Shapley values.
Appendix~\ref{appx:experiments} gives the protocol and every setting's numbers.

\subsection{Exact Values Inside the Class, and the Protocol}\label{sec:eval-protocol}

The benchmarks first confirm Theorems~\ref{thm:endlayer} and~\ref{thm:oa}. Inside their classes the
rules returned the exact values on every explanation: $H(2,1)$ on all 480 explanations of boosted
trees of depth 2 and 3, and $H(2,2)$ and ArraySHAP on all 630 of depths 2 to 4. The rest of this
subsection sets out the protocol in brief.

We use three benchmarks whose Shapley values are known exactly (Figure~\ref{fig:regime} names their
data sets and models). The \emph{tree benchmark} has boosted trees of depth 2, 3, 4 and 6 and a
random forest, all regressors, on eight data sets of the shapiq benchmark \citep{shapiq2024} with 8
to 101 features. Such a model's interaction order is at most its depth (Section~\ref{sec:order}),
and its exact values follow from its leaves. The \emph{black-box benchmark} has neural networks,
support-vector machines, nearest-neighbour models and polynomial controls with 12 to 16 features,
and for these we evaluated all $2^n$ coalitions. The \emph{large black-box benchmark} has 30, 79
and 101 features. Its models are support-vector machines, whose Shapley values have a closed form
\citep{quadrashap2026}, and block-additive networks. We call a data set with a model a
\emph{setting}. The tree benchmark has 40 of them, and each setting has 30 explanations and one
fixed set of 20 background rows. Outside ArraySHAP's class lie 32 settings: 14 deep-tree settings
(boosted trees of depth 6 and forests on the seven data sets with 12 or more features), 12
black-box and 6 large black-box settings. The 26 in the tree and black-box benchmarks recur below.
We chose the trees, and the models with at most 16 features, because their exact values can be
computed. Synthetic games complete the evidence. In each of the 1{,}100 \emph{controlled games},
with 16 to 65 features, we add a residual of groups of one chosen size~$k$, from 4 to 24, to a part
of interaction order at most four. Here a setting is one $k$ at one number of features
(Appendix~\ref{appx:exp-controlled}).

\input{tables/06_headline}

The 13 baselines are SVARM, permutation and antithetic permutation sampling, KernelSHAP, Leverage
SHAP, RegressionMSR, kADD-SHAP, PolySHAP and OddSHAP. All except antithetic sampling come from
shapiq~1.8.0 (Appendix~\ref{appx:exp-estimators} gives their configurations). We treat them all
alike. Each is charged once per distinct coalition, evaluates the empty and the full coalition, and
is scored after the shift, which therefore costs no evaluation. The \emph{best baseline} of a
setting is the one with the lowest median error. We choose it after the fact, and this favours the
baselines.

We define the \emph{relative error} of an explanation as the length of its error vector divided by
that of the exact values. Its square is the \emph{normalised squared error}. An \emph{error ratio}
divides a baseline's normalised squared error by a rule's, and in each setting we take medians over
its explanations. A comparison has three \emph{outcomes}. ArraySHAP is \emph{better} than a
baseline when the 95\% bootstrap interval of the median log ratio lies above zero, \emph{worse}
when it lies below, and \emph{not distinguished} otherwise.

\subsection{Accuracy at Equal Cost on Tabular Models}\label{sec:eval-equal}

\begin{figure}[!t]
\centering
\includegraphics[width=\linewidth]{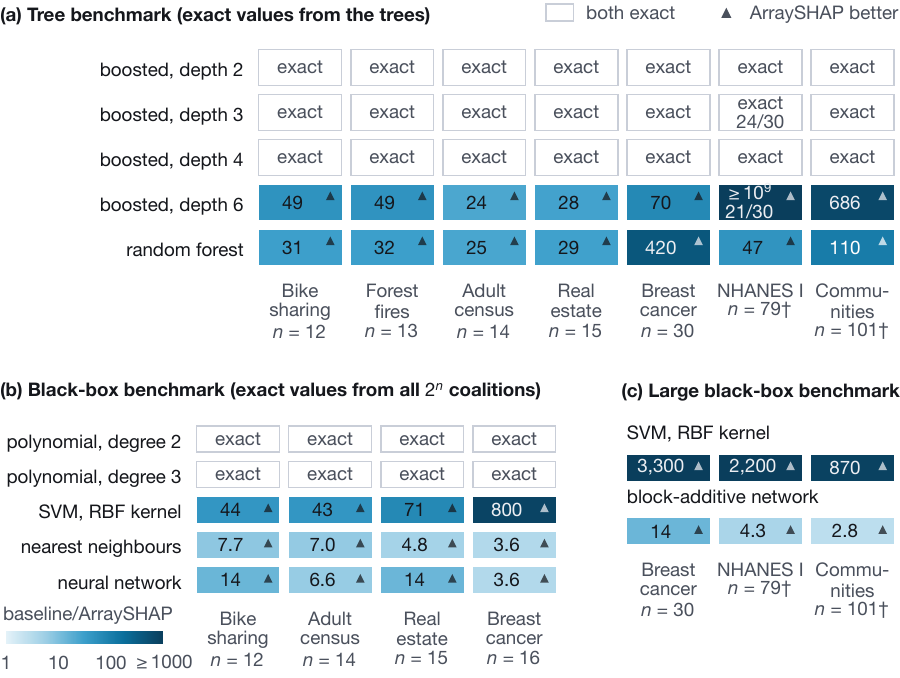}
\caption{ArraySHAP against the best of 13 baselines at equal cost, all shifted; exact values
in (c) in closed form or by blocks. Each cell is the error ratio of Table~\ref{tab:headline} in one
setting. Depths 2 to 4 and polynomials lie inside the class; elsewhere larger groups interact.
Exact: both methods were exact; exact 24/30: the baseline on 24 explanations only. ${\ge}$: a lower
bound, ArraySHAP being exact on the count shown. $\dagger$: PolySHAP-3 not run. Not shown: California
housing, where the rule needs over a quarter of the coalitions.}
\label{fig:regime}
\end{figure}

Outside the class no theorem decides, and there ArraySHAP was better than the best baseline in all
32 settings (Table~\ref{tab:headline}; Figure~\ref{fig:regime} shows every setting). Its advantage
is largest on the support-vector machines and the deep trees, where its own error is smallest. Its
advantage is smallest on the neural networks, the block-additive ones included, and on the nearest-neighbour
models. Could the result rest on the one array we used, or on the seeds of the stochastic
baselines? We redrew the array 8{,}240 times over the 26 settings of the tree and black-box
benchmarks. No outcome changed, and ArraySHAP's median ratio never fell below 2.6. Against each
baseline's best seed on each explanation, ArraySHAP stayed better in all 32 settings, and its
smallest median ratio was 2.1 (Appendix~\ref{appx:exp-equal}). The cheaper rules, too, were
competitive at their own budgets (Appendix~\ref{appx:exp-further}).

\subsection{Text and Image Models: Games Without Background Rows}\label{sec:media}\label{sec:media-game}

Does the result hold on the fixed games where, as Section~\ref{sec:intro-pays} said, accuracy pays
first? On a text and an image classifier it does. At equal cost ArraySHAP was again more accurate
than the best of the 13 baselines (Table~\ref{tab:headline}). In these games we mask a word, blur
an image region or delete a sentence \citep{covert2021removal}, so the value of a coalition is the
model's output on one modified input. There are no background rows, and the estimator is the only
source of error. With 14 to 16 features we could evaluate all coalitions, which gives the exact
values to compare with. In use, ArraySHAP is meant for larger fixed games.

The text classifier is DistilBERT fine-tuned on SST-2, and we explained it on 60 sentences of 14
words from IMDb reviews, using 466 of the 16{,}384 coalitions. Its best baseline was tuned OddSHAP
\citep{fumagalli2026odd}. The image classifier is a vision transformer, and we explained it on 90
photographs divided into 16 regions, using 528 of the 65{,}536 coalitions. Its best baseline was
RegressionMSR \citep{witter2025}.
We also explained the two Qwen models of Appendix~\ref{sec:media-cards}, on nine games of 16
features. That is too few games to tell the methods apart. ArraySHAP had the smaller median error,
but it was not distinguished from RegressionMSR, which was again the best baseline
(Appendix~\ref{appx:exp-equal}).

\subsection{The Pair Index and the Check of the Interaction Order}\label{sec:eval-inter}

How good are the pair index and the check of the interaction order (Section~\ref{sec:int-pairs})?
On the black-box benchmark the pair index had a squared error 8 to 740 times smaller than that of
the best shapiq estimator at equal cost (medians per setting). It was exact on the 240 polynomial
explanations. On all 360 explanations outside the class, its array estimate was more accurate than
the mean of the pair's two ends. On the games of Section~\ref{sec:media} it ranked the exact
strongest pair first in 56 of the 60 sentences, in 78 of the 90 photographs and in all nine Qwen
games, so the pair a user looks at first was mostly the right one. On the sentences and photographs
its median normalised squared errors were 0.044 and 0.067, against 0.44 and 2.0 for the best of
three shapiq estimators \citep{shapiq2024} at the same budget. The check fired on all 4{,}010
explanations outside the class and on none of the 1{,}050 inside it, over the tree and black-box
benchmarks, the controlled games and the text and image classifiers. It fired whatever the error
(Online Appendix~2). In other words, it detects large groups, not large errors.

\subsection{Where ArraySHAP's Accuracy Comes From}\label{sec:eval-source}

What makes ArraySHAP accurate? Both of the ingredients it adds to the end layers, the shared array
and the slopes. FFD-RD has neither, since by Theorem~\ref{thm:oa}(d) it is Simpson's rule with one
array per feature. With each rule at its own budget, ArraySHAP was more accurate than FFD-RD in all
32 settings (Table~\ref{tab:persetting} in Appendix~\ref{appx:exp-equal}, last column). FFD-RD's
adaptive bias correction made it less accurate in 23 of 26 settings. Sharing one array helps. With
12 to 16 features the Simpson rule used 0.53 to 0.69 times FFD-RD's evaluations, and it was more
accurate than FFD-RD in 18 of the 20 settings. The slopes add more. With up to 30 features, at 1.2
to 1.8 times the Simpson rule's evaluations, ArraySHAP's squared error was 2.6 to 239 times smaller
than the Simpson rule's (Appendix~\ref{appx:exp-further}).

Does the advantage lie in the coalitions or in the weights? In both. We fitted the regressions
KernelSHAP, kADD-SHAP, PolySHAP and OddSHAP to ArraySHAP's own coalitions, and in all 26 settings
they were less accurate than its closed-form weights (Appendix~\ref{appx:exp-further}). Would any
table of as many coalitions do? No. We read the midpoint from as many random coalitions as the
array has rows and left the rest of the rule unchanged. This raised ArraySHAP's squared error on
all 600 explanations of the 20 settings outside the class with 12 to 16 features. The factor was
about 61{,}000 in the median setting, and the rule with random coalitions became worse than the
best baseline in all 20. The array gives main effects and interactions of up to four features zero
weight in the midpoint's error, while a random table does not (Online Appendix~2). The error that
remains is mostly the array part of Theorem~\ref{thm:oa}(c), whose median share is 0.94 to 1.00 in
every model family of the tree and black-box benchmarks. On models of interaction order at most
six, such as the boosted trees of depth six, ArraySHAP has no quadrature error at all, because its
constants vanish up to groups of six (Theorem~\ref{thm:oa}(c)). There its whole error is the
array's.

How much does a feature without effect receive outside the class (Section~\ref{sec:hyb-error})?
From ArraySHAP it received at most 2.7\% of the largest exact value on the tree and black-box
benchmarks, where $H(2,2)$ gave up to 36\%. On the controlled games the share was at most 2.3\%
when the interacting groups have up to eight features, and up to 58\% when they have 24.

\begin{figure}[!t]
\centering
\includegraphics[width=\linewidth]{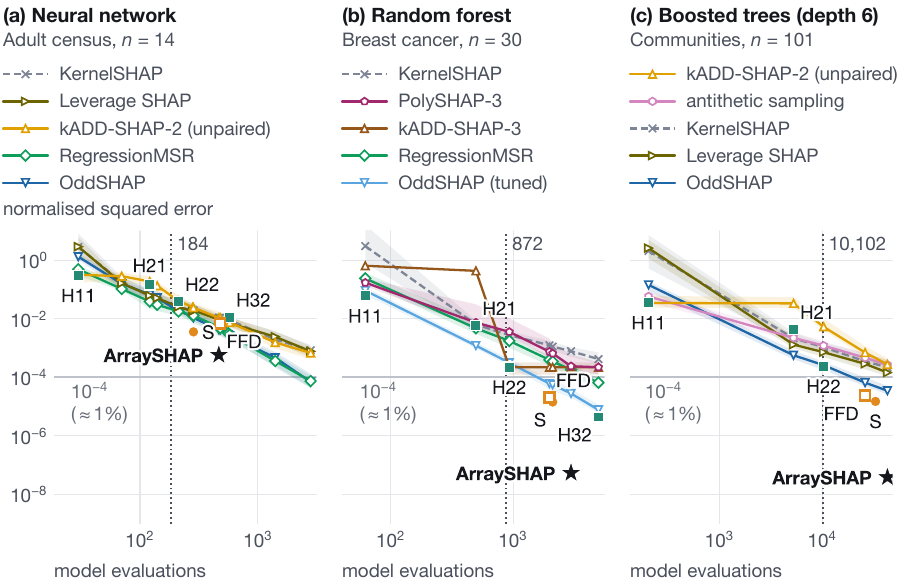}
\caption{Error against evaluations with 14, 30 and 101 features. In each panel ArraySHAP (star)
has the lowest median error of all methods at its budget. Lines: median normalised squared error
over 30 explanations, all estimators shifted, of KernelSHAP (dashed) and the four baselines most
accurate at ArraySHAP's budget, variants of one estimator counted once; tuned OddSHAP: one term
per five coalitions; bands: interquartile range. Points: rules (S: Simpson; FFD: FFD-RD;
H$ab$: $H(a,b)$). Dotted: lower bound for exactness on order four (Theorem~\ref{thm:cost}).}
\label{fig:headline}
\end{figure}

\subsection{Where the Advantage Ends}\label{sec:eval-limits}\label{sec:eval-target}

Where does the advantage end? In three places. The first is rough accuracy. For a rough estimate a
sampling or regression estimator is as cheap as any rule, and the rules pay off at tight targets.
In Figure~\ref{fig:headline} ArraySHAP lies below every curve at its budget, and yet the curves
reach 10\% relative error with no more evaluations. At that target a baseline cost no more than any
of the rules in 54 of the 58 tabular settings. On tree models a baseline stayed as cheap as any rule
in most settings down to 1\%, and at these targets ArraySHAP was not the cheapest method in any
setting. At 0.1\% the rules lead. On the deep trees with 12 to 30 features, wherever a baseline matched
ArraySHAP's median error within the budgets we ran, it needed 2.8 to 6 times ArraySHAP's
evaluations to do so (Appendix~\ref{appx:exp-target}).

The second is very large groups, and the controlled games of Section~\ref{sec:eval-protocol} show
how large. With residual groups of 5 to 8 features, ArraySHAP was better than the best baseline at
every number of features, and its median relative error was at most 1.2\%. With groups of 10 and 12
the outcome depended on the number of features, and from groups of 15 on the best baseline was more
accurate throughout (Figure~\ref{fig:controlled} in Appendix~\ref{appx:exp-controlled}). At these
orders almost all of ArraySHAP's error is the quadrature part of Theorem~\ref{thm:oa}(c), which no
array removes. When the residual is instead a threshold, a group that adds to the output once
enough of its members are present, the best baseline was more accurate in 37 of 54 settings.

The third is independent noise in the coalition values, from 30 features on. In all 20 settings of
the black-box benchmark, ArraySHAP stayed better than the best baseline at every noise level we ran.
On the deep trees with 30 to 101 features its advantage ended within 10\% of the noise level that
its noise factor predicts (Section~\ref{sec:hyb-shift}; Appendix~\ref{appx:exp-further}).
Section~\ref{sec:choose} turns these results, with their three limits, into a choice of method.

%% file: tables/06_headline.tex
\begin{table}[t]
\centering\footnotesize
\setlength{\tabcolsep}{0pt}
\begin{tabular*}{\linewidth}{@{\extracolsep{\fill}}l c c c c c@{}}
\toprule
 & & & explanations & error ratio, & \\
 & & \textbf{ArraySHAP} & with smaller & baseline/ & ArraySHAP's \\
models & features & \textbf{better} & error & ArraySHAP & error (\%) \\
\midrule
boosted trees (depth 6), forests & 12--15 & \textbf{8 of 8} & 100\% & 24--49 & 0.012--0.052 \\
boosted trees (depth 6), forests & 30--101 & \textbf{6 of 6} & 87--100\% & 47--686; ${\ge}10^9$ & exact--0.058 \\
support-vector machines & 12--16 & \textbf{4 of 4} & 100\% & 43--800 & 0.011--0.050 \\
support-vector machines & 30--101 & \textbf{3 of 3} & 100\% & 870--3{,}300 & 0.0019--0.015 \\
neural networks, nearest neighbours & 12--16 & \textbf{8 of 8} & 100\% & 3.6--14 & 0.55--2.9 \\
block-additive neural networks & 30--101 & \textbf{3 of 3} & 73--100\% & 2.8--14 & 0.087--0.59 \\
text classifier, 60 sentences & 14 words & \textbf{1 of 1} & 100\% & 6.7 & 2.1 \\
image classifier, 90 photographs & 16 regions & \textbf{1 of 1} & 91\% & 2.0 & 5.7 \\
\bottomrule
\end{tabular*}
\par\smallskip\parbox{\linewidth}{\footnotesize
Ranges are over the settings of a row. Better: by a 95\% bootstrap interval. Smaller error:
the share of explanations on which ArraySHAP's error was the smaller. Error ratio: the best
baseline's normalised squared error over ArraySHAP's, median of the per-explanation ratios; 100
means a ten times smaller relative error. ArraySHAP's error: its median relative error. ${\ge}10^9$,
exact: ArraySHAP was exact on 21 of 30 explanations.}
\caption{ArraySHAP against the best of 13 sampling and regression estimators (12 from 79
features on), chosen after the fact, where groups of five or more features interact and exact
values are known. Every estimator runs at ArraySHAP's budget and is shifted
(Algorithm~\ref{alg:hybrid}).}
\label{tab:headline}
\end{table}

%% file: sections/08_choosing.tex
\section{Choosing a Method}\label{sec:choose}

Which method should one use, then? The choice follows from what is known before any
evaluation.
{\setlength{\topsep}{3pt}\setlength{\partopsep}{0pt}\setlength{\parskip}{0pt}%
\begin{enumerate}\setlength{\itemsep}{1pt}\setlength{\parsep}{0pt}
\item If all $2^n$ coalitions are affordable, evaluate them all, and the values are exact for
  every model. For trees, a path-based algorithm \citep{lundberg2020} gives exact values at any
  size (Section~\ref{sec:exact}).

\item If the interaction order is known to be at most two, three, four or five, use the end-layer
  rule exact on that order, namely $H(1,1)$, $H(2,1)$, $H(2,2)$ or $H(3,2)$
  (Section~\ref{sec:end-exact}). A paired regression on the coalitions of $H(1,1)$ or $H(2,2)$ is
  exact as well (Section~\ref{sec:end-regression}).
\item If the order is unknown or higher, use ArraySHAP (Algorithm~\ref{alg:hybrid}), provided
  that the game is fixed by kept background rows or deterministic removal, that high accuracy is
  wanted, and that a few times $n^2$ evaluations are affordable. It was the most accurate method at
  its cost (Table~\ref{tab:headline}), except on games dominated by groups of 15 or more features
  (Section~\ref{sec:eval-limits}).

\item For a rough estimate, with about 10\% relative error, use a sampling or regression
  estimator. In nearly every setting one of them was no costlier than any rule
  (Section~\ref{sec:eval-target}).
\item If the background rows are a small random sample and the target is the game on all
  training rows, report the standard error that this sample adds, computed from the predictions
  already made (Section~\ref{sec:exact}). Add background rows before looking for a better
  estimator (Appendix~\ref{appx:exp-benchmarks}).
\item For pair interaction indices, use ArraySHAP's pair index, which needs no further
  evaluation. It is exact when at most three features interact, and it was more accurate than
  shapiq's estimators on tabular models, text and images (Sections~\ref{sec:int-pairs}
  and~\ref{sec:eval-inter}).
\item Use another method in three cases. The first is a model with noisy outputs at large $n$,
  whose noise the rules amplify (for ArraySHAP, beyond about 58 features;
  Section~\ref{sec:hyb-shift}). The second is a threshold model on some of the features, where
  only large groups interact (Sections~\ref{sec:end-beyond} and~\ref{sec:eval-limits}). The third
  is a budget below about $n^2$ evaluations when the order is unknown, since each rule has a fixed
  cost (Table~\ref{tab:ledger}).
\end{enumerate}}

Every rule in this article fixes its coalitions before any prediction, so we know its cost and its
guarantee in advance. The open-source Python library shapcub implements these rules, together with
arrays of strength~5 for up to 512 features, the split of each value into its parts, the pair
index and the check of the interaction order. The library is developed at
\url{https://github.com/gon-uri/shapcub}. The code and data behind every table and figure are at
\url{https://github.com/gon-uri/arrayshap-paper}, which also holds additional notes with the full
account of every experiment.

%% file: sections/09_related.tex
\section{Relation to Previous Work}\label{sec:related}

With the theorems in hand, we can now say precisely how our results relate to earlier methods.
Section~\ref{sec:intro-new} lists what is new and gives the credits.

Regression and sampling estimators approximate the values at any budget. They include KernelSHAP
\citep{lundberg2017,covert2021}, Leverage SHAP \citep{musco2025}, RegressionMSR
\citep{witter2025}, and regressions with interaction terms, namely kADD-SHAP
\citep{pelegrina2023,pelegrina2026}, PolySHAP \citep{fumagalli2026polyshap} and OddSHAP
\citep{fumagalli2026odd}. Theorem~\ref{thm:cost} bounds what any of them needs to be exact
(Section~\ref{sec:cost-values}). After the shift that makes the values add up, the end-layer rules
are themselves regressions of this kind, each on its own coalitions
(Proposition~\ref{prop:regression}). And when the design treats the features alike, the closed
form of KernelSHAP's constrained solution \citep[Equation~8]{covert2021} already reduces to an
equal shift of the unconstrained one.

The closest predecessors are designs of experiments, namely the permutation designs of
\citet{yang2024} and the fractional-factorial rule FFD-RD of \citet{zhou2026}. Zhou et al.\ prove
that FFD-RD is exact on order four with at most $4n^2-4$ coalitions, and they add an adaptive
correction for other models (Section~\ref{sec:eval-source}). They assume $v(\emptyset)=0$ and state
no lower bound. By Theorem~\ref{thm:cost}, exactness on order four needs about $n^2$ coalitions, so
their design grows at the right rate. Theorem~\ref{thm:oa}(d) tells us what FFD-RD is, for every
game and whatever $v(\emptyset)$: Simpson's rule, with the midpoint of each feature taken from a
separate array of strength three. If we share one array of strength five among all features and
take the slopes at the two ends as well, we obtain ArraySHAP (Table~\ref{tab:boundary}). Two-level
designs also estimate Banzhaf main effects and pair interactions
\citep{kim2025cube}.

The last step of ArraySHAP, the shift, has the lineage traced in Section~\ref{sec:hyb-shift}.
ViT-Shapley applies the same shift to its network's output, as FastSHAP does
\citep{covert2023vit}. The shift has a known drawback: a feature without effect can receive a
non-zero value (\citealp{alonsomeijide2015}; Section~\ref{sec:hyb-error}).

Our rules are quadrature rules on Owen's integral (Section~\ref{sec:area}). \citet{mitchell2022}
apply kernel herding and Bayesian quadrature over permutations instead. An
average over a family of orderings gives exact values on order~$t$ precisely when the reversed
family is $t$-restricted min-wise independent \citep{broder2000}. Lower bounds on the size of such
a family \citep{norin2001,itt2003} match the count for one feature, whereas
Theorem~\ref{thm:cost} counts all features jointly (Online Appendix~1). ShaplEIG
\citep{rundel2026shapleig} and ShapleyOG \citep{rundel2026shapleyog}
learn a Gaussian-process surrogate of the game (Appendix~\ref{appx:exp-further}).

The library shapiq collects estimators of the Shapley interaction index and of related indices
\citep{shapiq2024}. Faith-Shap defines another index, which it takes from the most faithful
polynomial approximation of the game \citep{tsai2023faithshap}. Removal-based explanations define
their game by the way features are removed \citep{covert2021removal}. For images they grey out, blur
or drop regions \citep{ribeiro2016,fong2017,jain2022}, and for text they remove sentences or other
units of the input \citep{cohenwang2024,paes2025,enouen2024textgenshap}. The two ends of a pair
(Section~\ref{sec:int-split}) are not new. ArchDetect scales, squares and averages them
\citep{tsang2020}, and MoXI uses them as pair interactions, one with all other patches absent and
one with all present \citep{sumiyasu2024}.

%% file: sections/10_conclusion.tex
\section{Limitations and Conclusion}\label{sec:limitations}

Before we conclude, we collect the limits. ArraySHAP's advantage ends in the three places described
in Section~\ref{sec:eval-limits}. At rough accuracy, sampling is as cheap. Where very large groups
of features interact, the best baseline can be more accurate. And from 30 features on, enough noise
in the coalition values ends the advantage (Section~\ref{sec:hyb-shift}). On the nine games of the
two Qwen models we could not distinguish ArraySHAP from the best baseline, and nine games are too
few to decide (Section~\ref{sec:media-game}).
For a threshold model whose threshold lies beyond the end layers, the end-layer rules give every
feature the same value (Theorem~\ref{thm:beyond}). That answer is wrong when the model counts only
some of the features (Online Appendix~2). We make every comparison against exact values, so the
evidence is limited to models whose exact values can be computed (Section~\ref{sec:eval-protocol}).
Beyond 16 features, the evidence on trained models rests on trees and on the six settings of the
large black-box benchmark.

Three questions remain open. First, is each bound attained for infinitely many $n$, from order
three for values and from order $k+2$ for indices of size $k$? Second, why is ArraySHAP accurate
when groups of seven or more features interact? Its error constants do not predict this
(Section~\ref{sec:hyb-error}). And third, can an estimator built on the exact end-layer readings
keep ArraySHAP's advantage below about $n^2$ evaluations?

We now know, to leading order in $n$, what an interaction order costs. On order four the price is
of order $n^2$ evaluations for Shapley values and $n^3$ for pair indices
(Theorems~\ref{thm:cost} to~\ref{thm:endlayer}), and end-layer rules pay this price with
closed-form weights. One orthogonal array, shared by all features, turns $H(2,2)$ into ArraySHAP,
which is exact on order four. One shift makes its values add up, and the same evaluations show how
the features act alone, in pairs and in larger groups. When larger groups interact and the cost is
equal, ArraySHAP was more accurate than the best of 13 estimators in all 32 tabular settings, and
on a text classifier and an image classifier (Section~\ref{sec:eval}).

%% file: appendix/appendix.tex
\numberwithin{equation}{section}
\input{appendix/A0_examples}
\input{appendix/A1_experiments}
\input{appendix/A_guide}
\input{appendix/B_cost}
\input{appendix/C_endlayer}
\input{appendix/D_hybrid}
\input{appendix/E_interactions}

%% file: appendix/A0_examples.tex
\section{Two Worked Examples: An Image and a Text Explanation}\label{sec:media-cards}\label{appx:examples}

This appendix shows, on two large models, what an explanation with interactions contains and how to
read it: the Shapley values, the strongest interactions, and the inputs behind an interaction.
Qwen3-VL-2B-Instruct, a vision-language model, answers two questions about a photograph
(Section~\ref{appx:examples-image}); Qwen3.5-4B, a language model, answers a question about eight
sentences of notes (Section~\ref{appx:examples-text}); Section~\ref{appx:examples-reading} says what
both examples show about reading interactions. Both are illustrations: with nine and eight features
all coalitions were evaluated, so every number here is exact for its game, and the evidence for
ArraySHAP's accuracy on image and text models is the benchmark of Section~\ref{sec:media}. Online
Appendix~2 gives the protocol (models, inputs and outputs), further numbers, and runs on other
wordings, photographs, removals and models.

\subsection{The Image Example}\label{appx:examples-image}

\begin{figure}[p]
\centering
\includegraphics[width=\linewidth]{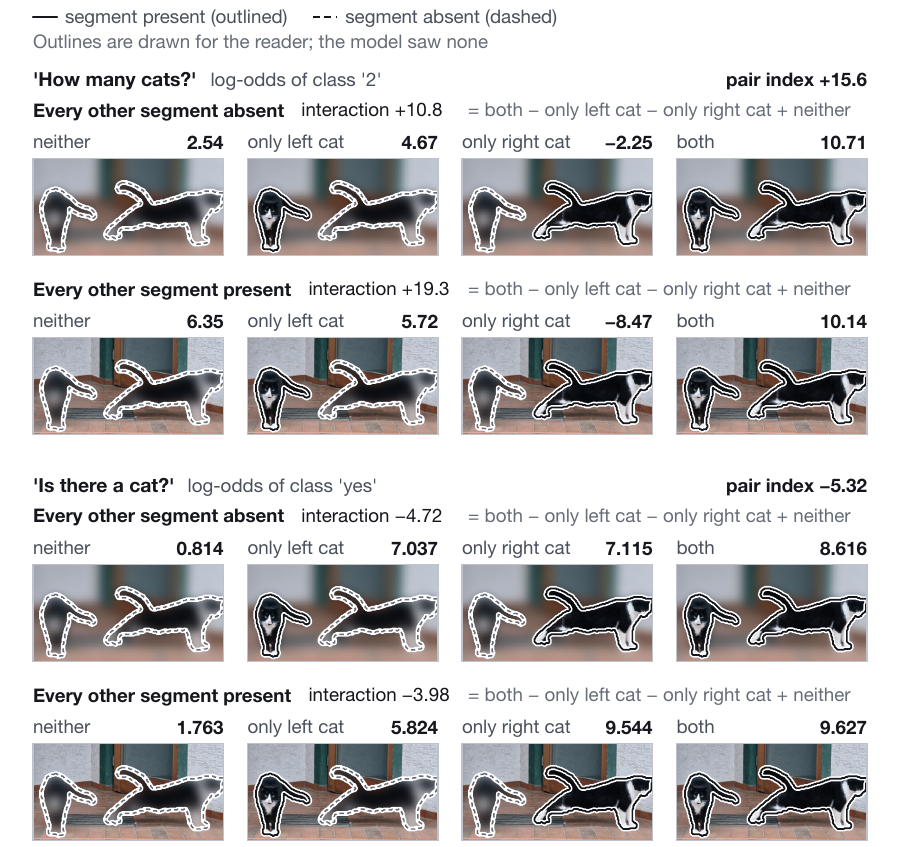}
\caption{The image example (Qwen3-VL-2B-Instruct): the same two cats, complementary for counting
(positive pair index) and redundant for presence (negative). Features: nine regions (segments in the
figure), each cat one, blurred when absent. Each block shows the four coalitions of the two cats, with
the other regions blurred, then present; each cell is the model's input and its output, the log-odds
of the first answer token. The pair index averages the pair's interaction over all coalitions of the
other regions; all 512 coalitions were evaluated per question, so it is exact.}
\label{fig:cards}
\end{figure}

Qwen3-VL-2B-Instruct is shown a photograph of two cats and asked two questions, ``How many cats?''
and ``Is there a cat?''. The explanation shows that the same two cats act together in opposite ways.
For counting they are complementary: each cat raises the log-odds of ``2'' more when the other cat is
present. For presence they are redundant: one cat already makes the answer yes, so the second adds
less than it would alone. The features are nine regions of the photograph, each cat one, and a region
is blurred when absent; the output is the log-odds of the first answer token, ``2'' or ``yes''.
Figure~\ref{fig:cards} shows, for each question, the four inputs that differ only in the two cats,
first with the other regions blurred and then with them present, and the model's output on each.

The cats' interaction is read from the four outputs in one row of the figure: both cats, minus
only the left cat, minus only the right cat, plus neither. For ``How many cats?'' it is $+10.8$ with
the other regions blurred and $+19.3$ with them present; their pair index, which averages it over all
coalitions of the other regions, is $+15.6$, the largest of the 36 pairs. For ``Is there a cat?'' the
interaction is $-4.72$ and $-3.98$, and the pair index $-5.32$, again the largest in absolute value.
These numbers explain blurring, and a blurred cat is not gone for this model: with only the two cats
blurred, the log-odds of ``2'' is still $+6.35$.

\subsection{The Text Example}\label{appx:examples-text}

\begin{figure}[p]
\centering
\includegraphics[width=\linewidth]{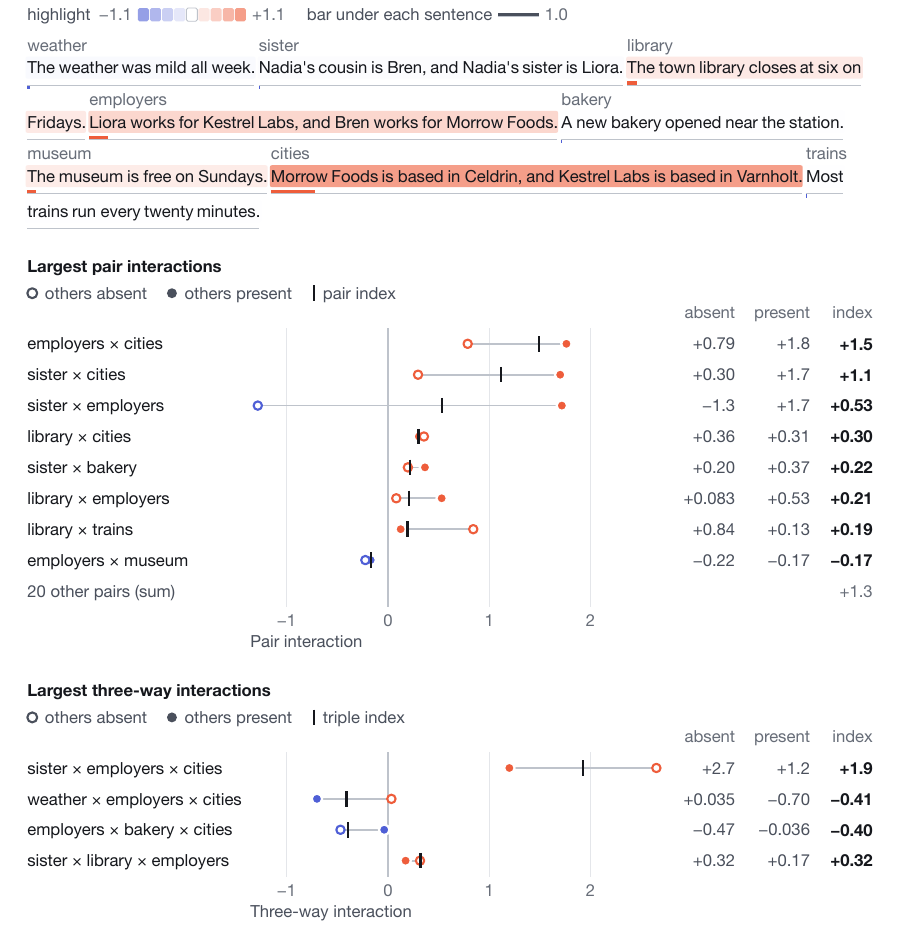}
\caption{The text example (Qwen3.5-4B). Numbers are log-odds in nats of the reply ``Nadia's sister
works in Varnholt'' against ``\ldots{} in Celdrin''. Features: eight sentences, deleted when absent;
all 256 coalitions were evaluated. Top: each sentence highlighted by its Shapley value and underlined
by a bar of the value's size. Middle and bottom: the eight largest pairs and four largest triples by
absolute index, with their interaction when the others are absent and present. The sister sentence
is almost uncoloured (value $-0.03$) yet part of the largest triple (index $+1.93$; next $0.41$).}
\label{fig:example-text}
\end{figure}

Qwen3.5-4B reads eight sentences of notes with invented names and is asked ``Does Nadia's sister work
in Varnholt or in Celdrin?''. Three sentences form a chain that answers it: the sister sentence
(Nadia's sister is Liora), the employers sentence (Liora works for Kestrel Labs) and the cities
sentence (Kestrel Labs is based in Varnholt). Each also names a link of a competing chain (Nadia's
cousin Bren, Morrow Foods, Celdrin), and the other five are distractors. The explanation shows that
the answer rests on the three facts together, which the Shapley values alone hide: the sister sentence
has a value close to zero. The features are the eight sentences, deleted when absent; the output is
the log-odds of the reply ``Nadia's sister works in Varnholt'' against ``Nadia's sister works in
Celdrin''. The full text gives $+2.41$, a probability of 0.92 for Varnholt against Celdrin; the empty
text gives $+0.58$, so it is not neutral. Figure~\ref{fig:example-text} shows the Shapley values and
the largest pair and three-way interactions.

The three facts form the largest three-way interaction of the 56 triples: $+2.65$ with the other five
sentences deleted, $+1.20$ with them present, and a Shapley interaction index of $+1.93$
\citep{grabischroubens1999}; no other triple has an index larger than 0.41 in absolute value. The
outputs themselves show the interaction: with the distractors deleted, the three facts together raise
the output from $+0.58$ to $+1.65$, while every pair of them stays at or below $+0.59$; the sister and
employers sentences alone give an output of $-1.71$.

The Shapley values do not show this. The cities sentence has the largest value ($+1.06$) and the
employers sentence $+0.44$, but the sister sentence, which the question needs logically, has
$-0.03$.\footnote{The value holds for this wording: in five of seven variants the sister sentence's
value exceeded every distractor's (Online Appendix~2).} That is about the size of three of the five
distractors ($-0.06$ to $-0.01$) and below the other two (library $+0.23$, museum $+0.21$). Yet
deleting the sister sentence from the full text lowers the output from $+2.41$ to $+0.98$; without it
the model still favours Varnholt, as it does on the empty text. The sentence's value alone hides its
part in the largest interaction.

\subsection{Reading Interactions}\label{appx:examples-reading}

Both examples read a pair through three numbers: its interaction with the other features absent and
with them present, the two ends of Section~\ref{sec:int-split}, and its pair index. The ends say how
the pair acts when everything else is removed and when everything else is kept; the index says how it
acts on average over all coalitions of the others, and it need not lie between the ends: for ``Is
there a cat?'' the ends are $-4.72$ and $-3.98$, and the index is $-5.32$.

The ends differ only when the pair is part of a larger interacting group. In the text example, the
interaction of the sister and employers sentences is $-1.28$ with the other six sentences deleted,
$+1.37$ with only the cities sentence added, and $+1.72$ with all six present; the step from $-1.28$
to $+1.37$ is the three-way interaction, $+2.65$. All three pairs of facts interact more strongly with
the other sentences present than absent. A Shapley value folds all of this into one number. It can
therefore hide a feature's part in a group, as the sister sentence's value of $-0.03$ does, and it
cannot show that a pair is complementary for one question and redundant for another, as the two cats
are.

%% file: appendix/A1_experiments.tex
\section{Experimental Protocol and Results for Every Setting}\label{appx:experiments}

This appendix is the reference for the experiments of Section~\ref{sec:eval}. It gives the protocol
in short (Section~\ref{appx:exp-benchmarks}), the numbers of every setting behind
Table~\ref{tab:headline} and Figure~\ref{fig:regime} (Section~\ref{appx:exp-equal}), the further
comparisons that the main text states in a sentence each (Section~\ref{appx:exp-further}), the
evaluations needed to reach a target (Section~\ref{appx:exp-target}) and the controlled games
(Section~\ref{appx:exp-controlled}). Online Appendix~2 has the full protocol, the controls and a longer
account of most of the experiments, and Section~\ref{appx:exp-further} gives its six comparisons in full.

\subsection{Benchmarks, Estimators and Scoring}\label{appx:exp-benchmarks}\label{appx:exp-estimators}

The \emph{tree benchmark} has eight data sets of the shapiq benchmark \citep{shapiq2024}, with 8 to
101 features. On each we trained boosted trees of depth 2, 3, 4 and 6 and a random forest of depth
at most 8, all regressors. Each of the 40 settings explains the first 30 rows of a random test
split, 1,200 explanations with exact values from the leaves.

The \emph{black-box benchmark} uses four of the data sets, with 12 to 16 features (16 of the 30 of
breast cancer). On each it has a neural network with two hidden layers of 64 units, a support-vector
machine with an RBF kernel, a 10-nearest-neighbour model and, as controls, polynomial ridge
regressions of interaction order two or three. The first three have interaction order 6 to 16; all
$2^n$ coalitions were evaluated: 600 explanations. The \emph{large black-box benchmark} explains the
rows of the tree benchmark on its data sets with 30, 79 and 101 features: 180 explanations. Its
models are support-vector
machines, whose Shapley values have a closed form \citep{quadrashap2026}, and block-additive
networks, sums of networks on disjoint blocks of at most 15 features.

In these three benchmarks a coalition's value
averages the model's output over 20 background rows, so one
evaluation costs 20 predictions. Each setting has one set of 20 background rows, so every
measurement concerns a
fixed game. A sampled background is a different question. Against the game on all training rows,
explanations on 20 sampled rows had median
relative errors of 16 to 75\% on tree models with 8 to 30 features, far above ArraySHAP's error; for
such explanations more background rows help, and a more accurate rule does not.

The text classifier is DistilBERT fine-tuned on SST-2. Its 60 games are the first sentences of
reviews of the IMDb test set with exactly 14 words; an absent word is masked, and
the output is the log-odds of the class predicted on the full sentence. The image classifier is a
vision transformer on 90 photographs of Imagenette, each cut into 16
regions that are blurred when absent, with the log-odds of the predicted class as
output. The controlled games are described in Section~\ref{appx:exp-controlled}.

The 13 baselines are SVARM, permutation sampling, antithetic permutation sampling, which pairs each
permutation with its reverse, KernelSHAP with shapiq's own solver, Leverage SHAP, RegressionMSR,
kADD-SHAP of order two, paired and unpaired, and of order three (kADD-SHAP-3), PolySHAP of order
three (PolySHAP-3) and OddSHAP in three configurations. All but antithetic sampling come from
shapiq~1.8.0 (Online Appendix~2). OddSHAP runs in its default configuration and in two more, of
which the tuned one fits one term per five coalitions.
Stochastic baselines are scored by their mean normalised squared error over three seeds per
explanation (one for the trees above 30 features). PolySHAP-3 was
not run at 79 and 101 features, where its cost exceeded our compute budget; with 30
features or fewer it was never the best baseline at ArraySHAP's budget, where it was less accurate
than kADD-SHAP-3 on every tree setting; kADD-SHAP-3 was run at every size.

The relative error of an explanation is the length of its vector of errors divided by the length of
the vector of exact values, and its square is the normalised squared error. An estimate counts as
exact when its normalised squared error is below $10^{-16}$. Comparisons are paired by explanation:
an error ratio divides a baseline's normalised squared error by a rule's on the same explanation,
and per setting we take the median over its explanations: 30, or the 60 sentences and 90 photographs
of the two classifiers. ArraySHAP is \emph{better} than a
baseline when the 95\% bootstrap interval of the median log error ratio, resampling explanations,
lies above zero, \emph{worse} when it lies below, and \emph{not distinguished} otherwise. Across
settings we give counts and ranges.

Time follows evaluations: at equal evaluations the time spent in the model was about the same for
every method. Beyond it, on the support-vector machine with 101 features, ArraySHAP's
arithmetic took under 0.1~s per explanation, as did antithetic sampling, against about one to two
minutes for OddSHAP, SVARM and kADD-SHAP. The runs shared their machines, so these times are orders
of magnitude only (Online Appendix~2).

\subsection{Accuracy at Equal Cost in Every Setting}\label{appx:exp-equal}

Table~\ref{tab:persetting} is the headline table with one row per setting: each range of
Table~\ref{tab:headline} can be read off its block of rows, and each cell of
Figure~\ref{fig:regime} outside the class is one of its ratios, one of them rounded further, as the
note under the table says. ArraySHAP was better than the best
baseline in every row; on the two classifiers its error was the smaller on all 60 sentences and on
82 of the 90 photographs. The last two columns add what the headline table does not show: the ratio
when each stochastic baseline is given its first seed only, and the comparison with FFD-RD at
FFD-RD's own budget (Section~\ref{sec:eval-source}).

\input{tables/A1_persetting}

Two controls ask whether the result rests on a choice of ours. The first is the array: every
result uses one array per number of features, its columns assigned to the features by a seed, the
index of the explained row (Remark~\ref{app:rem-arrays-used}). It was redrawn 400 times in each of the 20 settings
with 12
to 16 features
and 40 times in each of the six deep-tree settings with 30 to 101. The array changed no outcome:
ArraySHAP
stayed better than the best baseline in all 8{,}240 redrawn arrays, and its median ratio never fell
below 2.6. The second is the scoring of the seeds. Scoring a stochastic baseline by the median of
its seeds, by any single seed, or by its best
seed on each explanation left ArraySHAP better than the best baseline in all 32 settings, with a
smallest median ratio of 2.1 against the best-seed oracle. Online Appendix~2 reports both controls, and
the tail of the error over the explanations of each setting.

The nine games of the two Qwen models, six on photographs and three on texts, are too few to decide.
On them ArraySHAP was
not distinguished from
RegressionMSR, again the best baseline: its median relative error was 7.1\% against 9.4\% on the images and 3.1\% against 3.6\% on
the texts, median ratios of 1.8 and 1.4 (Online Appendix~2). Every game lies outside its class, as the
check of Section~\ref{sec:int-pairs} showed.

\subsection{Further Comparisons}\label{appx:exp-further}

This section gives in full six comparisons that the main text states in a sentence each
(Sections~\ref{sec:hyb-error}, \ref{sec:eval} and~\ref{sec:related}):
FFD-RD with and without its correction, regressions on ArraySHAP's coalitions, an estimator outside
the 13, the cheaper rules, the effect of the shift, and noise.

The first is FFD-RD, without and with its correction. Each rule at its own budget, ArraySHAP was
more accurate than FFD-RD in all 32 settings (Table~\ref{tab:persetting}, last column).
Its squared error was 3.1 to 85 times smaller with 12 to 16 features, at 0.97 to 1.03
times FFD-RD's evaluations, and 16 to over 800 times smaller with 30 to 101 features, at 1.5 to 1.9
times; in the one setting where ArraySHAP was exact on the median explanation the table gives a
lower bound.
In the 26 settings of the tree and black-box benchmarks, FFD-RD with the adaptive bias correction of
\citet[Algorithm~2]{zhou2026} was less accurate than without it in 23, as in the comparison of
\citet[second version, Appendix~D.6]{fumagalli2026odd}. ArraySHAP was better than the
corrected rule in all 26, by a factor of 7.4 in the closest. Without the correction, FFD-RD
is Simpson's rule with one array per feature (Theorem~\ref{thm:oa}(d)). With 12 to 16 features the
Simpson rule with one shared array, at 0.53 to 0.69 times FFD-RD's evaluations, was more accurate than
FFD-RD in 18 of the 20 settings, by error ratios of up to 2.9, and not distinguished in the other 2.
The slopes add more. At 1.2 to 1.8 times the Simpson rule's evaluations, ArraySHAP's squared error
was 2.6 to 239 times smaller than the Simpson rule's with up to 30 features, and at least 70 times
with 79 and 101.

The second separates the coalitions from the weights. Fitted to ArraySHAP's own coalitions,
each with its own weights, the regressions KernelSHAP, kADD-SHAP, PolySHAP and OddSHAP were less
accurate than ArraySHAP's closed-form weights in all 26. The most accurate of them was less
accurate by median
error ratios of 1.4 to 15 with up to 16 features and of 44 to over $10^9$ from 30 features on. With
the
weighting too chosen per setting, ArraySHAP was better than the most accurate regression in 25
and not distinguished in one.

The third is with an estimator of another kind, the Gaussian-process estimator ShaplEIG
\citep{rundel2026shapleig}. In the nine black-box settings outside the class on which it was run,
ArraySHAP was better than ShaplEIG in seven, by median error ratios of 1.17 to 111, not
distinguished from it in two, where the ratios are 1.07 and 1.20, and worse in none.
ShaplEIG is not among the 13 baselines of the headline count and is reported apart, because it has
one seed, was run on settings with 12 to 16 features only, and took a median of 614~s per
explanation against 0.00037~s for ArraySHAP's arithmetic. With ShaplEIG
among the baselines of these nine settings, ArraySHAP is not better in every setting: it is better
than the best baseline in 24 of the 26 settings of the tree and black-box benchmarks outside its
class and not distinguished from ShaplEIG in 2, the networks on Adult census and breast cancer
(Online Appendix~2).

The fourth is the cheaper rules, which were also competitive at their own budgets. $H(1,1)$ was
better than the best
baseline in 22 of the 32 tree settings outside its class, those of depth three or more, and worse in
one. The Simpson rule was better in all 10
deep-tree settings with up to 30 features and all 12 black-box settings, and $H(2,1)$ on the deep
trees with up to 15 features and on the support-vector machines with up to 30. $H(2,2)$ was better
in 4, not distinguished in 14 and worse in 8 of the 26 settings. $H(3,2)$, exact on order five, had
lower median error than ArraySHAP on the eight deep-tree settings with 12 to 15 features, at 378
to 697 evaluations against 410 to 496. It had higher median error than the best baseline in 6 of
the 8
network and nearest-neighbour settings, where ArraySHAP was better in all 8.

The fifth is the effect of the shift, which lowers the squared error of every rule
(Equation~\ref{eq:shift}), by different amounts.
In the 26 tree and black-box settings outside the class, where ArraySHAP's raw values nearly add
up, the shift divided its median squared error by 1.07 (median over the settings), against 1.25 to
1.38 for $H(1,1)$, $H(2,1)$, $H(2,2)$ and the Simpson rule and 1.28 for FFD-RD. Yet ArraySHAP
stayed more accurate than $H(2,2)$, the Simpson rule and FFD-RD in all 26.

The sixth is noise in the coalition values, which limits ArraySHAP from 30 features on.
With independent noise in every
value, ArraySHAP, the least noisy of all methods with 12 to 16 features, stayed better
than the best baseline at every level up to ten times the root mean square Shapley value in all 20
black-box settings. On the deep trees its advantage ended at a noise standard deviation of 1.0 to
1.6\% of that size with 30 features, 0.021 to 0.039\% with 79 and 0.18 to 0.29\% with 101, within
10\% of the level that its noise factor predicts (Section~\ref{sec:hyb-shift}).

\subsection{Evaluations to a Target}\label{appx:exp-target}

A method reaches a target at the smallest budget run at which its median error met it. The targets
are 10\%, 3\%, 1\% and 0.1\% relative error (normalised squared errors $10^{-2}$ to $10^{-6}$). The
baselines were run at the rules' budgets and, except on the trees with 79 and 101 features, on
denser grids; a rule cheapest where no baseline was run up to twice its budget is marked
\emph{right-censored}: a baseline might have been cheaper.

At 10\% a baseline was no costlier than
every rule in 38 of the 40 tree settings, 10 of the 12
black-box settings and all six large black-box settings, 54 of 58 in all, most often antithetic
sampling. On tree
models ArraySHAP was the cheapest
method in no setting at 10\%, 3\% or 1\%. At 3\% and 1\% a baseline was as cheap as every rule in 29
and 30 of the 40 settings and cheaper in 22 and 17, in half of these by two evaluations or
fewer, mostly on depth-2 trees, where antithetic sampling is exact at $2n$ evaluations.

At 0.1\% the rules lead. An end-layer rule was the cheapest method or tied in 15 of the 24 tree
settings of order at most four; in 8 of the other 9, all depth-2 trees, antithetic sampling
was cheaper by two evaluations. On the deep trees with 12 to 30 features a baseline first
matched ArraySHAP's median error at 2.8 to 6 times its evaluations in 5 of the 10 settings,
and none had matched it at 2 to 4 times in the other 5. With 30 or more features ArraySHAP
reached 0.1\% where no baseline did in 3 of the 6 settings, two of them right-censored. On
the black-box models a rule was the single cheapest method at 3\% in 9 of the 12 settings,
ArraySHAP in 4, and at 1\% the cheapest or tied in 7 of the 10 settings in which any method
reached the target. Of these 16 results, three are right-censored (Online Appendix~2).

\subsection{Controlled Games}\label{appx:exp-controlled}

\begin{figure}[!t]
\centering
\includegraphics[width=\linewidth]{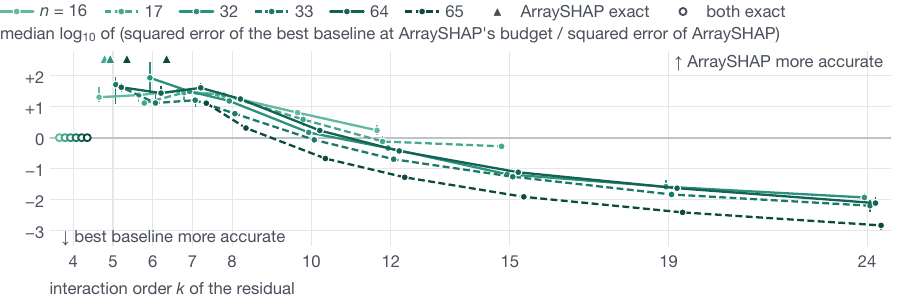}
\caption{Controlled games (a part of order at most four plus a residual of groups
of size $k$): ArraySHAP against the best baseline at its budget, every estimator shifted.
Point: median over 20 games of $\log_{10}$ of the baseline's
normalised squared error over ArraySHAP's (above zero: ArraySHAP more accurate); bars: bootstrap
95\% intervals; lines: number of features $n$.
Open circles: both exact; triangles: ArraySHAP exact on the median game. ArraySHAP is more accurate
up to $k=8$ at every $n$, the best baseline from $k=15$ on.}
\label{fig:controlled}
\end{figure}

This section describes the controlled games and gives the outcome for every size of the residual's
groups and every number of features (Figure~\ref{fig:controlled}).
Each controlled game is a
part of interaction order at most four plus a residual made of groups of one size~$k$, scaled so
that the
residual's Shapley values have 0.3 times the length of those of the low-order part. The games have
16, 17, 32, 33, 64 or 65 features, and a setting
is one $k$ at one number of features, with 20 games. There are 1{,}100 such games, with 16 to 65
features and $k$ from 4 to 24. The baselines are OddSHAP in two configurations, kADD-SHAP-3 and
antithetic
sampling. At its own budget ArraySHAP was better than the best of them in
all 24 settings with $k$ from 5 to 8, with a median
relative error of at most 1.2\% and median ratios of 2.0 to over $10^{12}$. At $k=10$ and $12$ the
outcome depended on the number of features, and from $k=15$ on the best baseline was more accurate in
every setting. At these orders almost all
of ArraySHAP's
error is the quadrature part of Theorem~\ref{thm:oa}(c), which no array removes. With a threshold
residual instead, a group of 8 or 12 features, or of all features with an effect, that adds to the
output once enough of its members are present, the best baseline was more accurate in 37 of 54
settings. Online Appendix~2 gives the outcome and the errors of both methods in every setting, the
threshold games and a sweep of the residual's amplitude.

%% file: tables/A1_persetting.tex
\begin{table}[p]
\centering\scriptsize
\setlength{\tabcolsep}{2.6pt}
\begin{tabular*}{\linewidth}{@{\extracolsep{\fill}}l l r r r l r l r r r@{}}
\toprule
 & & & \multicolumn{2}{c}{ArraySHAP's} & & its & error ratio & smaller & one & FFD- \\
model & data set & $n$ & budget & error & best baseline & error & [95\% interval] & error & seed & RD \\
\midrule
depth 6 & bike sharing & 12 & 410--412 & 0.037 & kADD-SHAP-3 & 0.22 & 49 [31, 65] & 100\% & 49 & 9.7 \\
depth 6 & forest fires & 13 & 438 & 0.024 & kADD-SHAP-3 & 0.19 & 49 [22, 84] & 100\% & 49 & 9.1 \\
depth 6 & Adult census & 14 & 466 & 0.031 & kADD-SHAP-3 & 0.17 & 24 [21, 47] & 100\% & 24 & 7.1 \\
depth 6 & real estate & 15 & 496 & 0.016 & kADD-SHAP-3 & 0.10 & 28 [13, 49] & 100\% & 28 & 3.1 \\
forest & bike sharing & 12 & 410--412 & 0.052 & kADD-SHAP-3 & 0.27 & 31 [24, 45] & 100\% & 31 & 6.5 \\
forest & forest fires & 13 & 438 & 0.037 & kADD-SHAP-3 & 0.18 & 32 [21, 44] & 100\% & 32 & 7.5 \\
forest & Adult census & 14 & 466 & 0.035 & kADD-SHAP-3 & 0.22 & 25 [17, 36] & 100\% & 25 & 7.1 \\
forest & real estate & 15 & 496 & 0.012 & kADD-SHAP-3 & 0.083 & 29 [20, 51] & 100\% & 29 & 4.3 \\
\addlinespace
depth 6 & breast cancer & 30 & 2{,}978 & 0.058 & OddSHAP-t & 0.36 & 70 [11, 283] & 87\% & 68 & 93 \\
depth 6 & NHANES\,I & 79 & 39{,}088 & exact & OddSHAP & 0.065 & $\ge10^{9}$ & 97\% & $\ge10^{9}$ & $\ge10^{9}$ \\
depth 6 & communities & 101 & 43{,}070 & 0.020 & OddSHAP & 0.59 & 686 [477, 1{,}300] & 100\% & 686 & 305 \\
forest & breast cancer & 30 & 2{,}978 & 0.023 & OddSHAP-t & 0.53 & 416 [232, 1{,}100] & 100\% & 418 & 541 \\
forest & NHANES\,I & 79 & 39{,}088 & 0.0056 & OddSHAP & 0.033 & 47 [10, 324] & 100\% & 47 & 410 \\
forest & communities & 101 & 43{,}070 & 0.043 & OddSHAP & 0.38 & 110 [55, 144] & 100\% & 110 & 90 \\
\addlinespace
SVM & bike sharing & 12 & 410--412 & 0.050 & kADD-SHAP-3 & 0.37 & 44 [39, 65] & 100\% & 44 & 10 \\
SVM & Adult census & 14 & 466 & 0.026 & kADD-SHAP-3 & 0.17 & 43 [37, 56] & 100\% & 43 & 9.3 \\
SVM & real estate & 15 & 496 & 0.011 & kADD-SHAP-3 & 0.10 & 71 [43, 102] & 100\% & 71 & 13 \\
SVM & breast cancer & 16 & 528 & 0.016 & kADD-SHAP-3 & 0.44 & 800 [616, 1{,}100] & 100\% & 800 & 85 \\
\addlinespace
SVM & breast cancer & 30 & 2{,}978 & 0.014 & OddSHAP & 0.74 & 3{,}300 [1{,}100, 4{,}900] & 100\% & 2{,}400 & 540 \\
SVM & NHANES\,I & 79 & 39{,}088 & 0.0019 & OddSHAP & 0.090 & 2{,}200 [550, 4{,}100] & 100\% & 2{,}300 & 650 \\
SVM & communities & 101 & 43{,}070 & 0.015 & OddSHAP & 0.47 & 870 [420, 2{,}300] & 100\% & 810 & 810 \\
\addlinespace
network & bike sharing & 12 & 410--412 & 0.71 & OddSHAP-t & 2.4 & 14 [12, 17] & 100\% & 12 & 14 \\
network & Adult census & 14 & 466 & 2.4 & OddSHAP & 6.5 & 6.6 [4.6, 9.1] & 100\% & 7.1 & 10 \\
network & real estate & 15 & 496 & 0.55 & OddSHAP-t & 2.0 & 14 [8.4, 18] & 100\% & 14 & 7.9 \\
network & breast cancer & 16 & 528 & 2.5 & OddSHAP & 5.1 & 3.6 [2.9, 4.4] & 100\% & 3.5 & 6.3 \\
kNN & bike sharing & 12 & 410--412 & 1.4 & OddSHAP-t & 3.5 & 7.7 [5.4, 9.8] & 100\% & 5.3 & 10 \\
kNN & Adult census & 14 & 466 & 1.5 & OddSHAP-t & 3.9 & 7.0 [6.3, 9.3] & 100\% & 7.4 & 11 \\
kNN & real estate & 15 & 496 & 0.66 & OddSHAP-t & 1.4 & 4.8 [3.6, 6.5] & 100\% & 3.9 & 7.8 \\
kNN & breast cancer & 16 & 528 & 2.9 & OddSHAP & 5.6 & 3.6 [3.0, 4.9] & 100\% & 3.1 & 7.8 \\
\addlinespace
block net. & breast cancer & 30 & 2{,}978 & 0.21 & OddSHAP & 0.82 & 14 [10, 19] & 100\% & 12 & 23 \\
block net. & NHANES\,I & 79 & 39{,}088 & 0.087 & OddSHAP-t & 0.14 & 4.3 [1.9, 14] & 73\% & 3.8 & 160 \\
block net. & communities & 101 & 43{,}070 & 0.59 & OddSHAP & 0.99 & 2.8 [2.0, 3.5] & 87\% & 2.7 & 16 \\
\addlinespace
text & IMDb & 14 & 466 & 2.1 & OddSHAP-t & 5.9 & 6.7 [5.2, 7.6] & 100\% & -- & 9.7 \\
\addlinespace
image & Imagenette & 16 & 528 & 5.7 & RegressionMSR & 7.6 & 2.0 [1.6, 2.4] & 91\% & -- & 8.5 \\
\bottomrule
\end{tabular*}
\par\smallskip{\raggedright\scriptsize
Budget: ArraySHAP's number of evaluations. Models: boosted trees of depth 6; random forest; support-vector machine (SVM); neural network; nearest neighbours (kNN); block-additive network (block net.); the text and the image classifier. Communities: communities and crime. OddSHAP-t: tuned OddSHAP. Exact: ArraySHAP was exact on 21 of the 30 explanations and in the median, so the three ratios of this row are lower bounds (${\ge}$): $1.9\cdot10^{9}$ with the interval [$4.3\cdot10^{8}$, $4.6\cdot10^{9}$], $1.9\cdot10^{9}$ with one seed and $3.8\cdot10^{9}$ for FFD-RD. With 79 and 101 features 12 baselines compete (Online Appendix~2). Table~\ref{tab:headline} and Figure~\ref{fig:regime} print the ratio 416 as 420.\par}
\caption{The headline table (Table~\ref{tab:headline}) with one row per setting: ArraySHAP against the best baseline at ArraySHAP's budget, every estimator shifted; ArraySHAP was better in all 34. Errors: median relative errors in \%. Ratio: the best baseline's normalised squared error over ArraySHAP's, median of the per-explanation ratios (30 per setting; 60 sentences, 90 photographs), with its 95\% bootstrap interval. Smaller error: share of explanations with the smaller error for ArraySHAP. One seed: the ratio with each stochastic baseline's first seed. FFD-RD: its squared error over ArraySHAP's, each at its own budget.}
\label{tab:persetting}
\end{table}

%% file: appendix/A_guide.tex
\section{Guide, Notation and Verification}\label{appx:guide}\label{app:sec-setting}

This appendix is the guide to the proofs. Appendices~\ref{appx:cost} to~\ref{appx:interactions}
prove the five theorems and the three propositions of the main text. Each main-text statement is an
appendix statement, or parts of one, with the same hypotheses: Section~\ref{appx:guide-map} pairs
them, and Section~\ref{appx:guide-checks} says how the statements were checked by computation.
Section~\ref{appx:guide-symbols} lists the symbols. The appendices keep the language of cooperative
games, in which a feature is a \emph{player}, and they write $\cV_t$ for the games of interaction
order at most~$t$. Sections~\ref{appx:guide-setting} to~\ref{appx:guide-rules} give the definitions
and the classical facts that every later proof uses: dividends, Owen's formula for the Shapley value
as the area under the profile, and duality. Appendix statements continue the numbering of the main
text. Further theory, the cases in which the bounds are attained, and the computed minima for small
designs are in Online Appendix~1. Where a proof here mentions them it points there; the
proofs of the eight main-text statements are complete without them.

\subsection{Where Each Statement Is Proved}\label{appx:guide-map}

Table~\ref{tab:appx-map} pairs each statement of the main text with the appendix statement that
proves it. The hypotheses are the same; where the main text uses a different symbol, the table says
so. Table~\ref{tab:appx-facts} does the same for the facts that the main text states in its prose.

\begin{table}[t]
\centering\small
\begin{tabular}{@{}>{\raggedright\arraybackslash}p{2.25cm}>{\raggedright\arraybackslash}p{4.0cm}>{\raggedright\arraybackslash}p{7.95cm}@{}}
\toprule
Main text & Appendix & How the parts correspond\\
\midrule
Theorem~\ref{thm:cost}, p.~\pageref{thm:cost}
 & Theorem~\ref{app:cost}, p.~\pageref{app:cost}; proved as Theorem~\ref{app:intercost} with $k=1$
 & Main (a) is (b), main (b) is (c); (a) is the statement on designs behind (b).\\
Theorem~\ref{thm:intercost}, p.~\pageref{thm:intercost}
 & Theorem~\ref{app:intercost}, p.~\pageref{app:intercost}; Corollary~\ref{app:pairs4};
   Proposition~\ref{app:tk1}
 & The main text writes $l$ for the order $k$ of the index and $R(n,t+l-1)$ for $R_k(n,t)$. Main
   (a) is (b), which rests on (a), with Corollary~\ref{app:pairs4}(i); main (b) is (d) and (f); main (c) is
   Proposition~\ref{app:tk1} with $k=2$.\\
Theorem~\ref{thm:endlayer}, p.~\pageref{thm:endlayer}
 & Theorem~\ref{app:hermite}, p.~\pageref{app:hermite}; the rule of Definition~\ref{app:H}
 & Parts (i) to (iii) are (i) to (iii).\\
Theorem~\ref{thm:beyond}, p.~\pageref{thm:beyond}
 & Theorem~\ref{app:beyond}, p.~\pageref{app:beyond}
 & Main (i) is (i) with the constants of (ii); main (ii) is (v); main (iii) is (vi).\\
Proposition~\ref{prop:regression}, p.~\pageref{prop:regression}
 & Lemmas~\ref{app:reg-proj}, \ref{app:reg-contrast}, \ref{app:reg-suff},
   p.~\pageref{app:reg-proj}; the proof after them
 & The main text writes $d$ for the order $k$ of a fit and $\omega_{\abs S}$ for the weights
   $\eta_S$. The condition on the weights for every order and what fails are in Online
   Appendix~1.\\
Theorem~\ref{thm:oa}, p.~\pageref{thm:oa}
 & Proposition~\ref{app:oa}, p.~\pageref{app:oa}; Section~\ref{appx:hybrid-null},
   p.~\pageref{appx:hybrid-null}; Lemma~\ref{lem:shift}, p.~\pageref{lem:shift}
 & The main text writes $\hat g_i(\tfrac12)$ for $\hBz_i(A)$ and $g_i(\tfrac12)$ for $\Bz_i(v)$.
   Parts (a) to (d) are (a) to (d); part (e) is proved in Section~\ref{appx:hybrid-null}; part (f)
   is Lemma~\ref{lem:shift}(i), (ii) and (iv) applied to the raw values of
   Proposition~\ref{app:oa}.\\
Proposition~\ref{prop:split}, p.~\pageref{prop:split}
 & Proposition~\ref{app:split}, p.~\pageref{app:split}
 & Parts (a) to (c) are (a) to (c); $g_{ij}$ and $I_{ij}$ are defined before
   Lemma~\ref{app:gK}.\\
Proposition~\ref{prop:pairs}, p.~\pageref{prop:pairs}
 & Proposition~\ref{app:pairoa}, p.~\pageref{app:pairoa}; Corollary~\ref{app:sii};
   Remark~\ref{app:rem-pairs}
 & The main text writes $\hat I^{\,\mathrm{mid}}_{ij}$ for $\hat I^{\mathrm T}_{ij}$ and
   $\hat I^{\,A}_{ij}$ for $\hat I^{\mathrm S}_{ij}$. Main (a) is (c), with the null feature from
   Remark~\ref{app:rem-pairs}; main (b) is Corollary~\ref{app:sii} with $a=b=1$; main (c) is (d)
   with $\tau=3$ and $\tau=4$.\\
\bottomrule
\end{tabular}
\caption{Where each statement of the main text is proved. ``Main (a) is (b)'' means that part (a)
of the main-text statement is part (b) of the appendix statement.}
\label{tab:appx-map}
\end{table}

\begin{table}[t]
\centering\small
\begin{tabular}{@{}>{\raggedright\arraybackslash}p{2.0cm}>{\raggedright\arraybackslash}p{7.0cm}>{\raggedright\arraybackslash}p{5.2cm}@{}}
\toprule
Main text & Fact & Where it is proved\\
\midrule
Section~\ref{sec:cost-values} & Rao's bound; the case $t=2$ is the minimal run size of designs of
 resolution~IV & Remark~\ref{app:rem-lineage}\\
Section~\ref{sec:cost-values} & A single Shapley value costs one power of $n$ less & Online
 Appendix~1\\
Section~\ref{sec:cost-inter} & When the order of the game equals the size of the group, the index is
 the group's dividend & Theorem~\ref{app:intercost}(e)\\
Section~\ref{sec:end-exact} & The weights of $H(a,b)$; a derivative of order $j$ needs coalitions with
 at most $j+1$ players present or absent & Lemmas~\ref{app:quad} and~\ref{app:deriv},
 Definition~\ref{app:H}\\
Section~\ref{sec:end-exact} & The cost of exactness on order $t$ to leading order &
 Theorem~\ref{app:intercost}(f) with $k=1$\\
Section~\ref{sec:end-beyond} & The growth of the constants & Theorem~\ref{app:beyond}(ii)\\
Section~\ref{sec:end-regression} & Paired regressions are exact on the classes of $H(1,1)$ and
 $H(2,2)$; kADD-SHAP returns the Shapley values of the fitted game & Online Appendix~1;
 Section~\ref{appx:endlayer-regression}\\
Section~\ref{sec:hyb-error} & Before the shift an end-layer rule gives zero to a null feature &
 Theorem~\ref{app:beyond}(iv)\\
Section~\ref{sec:hyb-shift} & The shift lowers the squared error by the squared gap divided by $n$
 (Equation~\ref{eq:shift}) & Lemma~\ref{lem:shift}(iii)\\
Section~\ref{sec:hyb-shift} & The noise factors of ArraySHAP and of $H(2,2)$ after the shift &
 Proposition~\ref{prop:noise}, Remark~\ref{app:rem-shift-size}\\
Section~\ref{sec:hyb-error} & ArraySHAP's constants against Simpson's for groups of 5 to 18 and from
 19 on & Remark~\ref{app:rem-constants}\\
Section~\ref{sec:hyb-error} & A weaker array than strength~5 loses exactness on order four &
 Remark~\ref{app:rem-shared}\\
Section~\ref{sec:int-pairs} & The row-sum adjustment of the pair index & Lemma~\ref{app:rowsum}\\
Section~\ref{sec:int-pairs} & The checks are one-sided & Online Appendix~1\\
\bottomrule
\end{tabular}
\caption{Where the facts stated in the prose of the main text are proved.}
\label{tab:appx-facts}
\end{table}

\subsection{How the Statements Were Checked}\label{appx:guide-checks}

Appendices~\ref{appx:cost} to~\ref{appx:interactions} prove the statements that
Table~\ref{tab:appx-map} lists, from the definitions and classical facts of this appendix. Every
statement except the remarks on lineage, which place results in the literature, was in addition
checked by computation, mostly in exact rational or integer arithmetic, so that a passed check is
not a rounding accident: identities on random integer games and on every unanimity game of the
stated sizes, weights and constants in rational arithmetic, ranks over a prime field or over the
rationals, and exhaustive searches for the smallest designs at small~$n$. The lower bound of
Theorem~\ref{app:intercost} also has a second, independent proof. Online Appendix~1 lists the
checks statement by statement.

\subsection{Symbols}\label{appx:guide-symbols}

Table~\ref{tab:appx-symbols} lists the symbols of the appendices with the place where each is
defined, and the main-text name where the main text uses a different one.

\begin{table}[tp]
\centering\small
\begin{tabular}{@{}>{\raggedright\arraybackslash}p{3.0cm}>{\raggedright\arraybackslash}p{8.55cm}>{\raggedright\arraybackslash}p{2.65cm}@{}}
\toprule
Symbol & Meaning & Defined in\\
\midrule
$N$, $n$; player & the set $\{1,\dots,n\}$ of players; a player is a feature &
 Section~\ref{appx:guide-setting}\\
$v$, $v(S)$ & a game: a real number for every coalition, $v(\emptyset)$ included &
 Section~\ref{appx:guide-setting}\\
$m(T)=m_v(T)$, $u_T$ & dividend of $T$; unanimity game, $u_T(S)=1$ if $T\subseteq S$ &
 Equation~\eqref{app:eq-moebius}\\
$\cV_t$ & games of interaction order at most $t$ (main text: ``order $t$'') &
 Section~\ref{appx:guide-dividends}\\
$x_j(S)$, $x^T$ & indicator of $j\in S$; product of the $x_j$, $j\in T$ (so $x^T=u_T$) &
 Section~\ref{appx:guide-dividends}\\
$\Delta_iv(S)$, $\Delta_Kv(S)$ & marginal contribution of $i$; of the coalition $K$ &
 Sections~\ref{appx:guide-owen}, \ref{appx:interactions}\\
$\phi_i$, $I_K$, $I_{ij}$ & Shapley value; Shapley interaction index of $K$; of a pair &
 Equation~\eqref{app:eq-shapley}, Section~\ref{appx:interactions}\\
$S_p$, $g_i(p)$, $g_K(p)$ & random coalition with each player present with probability $p$; profile
 of $i$; of $K$ & Sections~\ref{appx:guide-owen}, \ref{appx:interactions}\\
$\mu_i^s(v)$ & sum of the dividends of size $s$ that contain $i$ & Section~\ref{appx:guide-owen}\\
$v^*$ & dual game, $v^*(S)=v(N)-v(N\sm S)$ & Section~\ref{appx:guide-dual}\\
$D$, $D(a,b)$ & a design (set of coalitions); the end layers, sizes at most $a$ or at least $n-b$ &
 Sections~\ref{appx:guide-rules}, \ref{appx:endlayer}\\
$R(n,t)$, $\nu_e$; $R_k(n,t)$, $\nu_b$ & the lower bound for Shapley values; for indices of order $k$
 (main text: $R(n,t+l-1)$) & Equations~\eqref{app:eq-R}, \eqref{app:eq-Rk}\\
$k$ (Section~\ref{app:sec-intercost}) & order $\abs K$ of an interaction index (main text: $l$) &
 Section~\ref{app:sec-intercost}\\
$Q_{a,b}$, $\alpha_j$, $\gamma_j$, $\lambda_s(a,b)$ & two-point Hermite quadrature and its weights &
 Lemma~\ref{app:quad}, Definition~\ref{app:H}\\
$H(a,b)$ & end-layer rule, called the Hermite rule here & Definition~\ref{app:H}\\
$e_{a,b}(k)$, $e_{\mathrm S}(k)$, $e_{\mathrm{AS}}(k)$ & error constants of $H(a,b)$, of the Simpson
 rule and of ArraySHAP & Lemma~\ref{app:quad}, Proposition~\ref{app:oa}\\
$M_k$, $\tau_q$ & sum of the dividends of size $k$; threshold game & Theorem~\ref{app:beyond}\\
$\chi_j$, $\chi_T$, $\beta_T$ & Walsh functions; Walsh coefficients of a game &
 Section~\ref{appx:hybrid-walsh}\\
$\Bz_i(v)$ & Banzhaf value, $g_i(\tfrac12)$ (main text: the midpoint $g_i(\tfrac12)$) &
 Section~\ref{appx:hybrid-walsh}\\
$A$, $N_A$, $c_A(U)$ & array, its number of rows, its character sums & Section~\ref{appx:hybrid}\\
$\hBz_i(A)$, $\bar g_i(B)$ & midpoint read from a shared array (main text: $\hat g_i(\tfrac12)$); from
 an array for player $i$ alone & Lemma~\ref{app:banzhaf}\\
$\hat\phi_i^{\mathrm S}$, $\hat\phi_i^{\mathrm{AS}}$, $\hat\phi_i^{\mathrm{FFD}}$ & Simpson rule;
 ArraySHAP (main text: their raw values, before the shift); FFD-RD & Proposition~\ref{app:oa}\\
$\operatorname{gap}(\hat\phi)$, $\tilde\phi_i$ & efficiency gap of estimates $\hat\phi$; the shifted
 estimates $\hat\phi_i-\operatorname{gap}(\hat\phi)/n$ (main text: the values after the shift) &
 Equation~\eqref{app:eq-shift}\\
$P$, $\tilde W$, $\mathbf d$ & projection onto the vectors of sum zero; weights of a rule after the
 shift; $\mathbf e_N-\mathbf e_\emptyset$ & Section~\ref{appx:hybrid-shift}\\
$\hat g_{ij}(A)$, $\hat I^{\mathrm T}_{ij}$, $\hat I^{\mathrm S}_{ij}$ & pair midpoint from an array;
 trapezoid and Simpson pair rules (main text: $\hat I^{\,\mathrm{mid}}_{ij}$, $\hat I^{\,A}_{ij}$) &
 Proposition~\ref{app:pairoa}\\
$\mathsf A_i$, $\mathsf B_i$ & order totals read from the end layers & Section~\ref{appx:interactions-split}\\
null player & a player whose addition changes no value (main text: feature without effect) &
 Section~\ref{appx:hybrid-null}\\
query algorithm & a method that sees the model only through coalition values &
 Section~\ref{app:sec-cost}\\
\bottomrule
\end{tabular}
\caption{Symbols of the appendices.}
\label{tab:appx-symbols}
\end{table}

\subsection{Players, Games and Coalitions}\label{appx:guide-setting}

Throughout, $N=\{1,\dots,n\}$ is the set of players, $n\ge 2$, and a \emph{game} is an arbitrary
function $v\colon 2^N\to\RR$. We do \emph{not} assume $v(\emptyset)=0$: the value of the empty
coalition is a free parameter (the effect of the convention $v(\emptyset)=0$ is determined in
Online Appendix~1). We write $\iv{P}$ for the indicator of a statement $P$, $S\cup i$ and
$S\sm i$ for $S\cup\{i\}$ and $S\sm\{i\}$, and use the convention $0^0=1$.

\subsection{Dividends and the Classes \texorpdfstring{$\cV_t$}{V\_t}}\label{appx:guide-dividends}
The \emph{dividends} (M\"obius transform; the dividends of \citealp{harsanyi1963}) of $v$ are
$m_v(T)=\sum_{S\subseteq T}(-1)^{\abs{T}-\abs{S}}v(S)$, $T\subseteq N$; they are the unique numbers with
\begin{equation}\label{app:eq-moebius}
  v(S)=\sum_{T\subseteq S} m_v(T)\qquad\text{for all } S\subseteq N .
\end{equation}
We drop the index $v$ when no confusion is possible. In terms of the \emph{unanimity games}
$u_T(S)=\iv{T\subseteq S}$ (so $u_\emptyset\equiv 1$), \eqref{app:eq-moebius} reads $v=\sum_T m(T)u_T$, and
$\{u_T\}_{T\subseteq N}$ is a basis of the space of games. For $0\le t\le n$ let
\[
  \cV_t=\{v : m_v(T)=0 \text{ if } \abs{T}>t\}=\operatorname{span}\{u_T:\abs{T}\le t\},
  \quad \dim\cV_t=\sum_{j=0}^{t}\binom nj .
\]
Games in $\cV_t$ are the $t$-additive games of \citet{grabisch1997}; we say that they have
\emph{interaction order} at most $t$. Note that $\cV_t$ contains the constant games.

Writing $x_j(S)=\iv{j\in S}$ and $x^T=\prod_{j\in T}x_j$, we have $u_T=x^T$ as functions on $2^N$, so
\eqref{app:eq-moebius} is the representation of $v$ as a multilinear polynomial in $x_1,\dots,x_n$, and
this representation is unique.

\begin{lemma}\label{app:poly}
Let $P$ be a real polynomial in $n$ variables of total degree at most $t$ (not necessarily
multilinear). Then the game $S\mapsto P(x_1(S),\dots,x_n(S))$ belongs to $\cV_t$. In particular, if
$v\in\cV_s$ and $w\in\cV_t$ then the pointwise product $vw$ belongs to $\cV_{s+t}$.
\end{lemma}
\begin{proof}
On $2^N$ we have $x_j^2=x_j$, so every monomial $\prod_j x_j^{d_j}$ of $P$ coincides, as a function on
$2^N$, with $x^T$ for $T=\{j:d_j\ge1\}$, and $\abs{T}\le\sum_j d_j\le t$. Hence the game is a linear
combination of unanimity games $u_T$ with $\abs{T}\le t$. The statement on products follows because
the product of the multilinear polynomials of $v$ and $w$ has degree at most $s+t$.
\end{proof}

\subsection{Shapley Value and Profile}\label{appx:guide-owen}
For $i\in N$ and $S\subseteq N\sm i$ let $\Delta_iv(S)=v(S\cup i)-v(S)$. The \emph{Shapley value}~\citep{shapley1953} of
player $i$ is
\begin{equation}\label{app:eq-shapley}
  \phi_i(v)=\sum_{S\subseteq N\sm i}\frac{\abs{S}!\,(n-1-\abs{S})!}{n!}\,\Delta_iv(S),
\end{equation}
and $\phi(v)=(\phi_1(v),\dots,\phi_n(v))$. For $p\in[0,1]$ let $S_p$ denote a random subset of
$N\sm i$ which contains each player independently with probability $p$, and define the
\emph{profile} of player $i$,
\[
  g_i(p)=g_i[v](p)=\EE\bigl[\Delta_iv(S_p)\bigr]
        =\sum_{S\subseteq N\sm i}p^{\abs S}(1-p)^{n-1-\abs S}\Delta_iv(S).
\]
The following lemma is due to \citet{owen1972} (multilinear extension), who showed that the
Shapley value is the integral of the gradient of the multilinear extension along the main diagonal.

\begin{lemma}[Owen]\label{app:owen}
For every game $v$ and player $i$:
\begin{enumerate}
\item[(i)] $g_i(p)=\sum_{T\ni i}m(T)\,p^{\abs T-1}$; in particular $g_i$ is a polynomial of degree at
most $t-1$ if $v\in\cV_t$;
\item[(ii)] $\phi_i(v)=\int_0^1 g_i(p)\dd p=\sum_{T\ni i}\dfrac{m(T)}{\abs T}$.
\end{enumerate}
Consequently $\phi_i(u_T)=\iv{i\in T}/\abs T$ for $T\neq\emptyset$, $\phi_i(u_\emptyset)=0$, and
$\sum_{i}\phi_i(v)=\sum_{T\ne\emptyset}m(T)=v(N)-v(\emptyset)$.
\end{lemma}
\begin{proof}
(i) By \eqref{app:eq-moebius}, for $S\subseteq N\sm i$ we have
$\Delta_iv(S)=\sum_{T\ni i}m(T)\iv{T\sm i\subseteq S}$, and $\Pr[T\sm i\subseteq S_p]=p^{\abs T-1}$.
(ii) The Beta integral $\int_0^1p^{s}(1-p)^{n-1-s}\dd p=s!\,(n-1-s)!/n!$ and the second expression of
$g_i$ give $\int_0^1g_i=\phi_i(v)$ by \eqref{app:eq-shapley}; integrating (i) term by term gives the sum
over $T$. The consequences follow from $m_{u_T}=\iv{\,\cdot=T}$ and from \eqref{app:eq-moebius} with $S=N$.
\end{proof}

We write $\mu_i^s(v)=\sum_{T\ni i,\ \abs T=s}m_v(T)$ for the sum of the size-$s$ dividends containing
$i$, so that $g_i(p)=\sum_{s=1}^n\mu_i^s(v)\,p^{s-1}$ and $\phi_i(v)=\sum_s\mu_i^s(v)/s$.

\subsection{Dual Game}\label{appx:guide-dual}
The \emph{dual} of $v$ is $v^*(S)=v(N)-v(N\sm S)$.

\begin{lemma}[Duality]\label{app:dual}
For every game $v$ and player $i$:
\begin{enumerate}
\item[(i)] $g_i[v^*](p)=g_i[v](1-p)$ for all $p\in[0,1]$;
\item[(ii)] $\phi(v^*)=\phi(v)$;
\item[(iii)] if $v\in\cV_t$ then $v^*\in\cV_t$;
\item[(iv)] $(v^*)^*=v-v(\emptyset)$.
\end{enumerate}
\end{lemma}
\begin{proof}
(i) For $S\subseteq N\sm i$ put $S'=N\sm(S\cup i)\subseteq N\sm i$. Then
$\Delta_iv^*(S)=v(N\sm S)-v(N\sm(S\cup i))=v(S'\cup i)-v(S')=\Delta_iv(S')$. If $S=S_p$ then $S'$ is a
random subset of $N\sm i$ containing each player independently with probability $1-p$; taking
expectations gives (i). (ii) follows from (i) and Lemma~\ref{app:owen}(ii) by the substitution
$p\mapsto1-p$. (iii) Let $P$ be the multilinear polynomial of $v$, of degree at most $t$. Since
$x_j(N\sm S)=1-x_j(S)$, we have $v^*(S)=P(1,\dots,1)-P(1-x_1(S),\dots,1-x_n(S))$, a polynomial of
degree at most $t$ in $x(S)$; apply Lemma~\ref{app:poly}. (iv)
$(v^*)^*(S)=v^*(N)-v^*(N\sm S)=[v(N)-v(\emptyset)]-[v(N)-v(S)]$.
\end{proof}

\subsection{Linear Rules and Exactness}\label{appx:guide-rules}
A \emph{design} is a set $D\subseteq2^N$ of coalitions. A \emph{linear rule} for player $i$ on $D$
is a vector of weights $(w^i_S)_{S\in D}$, giving the estimate
$\hat\phi_i(v)=\sum_{S\in D}w^i_Sv(S)$. The rule is \emph{exact on $\cV_t$} if
$\hat\phi_i(v)=\phi_i(v)$ for all $v\in\cV_t$; a family of rules for all players that are exact on
$\cV_t$ has \emph{interaction degree of exactness} (at least) $t$. A design $D$ is
\emph{determining for player $i$ on $\cV_t$} if every $w\in\cV_t$ with $w|_D=0$ satisfies
$\phi_i(w)=0$, and \emph{determining on $\cV_t$} if this holds for every player.

%% file: appendix/B_cost.tex
\section{Proofs of Theorems 1 and 2}\label{appx:cost}\label{app:sec-lower}

This appendix proves Theorems~1 and~2 (statements on pages~\pageref{thm:cost}
and~\pageref{thm:intercost}). Section~\ref{app:sec-cost} sets up determining designs, query
algorithms and the positive-definite kernel on which both lower bounds rest, and states
Theorem~\ref{app:cost}. This is Theorem~1 with the same hypotheses: its parts~(b) and~(c) are the
main text's parts~(a) and~(b). Section~\ref{app:sec-intercost} proves the bound for interaction
indices of every order~$k$, Theorem~\ref{app:intercost}, once. With $k=1$ the index is the Shapley
value, and parts~(a) to~(c) of Theorem~\ref{app:intercost} are those of Theorem~\ref{app:cost}; the
three values $R(n,2)=2n$, $R(n,3)=\binom n2+n+1$ and $R(n,4)=n^2-n+2$ are
Equation~\eqref{app:eq-R} evaluated at $t=2,3,4$.
Theorem~2 is Theorem~\ref{app:intercost} together
with Corollary~\ref{app:pairs4} and Proposition~\ref{app:tk1}; the main text writes $l$ for the order
of the index. The bounds are not attained exactly in general, for instance not for $t=n-1$ (Online
Appendix~1, which also gives computed minima for small $n$). Knowing $v(\emptyset)$ lowers
the bound for Shapley values by at most one coalition, and for odd $t$ not at all (Online
Appendix~1).

\subsection{Determining Designs, Query Algorithms and the Statement for Shapley Values}\label{app:sec-cost}

\begin{lemma}\label{app:determining}
A design $D$ is determining for player $i$ on $\cV_t$ if and only if there is a linear rule for
player $i$ on $D$ that is exact on $\cV_t$.
\end{lemma}
\begin{proof}
Let $\rho\colon\cV_t\to\RR^D$, $\rho(v)=v|_D$. If a rule exists and $\rho(w)=0$ then
$\phi_i(w)=\sum_Sw^i_Sw(S)=0$. Conversely, if $\phi_i$ vanishes on $\ker\rho$, it factors as
$\phi_i=\ell\circ\rho$ for a linear functional $\ell$ on the image of $\rho$; extend $\ell$ to a
linear functional on $\RR^D$ and write it as $\ell(y)=\sum_{S\in D}w^i_Sy_S$.
\end{proof}

For $2\le t\le n$ define
\begin{equation}\label{app:eq-R}
  R(n,t)=\max\Bigl\{\ \sum_{j=0}^{\lceil t/2\rceil}\binom nj\ ,\ \ 2\sum_{j=0}^{\lfloor t/2\rfloor}\binom{n-1}{j}\ \Bigr\}.
\end{equation}

A \emph{deterministic (adaptive) query algorithm} chooses a first coalition $S_1$, receives the
exact real number $v(S_1)$, chooses $S_2$ as a function of $v(S_1)$, and so on: every query, and the
decision to stop, is a function of the answers received so far. After finitely many queries it stops
and outputs a vector in $\RR^n$ that is a function of the answers received. On input $v$ we denote
by $D(v)$ the set of distinct coalitions it queries. A \emph{randomised} algorithm is a family
$(\mathrm{ALG}_\omega)$ of deterministic algorithms indexed by a random element $\omega$ (measurability
in $\omega$ is assumed); it has \emph{zero error} on a class of games if for every game $v$ of the
class the output equals $\phi(v)$ with probability one.

\begin{lemma}[Reduction to determining designs]\label{app:reduction}
Let a deterministic query algorithm output $\phi(v)$ for every $v\in\cV_t$. Then for every
$v_0\in\cV_t$ the design $D(v_0)$ is determining on $\cV_t$.
\end{lemma}
\begin{proof}
Let $w\in\cV_t$ vanish on $D(v_0)$. On input $v_0+w\in\cV_t$ the algorithm receives, by induction on
the number of queries, the same answers and therefore asks the same queries as on input $v_0$; hence
it produces the same output. Correctness on both inputs gives $\phi(v_0+w)=\phi(v_0)$, that is,
$\phi(w)=0$.
\end{proof}

Both parts of the lower bound rest on the following fact.

\begin{lemma}\label{app:pd}
Let $E$ be a finite set, $\cF$ a non-empty family of subsets of $E$, and
$\theta\colon(0,1)\to[0,\infty)$ continuous, bounded and not identically zero. Then the symmetric
matrix
\[
  K=\Bigl(\int_0^1x^{\abs{A\cup B}}\,\theta(x)\dd x\Bigr)_{A,B\in\cF}
\]
is positive definite. In particular, writing $k=\abs{A\cup B}$, the matrices with entries
$\frac1{k+1}$, $\frac1{k+2}$ and $\frac1{(k+1)(k+2)}$ are positive definite
(take $\theta(x)=1$, $x$ and $1-x$).
\end{lemma}
\begin{proof}
Fix $x\in(0,1)$ and let $S$ be a random subset of $E$ containing each element independently with
probability $x$. With $f_A(S)=\iv{A\subseteq S}$ we have
$\EE[f_A(S)f_B(S)]=\Pr[A\cup B\subseteq S]=x^{\abs{A\cup B}}$, so for $z\in\RR^{\cF}$
\[
  q_x(z):=\sum_{A,B\in\cF}z_Az_B\,x^{\abs{A\cup B}}=\EE\Bigl[\Bigl(\sum_{A\in\cF}z_Af_A(S)\Bigr)^2\Bigr]\ \ge0 .
\]
The functions $f_A$, $A\in\cF$, are linearly independent on $2^E$: if $\sum_Az_Af_A=0$ with $z\ne0$,
choose $A_0$ minimal for inclusion among the sets with $z_{A_0}\ne0$ and evaluate at $S=A_0$ to get
$z_{A_0}=0$, a contradiction. Since every $S\subseteq E$ has positive probability, $q_x(z)>0$ for
$z\ne0$. Finally $z^\top Kz=\int_0^1q_x(z)\,\theta(x)\dd x>0$ for $z\ne0$, because $x\mapsto q_x(z)$ is a
polynomial that is positive on $(0,1)$ and $\theta\ge0$ is continuous and not identically zero. The three special
cases are $\int_0^1x^k\dd x=\frac1{k+1}$, $\int_0^1x^{k+1}\dd x=\frac1{k+2}$ and
$\int_0^1x^k(1-x)\dd x=\frac1{(k+1)(k+2)}$.
\end{proof}

\begin{theorem}[What an interaction order costs]\label{app:cost}
Let $2\le t\le n$, put $e=\lfloor t/2\rfloor$ and $\nu_e=\sum_{j=0}^{e}\binom{n-1}{j}$.
\begin{enumerate}
\item[(a)] Let $D$ be a design that is determining on $\cV_t$ (for all $n$ players). Then
\begin{enumerate}
\item[(a1)] the only game of $\cV_{\lceil t/2\rceil}$ that vanishes on $D$ is the zero game; hence
$\abs D\ \ge\ \sum_{j=0}^{\lceil t/2\rceil}\binom nj$;
\item[(a2)] for every player $i$, a multilinear polynomial of degree at most $e$ in the variables
$x_j$, $j\ne i$, that vanishes on $\{S\sm i:S\in D,\ i\in S\}$, or on $\{S\in D:i\notin S\}$, is the zero
polynomial; hence at least $\nu_e$ coalitions of $D$ contain $i$, at least $\nu_e$ coalitions of $D$
do not contain $i$, and $\abs D\ge2\nu_e$.
\end{enumerate}
In particular $\abs D\ge R(n,t)$. Consequently, if linear rules for the $n$ players, on designs
$D_1,\dots,D_n$, are exact on $\cV_t$, then $\abs{D_1\cup\dots\cup D_n}\ge R(n,t)$.
\item[(b)] Every deterministic query algorithm that outputs $\phi(v)$ for every $v\in\cV_t$
queries at least $R(n,t)$ distinct coalitions on every input $v\in\cV_t$. For a randomised
algorithm with zero error on $\cV_t$ the same holds, on every input, with probability one.
\item[(c)] $R(n,t)$ equals the expression of Rao's lower bound \citep{rao1947} (see \citealp[Ch.~2]{hss1999}) on the number of rows of a
binary orthogonal array with $n$ columns and strength $t+1$ (for $t=n$ no such array exists and the
statement concerns the expression only): for even $t$ the maximum in \eqref{app:eq-R} is
its second term, for odd $t$ its first term. In particular
\[
 R(n,2)=2n,\qquad R(n,3)=\tbinom n2+n+1,\qquad R(n,4)=n^2-n+2 .
\]
\end{enumerate}
\end{theorem}

\begin{remark}[The case $t=1$]\label{app:rem-t1}
Theorem~\ref{app:cost} is stated for $t\ge2$. For $t=1$ the formula \eqref{app:eq-R} gives $n+1$, and this is the
exact minimum. Indeed a game $w=m(\emptyset)+\sum_jm(\{j\})x_j\in\cV_1$ has $\phi_j(w)=m(\{j\})$, so a
non-empty design $D$ is determining on $\cV_1$ if and only if the restriction map $\cV_1\to\RR^D$ is
injective (a game of $\cV_1$ with $\phi=0$ is constant, and a constant vanishing on $D\ne\emptyset$ is
zero). This requires $\abs D\ge\dim\cV_1=n+1$ and holds for $D=\{\emptyset,\{1\},\dots,\{n\}\}$. The
number $n+1$ is the expression of Rao's bound for strength $2$.
\end{remark}

\begin{remark}[Lineage]\label{app:rem-lineage}
\emph{Technique.} Part (a1) is a moment-matrix (rank) argument of the kind used for Rao's
bound~\citep{rao1947} and, in coding and design theory, for Delsarte-type bounds~\citep{delsarte1973}. Part
(a2) and the bound for a single player in Online Appendix~1 are of the same kind; for one player they are the classical
moment-matrix lower bound on the number of nodes of a cubature formula, applied to the positive
functional $q\mapsto\int_0^1\EE[q(S_p)]\dd p$ on the cube $2^{N\sm i}$ (the coalitions containing $i$
are the nodes), and Lemma~\ref{app:pd} expresses the positivity of this functional. What is specific
to the Shapley problem is that the $n$ functionals $\phi_1,\dots,\phi_n$ have signed,
player-specific weights and share one design.

\emph{Orthogonal arrays.} By Theorem~\ref{app:cost}(a), a design $D$ that is determining on $\cV_t$
has two identifiability properties: (S1) a game of $\cV_{\lceil t/2\rceil}$ is determined by its
values on $D$; (S2) for every player $i$, a polynomial of degree at most $\lfloor t/2\rfloor$ in the
other players is determined by its values on $\{S\sm i:S\in D,\ i\in S\}$, and also by its values on
$\{S\in D:i\notin S\}$. An orthogonal array of strength $t+1$ (Appendix~\ref{app:sec-oa}) has the same two
properties: by Lemma~\ref{app:char} the functions $\chi_U$, $\abs U\le\lceil t/2\rceil$, are
orthogonal on the array, and the functions $\chi_U$, $U\subseteq N\sm i$, $\abs U\le\lfloor t/2\rfloor$,
are orthogonal on each of the two halves of the array defined by the entry in column $i$ (each
half has strength $t$ in the other columns). $R(n,t)$ is the dimension count that follows from (S1)
and (S2), which is why the two bounds have the same expression. Neither object is a special case of
the other when $t\ge3$ (verified by computer for $t=3,\dots,6$, Online Appendix~1: the coalitions of even size on
$n=t+2$ players form an orthogonal array of strength $t+1$ that is not determining on $\cV_t$;
conversely the end-layer designs $D(a,b)$ of Appendix~\ref{app:sec-end} are determining on
$\cV_{a+b}$ but have strength at most $1$ in the cases checked, $n\le9$). For $n=6$ the $32$ coalitions of even size form an orthogonal array of
strength $5$ with $R(6,4)=32$ rows, which is determining on $\cV_2$ but not on $\cV_3$: for
$\abs T=3$ the game $\chi_T-\chi_{N\sm T}\in\cV_3$ vanishes on it and has Shapley values $\pm\frac23$
(Lemma~\ref{app:walsh}(iii)). Conversely, the design of Online Appendix~1 that attains
$R(8,4)$, has strength $1$ only. For $t=2$ one direction holds: every orthogonal array of strength
$3$ is determining on $\cV_2$, by Lemma~\ref{app:banzhaf}(i) and because $\phi_i=2\beta_{\{i\}}$ on
$\cV_2$.

\emph{The case $t=2$.} Lemma~\ref{app:walsh}(iii) shows that exactness on $\cV_2$ for all players is
the same as the estimability of all main effects $\beta_{\{i\}}$ in the model with a mean, main
effects and two-factor interactions. This is the defining property of two-level designs of
resolution~IV in the sense of \citet{webb1968}, and $R(n,2)=2n$ is the classical minimal run size of
such designs: \citet{webb1968} showed that a resolution~IV design for $n$ two-level factors needs at
least $2n$ runs and conjectured that every design with $2n$ runs is a fold-over; Margolin proved the
conjecture, first for designs with balanced factor levels \citep{margolin1969a} and then in
general \citep{margolin1969b}. The fold-over structure agrees with Online Appendix~1.
Theorem~\ref{app:cost} for $t=2$ is therefore not new.
\end{remark}

\subsection{Proof of Theorems 1 and 2 (the Cost of Shapley Values and of Interaction Indices)}\label{app:sec-intercost}

Theorem~\ref{app:cost} and Theorem~\ref{app:hermite} determine, up to a factor $1+O(1/n)$, the
number of coalition values needed for exact Shapley values on $\cV_t$. The same arguments give
the cost of all interaction indices of a given order. \emph{In this subsection $k$ always denotes
the order of the index}, $k=\abs K$, and $t$ the interaction order of the game.

Let $1\le k\le t\le n$. A design $D$ is \emph{determining for the indices of order $k$ on $\cV_t$}
if every $w\in\cV_t$ with $w|_D=0$ satisfies $I_K(w)=0$ for every $K\subseteq N$ with $\abs K=k$.
For $k=1$ this is the notion of Appendix~\ref{app:sec-setting}. The proof of
Lemma~\ref{app:determining} uses only the linearity of $\phi_i$; with $I_K$ in place of $\phi_i$
it shows that $D$ is determining for the indices of order $k$ on $\cV_t$ if and only if for every
$K$ of size $k$ there are weights $(w^K_S)_{S\in D}$ with $I_K(v)=\sum_{S\in D}w^K_Sv(S)$ for all
$v\in\cV_t$ (a linear rule for $I_K$ on $D$ that is exact on $\cV_t$). Put
\begin{equation}\label{app:eq-Rk}
\begin{gathered}
  a=\Bigl\lfloor\frac{t+k}2\Bigr\rfloor,\qquad b=\Bigl\lfloor\frac{t+k-1}2\Bigr\rfloor,\qquad
  \nu_b=\sum_{j=0}^{b}\binom{n-1}j,\\
  R_k(n,t)=\max\Bigl\{\ \sum_{j=0}^{a}\binom nj\ ,\ \ 2\nu_b\ \Bigr\}.
\end{gathered}
\end{equation}
Since $k\le t$ we have $a+b=t+k-1$, $b\le a\le b+1$, $k\le a\le t$, $k-1\le b\le t-1$,
\[
  2a-k\le t,\qquad 2b-k+1\le t,
\]
and $b=k-1$ if and only if $t=k$. The number $R_k(n,t)$ is the expression \eqref{app:eq-R} with
$t$ replaced by $t+k-1$; in particular $R_1(n,t)=R(n,t)$, with $a=\lceil t/2\rceil$ and
$b=\lfloor t/2\rfloor$.

\emph{Query algorithms} are those of Appendix~\ref{app:sec-cost}, except that the output is a vector
of $\RR^M$ and the target is a linear map $\Phi$ from a linear space of games to $\RR^M$; a
randomised algorithm has zero error on the space if for every game $v$ of the space its output
equals $\Phi(v)$ with probability one.

\begin{lemma}[Reduction for a linear target]\label{app:lin-reduction}
Let $\mathcal W$ be a linear space of games, $\Phi\colon\mathcal W\to\RR^M$ a linear map, and let a
deterministic query algorithm output $\Phi(v)$ for every $v\in\mathcal W$. Then for every
$v_0\in\mathcal W$, every $w\in\mathcal W$ that vanishes on $D(v_0)$ satisfies $\Phi(w)=0$.
\end{lemma}
\begin{proof}
As for Lemma~\ref{app:reduction}: on input $v_0+w\in\mathcal W$ the algorithm receives, by
induction on the number of queries, the same answers and therefore asks the same queries as on
input $v_0$, so it stops at the same time with the same output. Correctness on both inputs gives
$\Phi(v_0+w)=\Phi(v_0)$, that is, $\Phi(w)=0$.
\end{proof}

\begin{theorem}[What an interaction index costs]\label{app:intercost}
Let $1\le k\le t\le n$ and let $a$, $b$, $\nu_b$ and $R_k(n,t)$ be as in \eqref{app:eq-Rk}.
\begin{enumerate}
\item[(a)] Let $D$ be a design that is determining for the indices of order $k$ on $\cV_t$. Then
\begin{enumerate}
\item[(a1)] the only game of $\cV_a$ that vanishes on $D$ is the zero game; hence
$\abs D\ge\sum_{j=0}^{a}\binom nj$;
\item[(a2)] for every player $\ell$, a multilinear polynomial of degree at most $b$ in the variables
$x_j$, $j\ne\ell$, that vanishes on $\{S\sm\ell:S\in D,\ \ell\in S\}$, or on $\{S\in D:\ell\notin S\}$, is
the zero polynomial; hence at least $\nu_b$ coalitions of $D$ contain $\ell$, at least $\nu_b$ do not
contain $\ell$, and $\abs D\ge2\nu_b$.
\end{enumerate}
In particular $\abs D\ge R_k(n,t)$. Consequently, if linear rules for the indices $I_K$,
$\abs K=k$, on designs $D_K$, are exact on $\cV_t$, then $\bigl\lvert\bigcup_KD_K\bigr\rvert\ge R_k(n,t)$.
\item[(b)] Every deterministic query algorithm that outputs $(I_K(v))_{\abs K=k}$ for every
$v\in\cV_t$ queries at least $R_k(n,t)$ distinct coalitions on every input $v\in\cV_t$. For a
randomised algorithm with zero error on $\cV_t$ the same holds, on every input, with probability
one.
\item[(c)] $R_k(n,t)$ equals the expression of Rao's lower bound \citep{rao1947} on the number of
rows of a binary orthogonal array with $n$ columns and strength $t+k$ (for $t+k>n$ no such array
exists and the statement concerns the expression only). If $t+k$ is even the maximum in
\eqref{app:eq-Rk} is its first term, if $t+k$ is odd its second term; the two terms differ by
$\binom{n-1}a$.
\item[(d)] \emph{End layers.} Let $t\ge k+1$, $\alpha=\lceil(t-k+1)/2\rceil$ and
$\beta=\lfloor(t-k+1)/2\rfloor$. For every $K$ of size $k$ the number $Q_{\alpha,\beta}[g_K]$ is a
linear combination of the values $v(S)$, $S\in D(a,b)$ (the coalitions of size at most $a$ or at
least $n-b$), and $Q_{\alpha,\beta}[g_K]=I_K(v)$ for all $v\in\cV_t$. Hence $D(a,b)$ is determining
for the indices of order $k$ on $\cV_t$. If $n\ge t+k$, then
$\abs{D(a,b)}=\sum_{j\le a}\binom nj+\sum_{j\le b}\binom nj$,
\begin{gather*}
  \abs{D(a,b)}-R_k(n,t)=\begin{cases}\ \sum_{j\le a-1}\binom nj,& t+k\text{ even},\\[3pt]
     \ 2\sum_{j\le a-1}\binom{n-1}j,& t+k\text{ odd},\end{cases}\\
  \abs{D(a,b)}\le\Bigl(1+\frac a{n-a}\Bigr)R_k(n,t).
\end{gather*}
(If $n\le t+k$ then $D(a,b)=2^N$.)
\item[(e)] \emph{The case $t=k$.} A design is determining for the indices of order $k$ on $\cV_k$
if and only if the only game of $\cV_k$ that vanishes on it is the zero game. The minimum size of
such a design is $\dim\cV_k=\sum_{j\le k}\binom nj=R_k(n,k)$, attained by the coalitions of size at
most $k$; on $\cV_k$, $I_K=m(K)$ for $\abs K=k$.
\item[(f)] Consequently, for fixed $k\le t$ and $n\to\infty$, the minimum number of coalition
values from which all indices of order $k$ can be computed exactly on $\cV_t$ (by a fixed design,
by a deterministic adaptive algorithm, or by a randomised algorithm with zero error) is
$R_k(n,t)\,(1+O(1/n))$. With $u=\lfloor(t+k)/2\rfloor$ this is $\frac{n^u}{u!}(1+O(1/n))$ if $t+k$
is even and $\frac{2n^u}{u!}(1+O(1/n))$ if $t+k$ is odd.
\end{enumerate}
\end{theorem}

\begin{proof}
We use repeatedly that, by the definition of $I_K$ and because the only non-zero dividend of
$u_T$ is $m(T)=1$,
\begin{equation*}
  I_K(u_T)=\frac{\iv{K\subseteq T}}{\abs T-k+1}\qquad(\abs K=k,\ T\subseteq N),
\end{equation*}
and that $x^Ax^B=x^{A\cup B}=u_{A\cup B}$ on $2^N$ (Lemma~\ref{app:poly}).

\emph{(a1).} Let $r=\sum_{\abs B\le a}c_B\,x^B\in\cV_a$ vanish on $D$; we show that $c=0$.

\emph{Step 1: sets of size at least $k$.} Fix $K\subseteq N$ with $\abs K=k$, put $E=N\sm K$ and
$\cF=\{A\subseteq E:\abs A\le a-k\}$; $\cF$ contains $\emptyset$ because $a\ge k$. For $A\in\cF$ the
game $x^Ar=\sum_{\abs B\le a}c_B\,u_{A\cup B}$ vanishes on $D$, and it belongs to $\cV_t$ because
$\abs{A\cup B}\le(a-k)+a\le t$. Since $D$ is determining, $I_K(x^Ar)=0$. As $A\cap K=\emptyset$, we
have $K\subseteq A\cup B$ if and only if $K\subseteq B$; writing $B=K\cup B'$ with $B'\in\cF$ we get
$\abs{A\cup B}-k+1=1+\abs{A\cup B'}$, and therefore
\[
  0=I_K(x^Ar)=\sum_{B'\in\cF}\frac{c_{K\cup B'}}{1+\abs{A\cup B'}}\qquad\text{for all }A\in\cF .
\]
This is a square linear system $Gz=0$ with $z_{B'}=c_{K\cup B'}$ and
$G_{A,B'}=1/(1+\abs{A\cup B'})$, indexed by $\cF$. By Lemma~\ref{app:pd} ($\theta\equiv1$) the
matrix $G$ is positive definite, so $z=0$: $c_B=0$ for every $B\supseteq K$. As $K$ was an arbitrary
set of size $k$, $c_B=0$ for all $B$ with $\abs B\ge k$.

\emph{Step 2: sets of size less than $k$.} We show by descending induction on $h=k-1,\dots,0$ that
$c_B=0$ for $\abs B=h$. Assume that $c_C=0$ for all $\abs C>h$ (true for $h=k-1$ by Step~1), and
let $\abs B=h$. Choose a set $K\supseteq B$ of size $k$ and put $Q=K\sm B$. The game
\[
  x^Qr=\sum_{\abs C\le h}c_C\,u_{Q\cup C}
\]
vanishes on $D$ and belongs to $\cV_k\subseteq\cV_t$, because $\abs{Q\cup C}\le(k-h)+h$. Hence
$I_K(x^Qr)=0$. Now $K\subseteq Q\cup C$ if and only if $B\subseteq C$, that is, if and only if $C=B$
(because $\abs C\le h=\abs B$), and then $Q\cup C=K$ and $I_K(u_K)=1$. So $0=I_K(x^Qr)=c_B$.

Hence $r=0$: the restriction map $\cV_a\to\RR^D$ is injective and
$\abs D\ge\dim\cV_a=\sum_{j\le a}\binom nj$.

\smallskip
\emph{(a2), coalitions containing $\ell$.} Fix $\ell\in N$ and let $D_\ell^+=\{S\in D:\ell\in S\}$. Let
$\cP_b$ be the space of multilinear polynomials of degree at most $b$ in the variables $x_j$,
$j\in N\sm\ell$; its dimension is $\nu_b$ (note that $b\le t-1\le n-1$). Let
\[
  r=\sum_{B\subseteq N\sm\ell,\ \abs B\le b}c_B\,x^B\in\cP_b\qquad\text{with }r(S\sm\ell)=0\text{ for all }S\in D_\ell^+ ;
\]
we show that $r=0$, so that the linear map $\cP_b\to\RR^{D_\ell^+}$, $r\mapsto(r(S\sm\ell))_{S\in D_\ell^+}$,
is injective and $\abs{D_\ell^+}\ge\nu_b$. (Here and below $r(S)$ depends only on $S\sm\ell$.)

\emph{Step 1.} This step is needed only if $b\ge k$, that is, if $t\ge k+1$; then
$n-1\ge t-1\ge k$, so that $N\sm\ell$ has subsets of size $k$. Fix $K\subseteq N\sm\ell$ with
$\abs K=k$, put $E=N\sm(K\cup\ell)$ and $\cF=\{A\subseteq E:\abs A\le b-k\}$. For $A\in\cF$ consider
the game
\[
  v_A=x_\ell\,x^A\,r=\sum_{B}c_B\,u_{\{\ell\}\cup A\cup B},\qquad v_A(S)=\iv{\ell\in S}\,\iv{A\subseteq S}\,r(S\sm\ell).
\]
It vanishes on every coalition not containing $\ell$ and on every coalition of $D_\ell^+$, hence on
$D$, and it belongs to $\cV_t$ because $\abs{\{\ell\}\cup A\cup B}\le1+(b-k)+b\le t$. So
$I_K(v_A)=0$. Since $K$ is disjoint from $\{\ell\}\cup A$, only the sets $B\supseteq K$ contribute;
with $B=K\cup B'$, $B'\in\cF$, we have $\abs{\{\ell\}\cup A\cup B}-k+1=2+\abs{A\cup B'}$ and
\[
  0=I_K(v_A)=\sum_{B'\in\cF}\frac{c_{K\cup B'}}{2+\abs{A\cup B'}}\qquad\text{for all }A\in\cF .
\]
The matrix of this square system is positive definite by Lemma~\ref{app:pd} ($\theta(x)=x$). Hence
$c_B=0$ for all $B\supseteq K$, and, $K$ being arbitrary, for all $B\subseteq N\sm\ell$ with
$\abs B\ge k$.

\emph{Step 2.} After Step~1 (or at once if $b=k-1$) only coefficients $c_B$ with $\abs B\le k-1$
remain. Descending induction on $h=\min(b,k-1),\dots,0$: assume that $c_C=0$ for all $\abs C>h$, and
let $B\subseteq N\sm\ell$ with $\abs B=h$. Choose a set $K$ of size $k$ with
$K\supseteq B\cup\{\ell\}$ (possible because $h+1\le k\le n$) and put $Q=K\sm(B\cup\ell)$. The game
\[
  x_\ell\,x^Q\,r=\sum_{\abs C\le h}c_C\,u_{\{\ell\}\cup Q\cup C}
\]
vanishes on $D$ and belongs to $\cV_k\subseteq\cV_t$, because
$\abs{\{\ell\}\cup Q\cup C}\le1+(k-1-h)+h$. We have $K\subseteq\{\ell\}\cup Q\cup C$ if and only if
$B\subseteq C$, that is, $C=B$, and then the set is $K$. So $0=I_K(x_\ell x^Qr)=c_B$. (In this step
$K$ contains $\ell$, whereas in Step~1 it avoids $\ell$; with $K\subseteq N\sm\ell$ the product would
have order $k+1$, which is not allowed when $t=k$.) Hence $r=0$.

\smallskip
\emph{(a2), coalitions not containing $\ell$.} Let $D_\ell^-=\{S\in D:\ell\notin S\}$ and let
$r=\sum_Bc_Bx^B\in\cP_b$ satisfy $r(S)=0$ for all $S\in D_\ell^-$. If $b\ge k$, let $K$, $E$, $\cF$ be
as in Step~1 above. For $A\in\cF$ the game
\[
  w_A=(1-x_\ell)\,x^A\,r=\sum_{B}c_B\bigl(u_{A\cup B}-u_{\{\ell\}\cup A\cup B}\bigr)
\]
vanishes on every coalition containing $\ell$ and on $D_\ell^-$, hence on $D$, and belongs to
$\cV_t$. With $B=K\cup B'$ and $m=\abs{A\cup B'}$ we have $I_K(u_{A\cup B})=\frac1{m+1}$ and
$I_K(u_{\{\ell\}\cup A\cup B})=\frac1{m+2}$, and both vanish unless $K\subseteq B$. Hence
\[
  0=I_K(w_A)=\sum_{B'\in\cF}\frac{c_{K\cup B'}}{(1+\abs{A\cup B'})(2+\abs{A\cup B'})}\qquad\text{for all }A\in\cF,
\]
a square system whose matrix is positive definite by Lemma~\ref{app:pd} ($\theta(x)=1-x$). So
$c_B=0$ for $\abs B\ge k$. For the remaining coefficients let $h$, $B$, $K\supseteq B\cup\{\ell\}$ and
$Q$ be as in Step~2 above. The game
\[
  (1-x_\ell)\,x^Q\,r=\sum_{\abs C\le h}c_C\bigl(u_{Q\cup C}-u_{\{\ell\}\cup Q\cup C}\bigr)
\]
vanishes on $D$ and belongs to $\cV_k\subseteq\cV_t$. Since $\ell\in K$ and $\ell\notin Q\cup C$,
$I_K(u_{Q\cup C})=0$; the second term contributes only for $C=B$, with $I_K(u_K)=1$. So
$0=-c_B$. Hence $r=0$, $\abs{D_\ell^-}\ge\nu_b$, and $\abs D=\abs{D_\ell^+}+\abs{D_\ell^-}\ge2\nu_b$.

For the statement on linear rules, extend each rule by zero weights to the design
$D=\bigcup_KD_K$; a game of $\cV_t$ that vanishes on $D$ then has $I_K=0$ for every $K$ of size $k$,
so $D$ is determining for the indices of order $k$.

\smallskip
\emph{(b).} Apply Lemma~\ref{app:lin-reduction} with $\mathcal W=\cV_t$ and
$\Phi=(I_K)_{\abs K=k}$: for a deterministic algorithm, $D(v_0)$ is determining for the indices of
order $k$ on $\cV_t$ for every $v_0\in\cV_t$, so $\abs{D(v_0)}\ge R_k(n,t)$ by (a). For a randomised
algorithm with zero error, fix $v_0\in\cV_t$ and suppose that the set $D_\omega(v_0)$ of coalitions
queried on input $v_0$ has fewer than $R_k(n,t)$ elements with positive probability. Since there
are finitely many designs, there is a fixed design $D_0$, $\abs{D_0}<R_k(n,t)$, with
$\Pr[D_\omega(v_0)=D_0]=\varepsilon>0$. By (a), $D_0$ is not determining: there is $w\in\cV_t$ with
$w|_{D_0}=0$ and $\Phi(w)\ne0$. For every $\omega$ in the event $\{D_\omega(v_0)=D_0\}$ the
deterministic algorithm $\mathrm{ALG}_\omega$ has the same transcript and the same output on $v_0$
and on $v_0+w$ (as in the proof of Lemma~\ref{app:lin-reduction}), whereas
$\Phi(v_0+w)\ne\Phi(v_0)$; so it errs on at least one of the two inputs. Hence one of the two games
$v_0$, $v_0+w\in\cV_t$ receives a wrong answer with probability at least $\varepsilon/2>0$,
contradicting zero error. Only the two inputs $v_0$ and $v_0+w$ are used.

\smallskip
\emph{(c).} Rao's bound for $n$ columns is $\sum_{j\le u}\binom nj$ for strength $2u$ and
$2\sum_{j\le u}\binom{n-1}j$ for strength $2u+1$ \citep[Ch.~2]{hss1999}, and
$\sum_{j\le u}\binom nj=\sum_{j\le u}\binom{n-1}j+\sum_{j\le u-1}\binom{n-1}j$. If $t+k=2u$ then $a=u$,
$b=u-1$, the first term of \eqref{app:eq-Rk} is Rao's expression for strength $2u$, and it exceeds
the second term by $\sum_{j\le u}\binom{n-1}j-\sum_{j\le u-1}\binom{n-1}j=\binom{n-1}u$. If $t+k=2u+1$
then $a=b=u$, the second term is Rao's expression for strength $2u+1$, and it exceeds the first
term by $\binom{n-1}u$.

\smallskip
\emph{(d).} Let $t\ge k+1$; then $\alpha,\beta\ge1$ and $\alpha+\beta=t-k+1$. For $v\in\cV_t$ the
profile $g_K(p)=\sum_{T\supseteq K}m(T)p^{\abs T-k}$ has degree at most $t-k=\alpha+\beta-1$, so
$Q_{\alpha,\beta}[g_K]=\int_0^1g_K=I_K(v)$ by Lemma~\ref{app:quad}(i). By Lemma~\ref{app:gK}(ii) and
(i), for every game and every $r\ge0$,
\[
  g_K^{(r)}(0)=r!\sum_{L\supseteq K,\ \abs L=k+r}g_L(0),\qquad
  g_K^{(r)}(1)=r!\sum_{L\supseteq K,\ \abs L=k+r}g_L(1),
\]
where $g_L(0)=m(L)$ is a linear combination of the values $v(L')$, $L'\subseteq L$ (sizes at most
$k+r$), and $g_L(1)$ of the values $v(N\sm L')$, $L'\subseteq L$ (sizes at least $n-k-r$). The
functional $Q_{\alpha,\beta}$ uses the derivatives of order $r\le\alpha-1$ at $0$ and of order
$r\le\beta-1$ at $1$, hence coalitions of size at most $k+\alpha-1$ or at least $n-(k+\beta-1)$, and
\[
  k+\alpha-1=\Bigl\lceil\frac{t+k-1}2\Bigr\rceil=a,\qquad k+\beta-1=\Bigl\lfloor\frac{t+k-1}2\Bigr\rfloor=b .
\]
So $Q_{\alpha,\beta}[g_K]$ is a linear rule on $D(a,b)$ that is exact on $\cV_t$, and $D(a,b)$ is
determining. The two parts of $D(a,b)$ are disjoint if and only if $a<n-b$, that is, $n\ge t+k$,
and $D(a,b)=2^N$ if and only if $n-b\le a+1$, that is, $n\le t+k$. Let $n\ge t+k$. If $t+k$ is
even, then $b=a-1$, $R_k(n,t)=\sum_{j\le a}\binom nj$ and the excess is
$\sum_{j\le a-1}\binom nj$; if $t+k$ is odd, then $b=a$, $R_k(n,t)=2\sum_{j\le a}\binom{n-1}j$ and the
excess is $2\sum_{j\le a}\bigl[\binom nj-\binom{n-1}j\bigr]=2\sum_{j\le a-1}\binom{n-1}j$. Finally, for
$1\le j\le a$ we have $\binom n{j-1}\big/\binom nj=\frac j{n-j+1}\le\frac a{n-a}$ and
$\binom{n-1}{j-1}\big/\binom{n-1}j=\frac j{n-j}\le\frac a{n-a}$ (note that $a<n$ because
$n\ge t+k\ge2a$), so that $\sum_{j\le a-1}\binom nj\le\frac a{n-a}\sum_{j\le a}\binom nj$ and
$\sum_{j\le a-1}\binom{n-1}j\le\frac a{n-a}\sum_{j\le a}\binom{n-1}j$; in both cases the excess is at
most $\frac a{n-a}R_k(n,t)$.

\smallskip
\emph{(e).} If the only game of $\cV_k$ vanishing on $D$ is zero, $D$ is trivially determining.
Conversely, for $t=k$ we have $a=k$, and (a1) says that a determining design has this property.
Hence $\abs D\ge\dim\cV_k$, and the coalitions of size at most $k$ have the property, because the
dividends $m(T)$, $\abs T\le k$, are linear combinations of their values. For $v\in\cV_k$ and
$\abs K=k$ the only set $T\supseteq K$ with $m(T)\ne0$ is $K$.

\smallskip
\emph{(f).} By (a), (b), (d) and (e), the minimum lies between $R_k(n,t)$ and
$(1+\frac a{n-a})R_k(n,t)$ for $n\ge t+k$. The leading terms are those of the dominant term of
\eqref{app:eq-Rk} given in (c).
\end{proof}

To return every interaction index of order $k$ exactly, for every model of interaction order at
most $t$, a method that sees the model only through coalition values must evaluate at least
$R_k(n,t)=R(n,t+k-1)$ coalitions: as many as the bound of Theorem~\ref{app:cost} requires for
exact Shapley values on models of order $t+k-1$ (when $2\le t+k-1\le n$; otherwise the two
expressions are equal and nothing more is meant). For fixed $k\le t$ and $n\to\infty$ the
coalitions with few players present or few absent do it at this cost up to a factor $1+O(1/n)$.
So, to leading order, each unit of index order costs as much as one unit of interaction order,
and the cost is of order $n^{\lfloor(t+k)/2\rfloor}$.

For $k=1$ parts (a)--(c) are Theorem~\ref{app:cost}, with a proof that does not use
the estimability condition of Online Appendix~1 and that covers $t=1$ (Remark~\ref{app:rem-t1}), and part (d) is
Theorem~\ref{app:hermite}(i),(ii). For $k=2$ part (d) is Corollary~\ref{app:sii} with
$(\alpha,\beta)$ in the role of its $(a,b)$.

\begin{corollary}[All pairs on games of order four]\label{app:pairs4}
Let $n\ge4$.
\begin{enumerate}
\item[(i)] If a design $D$ determines every pairwise index $I_{ij}$ on $\cV_4$, then the only game
of $\cV_3$ that vanishes on $D$ is the zero game, so that
\[
  \abs D\ \ge\ \dim\cV_3=1+n+\binom n2+\binom n3=\frac{n^3+5n+6}6 ;
\]
moreover every player belongs to at least $1+(n-1)+\binom{n-1}2$ coalitions of $D$ and is absent
from at least as many. At least $\dim\cV_3$ distinct coalitions are queried, on every input, by
every deterministic query algorithm that outputs all $I_{ij}$ on $\cV_4$, and with probability one
by every randomised algorithm with zero error.
\item[(ii)] Let $n\ge6$. The coalitions of size at most $3$ together with those of size $n-2$,
$\dim\cV_3+\binom n2$ coalitions in all, determine every $I_{ij}$ on $\cV_4$. Explicitly, for
$v\in\cV_4$ let $m(T)$, $\abs T\le3$, be the dividends computed from the coalitions of size at most
$3$, and for $i\ne j$ let
\begin{gather*}
  y_{ij}=v(N\sm\{i,j\})-\sum_{T\subseteq N\sm\{i,j\},\ \abs T\le3}m(T),\qquad Y_i=\sum_{j\ne i}y_{ij},\\
  s=\frac{\sum_{i\in N}Y_i}{(n-4)(n-5)},\qquad p_i=s-\frac{Y_i}{n-5},\qquad q_{ij}=y_{ij}-s+p_i+p_j .
\end{gather*}
Then
\[
  I_{ij}(v)=m(\{i,j\})+\frac12\sum_{l\notin\{i,j\}}m(\{i,j,l\})+\frac13\,q_{ij}.
\]
\item[(iii)] Hence, for $n\ge6$, the minimum number $q(n)$ of coalitions of a design that
determines all pairwise indices on $\cV_4$ satisfies
\[
  \frac{n^3+5n+6}6\ \le\ q(n)\ \le\ \frac{n^3+5n+6}6+\binom n2\ <\ \Bigl(1+\frac3n\Bigr)\frac{n^3+5n+6}6 ;
\]
$q(n)=\frac{n^3}6(1+O(1/n))$, and no design of $o(n^3)$ coalitions determines all $I_{ij}$ on
$\cV_4$.
\end{enumerate}
\end{corollary}
\begin{proof}
(i) is Theorem~\ref{app:intercost}(a),(b) with $(k,t)=(2,4)$: $a=3$, $b=2$, and the first term of
\eqref{app:eq-Rk} is the larger one by Theorem~\ref{app:intercost}(c).

(ii) Let $v\in\cV_4$ and write
\[
  s=\sum_{\abs T=4}m(T),\qquad p_i=\sum_{\abs T=4,\ T\ni i}m(T),\qquad
  q_{ij}=\sum_{\abs T=4,\ T\supseteq\{i,j\}}m(T);
\]
we show that these numbers are given by the formulas of the statement. By \eqref{app:eq-moebius}, $v(N\sm\{i,j\})$ is the sum of the dividends of the
subsets of $N\sm\{i,j\}$, so $y_{ij}$ is the sum of the dividends of the sets of size $4$ that
contain neither $i$ nor $j$, and by inclusion and exclusion
\[
  y_{ij}=s-p_i-p_j+q_{ij}.
\]
Every set of size $4$ containing $i$ contains three further players, and every set of size $4$
contains four players, so $\sum_{j\ne i}q_{ij}=3p_i$ and $\sum_{j\ne i}p_j=4s-p_i$. Summing over
$j\ne i$,
\[
  Y_i=(n-1)(s-p_i)-(4s-p_i)+3p_i=(n-5)(s-p_i),
\]
and summing over $i$, $\sum_iY_i=(n-5)(n-4)s$. As $n\ge6$, this gives $s$, then $p_i$, then
$q_{ij}$ as stated. Finally $I_{ij}(v)=m(\{i,j\})+\frac12\sum_lm(\{i,j,l\})+\frac13q_{ij}$ by the
definition of the index. The right-hand side is a linear combination of the values of $v$ on the
coalitions of size at most $3$ and of size $n-2$; these sizes are distinct because $n\ge6$.

(iii) follows from (i) and (ii), with $\binom n2\big/\dim\cV_3<3/n$ because
$3n^2(n-1)<3(n^3+5n+6)$.
\end{proof}

The rule $Q_{2,1}[g_{ij}]=\frac23g_{ij}(0)+\frac16g_{ij}'(0)+\frac13g_{ij}(1)$ of
Theorem~\ref{app:intercost}(d) (Corollary~\ref{app:sii} with $(a,b)=(2,1)$), with
$g_{ij}'(0)=\sum_{l\notin\{i,j\}}m(\{i,j,l\})$, is also exact on $\cV_4$. It reads the coalitions of
size at most $3$ and, for each pair, only $N$, $N\sm i$, $N\sm j$ and $N\sm\{i,j\}$; over all pairs
these are $n+1$ coalitions more than in (ii). For $n=6$ the design of (ii) consists of the $57$
coalitions of size at most $4$, and $\dim\cV_4=57$.

For $t=k$ the bound $R_k(n,t)$ is the exact minimum (Theorem~\ref{app:intercost}(e)). The same
holds for $t=k+1$ when $n\ge2k+1$. The proof uses a classical fact on inclusion matrices.

\begin{lemma}[One layer]\label{app:layer}
Let $1\le d\le j\le n-d$ and let $P\in\cV_d$ vanish on every coalition of size $j$. Then there is
$q\in\cV_{d-1}$ with $P(S)=(\abs S-j)\,q(S)$ for all $S\subseteq N$.
\end{lemma}
\begin{proof}
Let $\abs T=i\le d$ and $\abs S=j$. The number of sets $T'$ of size $d$ with
$T\subseteq T'\subseteq S$ is $\iv{T\subseteq S}\binom{j-i}{d-i}$, and $\binom{j-i}{d-i}\ge1$ because
$j\ge d$; so on the coalitions of size $j$ the game $u_T$ is a multiple of
$\sum_{T'\supseteq T,\ \abs{T'}=d}u_{T'}$. Hence the restrictions of the games of $\cV_d$ to the
coalitions of size $j$ are spanned by the restrictions of the games $u_{T'}$, $\abs{T'}=d$. These
are linearly independent: the matrix $(\iv{T'\subseteq S})$, with rows indexed by the sets $T'$ of
size $d$ and columns by the sets $S$ of size $j$, has rank $\binom nd$ when $d\le j\le n-d$
\citep{gottlieb1966}. So the restriction map from $\cV_d$ to the functions on the coalitions of
size $j$ has rank $\binom nd$, and its kernel has dimension $\dim\cV_d-\binom nd=\dim\cV_{d-1}$. The
linear map $q\mapsto(\abs{\,\cdot\,}-j)\,q$ sends $\cV_{d-1}$ into this kernel: the product belongs
to $\cV_d$ by Lemma~\ref{app:poly}, because $\abs S=\sum_ix_i(S)$. It is injective: if
$(\abs S-j)q(S)=0$ for all $S$, then $q$ vanishes on all coalitions of size at most $d-1<j$, so all
dividends of $q$ of size at most $d-1$ vanish and $q=0$. By the dimension count it is onto the
kernel.
\end{proof}

\begin{proposition}[The bound is attained for $t=k+1$]\label{app:tk1}
Let $k\ge1$ and $n\ge2k+1$. The design $D$ of the coalitions whose size belongs to
\[
  \Lambda=\{k,\,k-2,\,k-4,\dots\}\cup\{n-k,\,n-k+2,\,n-k+4,\dots\}
  =\bigl\{k-2i,\ n-k+2i:\ 0\le i\le\lfloor k/2\rfloor\bigr\}
\]
is determining for the indices of order $k$ on $\cV_{k+1}$, and
$\abs D=2\sum_{j\le k}\binom{n-1}j=R_k(n,k+1)$. Hence the minimum number of coalitions of a design
that is determining for the indices of order $k$ on $\cV_{k+1}$ is exactly $R_k(n,k+1)$. In
particular, for $n\ge5$ all pairwise indices $I_{ij}$ are determined on $\cV_3$ by the $n^2-n+2$
coalitions of sizes $0$, $2$, $n-2$ and $n$, and by no design with fewer coalitions.
\end{proposition}
\begin{proof}
The $2(\lfloor k/2\rfloor+1)$ sizes of $\Lambda$ are distinct because $k<n-k$, so
$\abs D=2\sum_{i}\binom n{k-2i}=2\sum_i\bigl[\binom{n-1}{k-2i}+\binom{n-1}{k-2i-1}\bigr]=2\sum_{j\le k}\binom{n-1}j$,
which is $R_k(n,k+1)$ by Theorem~\ref{app:intercost}(c) ($t+k$ is odd, $a=b=k$). It remains to show
that $D$ is determining; the lower bound is Theorem~\ref{app:intercost}(a).

Let $w\in\cV_{k+1}$ vanish on $D$, with Walsh coefficients $\beta_T$. The design $D$ is closed under
complementation, so $u(S)=w(S)+(-1)^kw(N\sm S)$ vanishes on $D$. Since
$\chi_T(N\sm S)=(-1)^{\abs T}\chi_T(S)$, \eqref{app:eq-walsh} gives
\[
  u=\sum_T\bigl(1+(-1)^{k+\abs T}\bigr)\beta_T\,\chi_T=2\sum_{\abs T\equiv k\ (\mathrm{mod}\ 2)}\beta_T\,\chi_T ,
\]
and $\beta_T=0$ for $\abs T>k+1$ (Lemma~\ref{app:walsh}(i)), so only sets with $\abs T\le k$ occur and
$u\in\cV_k$. Order the sizes of $\Lambda$ as $j_1=k$, $j_2=n-k$, $j_3=k-2$, $j_4=n-k+2,\dots$, that
is, $j_{2i+1}=k-2i$ and $j_{2i+2}=n-k+2i$; there are at least $k+1$ of them. Put $P_0=u$. For
$m=1,\dots,k$ suppose that $P_{m-1}\in\cV_{k-m+1}$ vanishes on the coalitions of sizes
$j_m,j_{m+1},\dots$, and let $d=k-m+1\ge1$. Then $d\le j_m\le n-d$: for $m=2i+1$ we have $j_m=d$ and
$d\le k<n-d$; for $m=2i+2$ we have $d=k-2i-1<n-k+2i=j_m=n-d-1$. By Lemma~\ref{app:layer} there is
$P_m\in\cV_{k-m}$ with $P_{m-1}(S)=(\abs S-j_m)P_m(S)$, and $P_m$ vanishes on the coalitions of sizes
$j_{m+1},j_{m+2},\dots$, on which $\abs S\ne j_m$. After $k$ steps $P_k\in\cV_0$ is a constant that
vanishes on the coalitions of size $j_{k+1}$, so $P_k=0$ and therefore $u=0$. By the uniqueness of
the Walsh expansion, $\beta_T=0$ for all $T$ with $\abs T\equiv k$ modulo $2$, in particular for
$\abs T=k$. Finally, by Lemma~\ref{app:gK}(iii), for $\abs K=k$ and $w\in\cV_{k+1}$,
\[
  g_K(p)=2^k\beta_K+2^k(2p-1)\sum_{T\supseteq K,\ \abs T=k+1}\beta_T,\qquad
  I_K(w)=\int_0^1g_K=2^k\beta_K=0 ,
\]
because $\int_0^1(2p-1)\dd p=0$.
\end{proof}

For $k=1$ the design of Proposition~\ref{app:tk1} consists of the coalitions of sizes $1$ and $n-1$
(Online Appendix~1). For $k=2$ it has $2n$ coalitions fewer than the design $D(2,2)$ of
Corollary~\ref{app:sii} ($n^2-n+2$ against $n^2+n+2$); it is the design of sizes $\{0,2,n-2,n\}$ of
Online Appendix~1, which determines the Shapley values on $\cV_4$ for $n=8$
and for no other $n$ with $5\le n\le200$, but the pairwise indices on $\cV_3$ for every $n\ge5$. The pairwise indices thus cost exactly
$1+n+\binom n2$ values on $\cV_2$, exactly $n^2-n+2$ on $\cV_3$ ($n\ge5$), and between
$\frac16(n^3+5n+6)$ and $\frac16(n^3+5n+6)+\binom n2$ on $\cV_4$ ($n\ge6$).

\begin{remark}[Scope and lineage]\label{app:rem-intercost}
(1) \emph{Scope.} The hypotheses are those of Theorem~\ref{app:cost}, with ``all indices of order
$k$ jointly'' in place of ``all players jointly'': exact output, exact answers, the whole class
$\cV_t$, $v(\emptyset)$ unknown. The scope remark of Online Appendix~1 applies. We have not determined the cost
of a single index $I_K$ (for $k=1$ see Online Appendix~1).

(2) \emph{The bound is not attained in general.} It is the exact minimum for $t=k$ and for
$t=k+1$, $n\ge2k+1$. For $t\ge k+2$ it is not attained in general: not for $n\le4$, and not for
pairs with $t=n-1$ and $n=5,6,7$ (Online Appendix~1), although
it is for $(k,t,n)=(1,4,8)$ (Online Appendix~1). For $t=n$ the only determining design
is $2^N$, for every $k$, because the indicator game of a coalition $S$ has $I_K\ne0$ for every $K$
(Lemma~\ref{app:gK}(i) and the Beta integral, as in Online Appendix~1), whereas
$R_k(n,n)<2^n$ for $k\le n-2$. Whether
$R_k(n,t)$ is attained for infinitely many $n$ when $t\ge k+2$ is open, as it is for $k=1$.

(3) \emph{Other indices.} The proof of Theorem~\ref{app:intercost}(a) uses the index only through
its values $\iv{K\subseteq T}\,\kappa(\abs T-k)$ on the unanimity games, with
$\kappa(m)=\int_0^1p^m\dd p$. Let $\mu$ be a probability measure on $[0,1]$ with $\mu((0,1))>0$ and
$I^\mu_K(v)=\int g_K\dd\mu$, so that $\kappa(m)=\int p^m\dd\mu(p)$. The three matrices of the proof
become $\bigl(\int p^{\abs{A\cup B'}}\theta(p)\dd\mu(p)\bigr)$ with $\theta=1$, $p$ and $1-p$; they
are positive definite, because the quadratic form $q_p(z)$ of the proof of Lemma~\ref{app:pd} is
positive for every $p\in(0,1)$ and non-negative for $p\in\{0,1\}$, and Step~2 uses only
$I^\mu_K(u_K)=1$. Hence parts (a)--(c) hold for $I^\mu_K$. In particular all Banzhaf interaction
indices $g_K(\frac12)=2^k\beta_K$ of order $k$ require at least $R_k(n,t)$ coalitions on $\cV_t$;
this is consistent with Proposition~\ref{app:pairoa}(b), since an orthogonal array of strength $t+k$
has at least that many rows. For $\mu$ concentrated on $\{0,1\}$ the argument fails, as it must:
$g_K(0)=m(K)$ is determined on every $\cV_t$ by the coalitions of size at most $k$. We make no
statement about interaction indices that are not of this form.

(4) \emph{Lineage.} The technique is that of Theorem~\ref{app:cost} (Remark~\ref{app:rem-lineage}).
Part (e) is M\"obius inversion and is not new. On $\cV_{k+1}$ we have $I_K=2^k\beta_K$, so the case
$t=k+1$ concerns the estimability of all $k$-factor interactions in the model with all effects of
order at most $k+1$; for $k=1$ this is the bound of \citet{webb1968} and
\citet{margolin1969a,margolin1969b} for designs of resolution~IV.
For $k=2$ the number $n^2-n+2=R_2(n,3)$ is the bound that \citet{webb1968} gave, without written
proof, for designs of resolution~VI, which must estimate the mean, the main effects and the
two-factor interactions; his column-independence argument for resolution~IV, with one more step
for the lower orders, gives the bound of part~(a) for designs whenever $t=k+1$. For $k=1$ the
design of Proposition~\ref{app:tk1} is a fold-over of the kind Webb lists as minimal for
resolution~IV, and for $k=2$, $n=6$ it is the half replicate of resolution~VI that he gives as
minimal. The attainment for every $n\ge2k+1$ and the bound for $t\ge k+2$ we have not found
earlier.
\end{remark}

%% file: appendix/C_endlayer.tex
\section{Proofs of Theorems 3 and 4 and Proposition~\texorpdfstring{\ref{prop:regression}}{5}}\label{appx:endlayer}\label{app:sec-end}

This appendix proves Theorems~3 and~4 and Proposition~\ref{prop:regression} (statements on
pages~\pageref{thm:endlayer}, \pageref{thm:beyond} and~\pageref{prop:regression}). The end-layer rule $H(a,b)$ of the main text is the rule of
Definition~\ref{app:H}, called here the Hermite rule because it applies two-point Hermite quadrature
to the profile. Lemma~\ref{app:quad} gives this quadrature with its remainder, and
Lemma~\ref{app:deriv} shows that the derivatives it needs at the two ends of the profile are read
from the end layers. Theorem~3 is Theorem~\ref{app:hermite}, with the same hypotheses and parts.
Theorem~4 is Theorem~\ref{app:beyond}: the main text's part~(i) is part~(i) with the constants of
part~(ii), its part~(ii) is part~(v), and its part~(iii) is part~(vi). Part~(iv) gives the values of
null and symmetric players, of which Section~\ref{sec:hyb-error} uses the first, and part~(vii)
the noise factor of $H(2,2)$. Section~\ref{appx:endlayer-regression} proves
Proposition~\ref{prop:regression}.

For integers $a,b\ge1$ let
\[
  D(a,b)=\{S\subseteq N:\ \abs S\le a\ \text{ or }\ \abs S\ge n-b\}
\]
be the union of the $a+1$ bottom layers and the $b+1$ top layers of the coalition lattice. If
$n>a+b$ the two parts are disjoint and
$\abs{D(a,b)}=\sum_{j\le a}\binom nj+\sum_{j\le b}\binom nj$.

\subsection{Two-Point Hermite Quadrature}

\begin{lemma}[Two-point Hermite quadrature with remainder]\label{app:quad}
Let $a,b\ge1$, $t=a+b$, and for $f\in C^{t}[0,1]$ define
\begin{equation}\label{app:eq-Q}
\begin{gathered}
  Q_{a,b}[f]=\sum_{j=0}^{a-1}\alpha_j\,f^{(j)}(0)+\sum_{j=0}^{b-1}(-1)^j\gamma_j\,f^{(j)}(1),\\
  \alpha_j=\binom a{j+1}\frac{(t-1-j)!}{t!},\qquad \gamma_j=\binom b{j+1}\frac{(t-1-j)!}{t!}.
\end{gathered}
\end{equation}
Then
\begin{equation}\label{app:eq-remainder}
  Q_{a,b}[f]-\int_0^1f(x)\dd x=\frac{(-1)^{b+1}}{t!}\int_0^1x^b(1-x)^a\,f^{(t)}(x)\dd x .
\end{equation}
Consequently:
\begin{enumerate}
\item[(i)] $Q_{a,b}[f]=\int_0^1f$ for every polynomial $f$ of degree at most $t-1$; equivalently,
$Q_{a,b}[f]$ is the integral of the Hermite interpolant of $f$ of degree at most $t-1$ matching
$f^{(j)}(0)$, $j<a$, and $f^{(j)}(1)$, $j<b$;
\item[(ii)] $\bigl\lvert Q_{a,b}[f]-\int_0^1f\bigr\rvert\le\dfrac{a!\,b!}{(t+1)!\,t!}\,\max_{[0,1]}\abs{f^{(t)}}$,
with equality if $f^{(t)}$ is constant;
\item[(iii)] $Q_{a,b}[f]=Q_{b,a}[\tilde f]$ where $\tilde f(x)=f(1-x)$;
\item[(iv)] for integers $k\ge1$, the number $e_{a,b}(k):=Q_{a,b}[x^{k-1}]-\frac1k$ equals $0$ for
$k\le t$ and
\begin{equation}\label{app:eq-e}
  e_{a,b}(k)=(-1)^{b+1}\,\frac{a!}{(a+b)!}\cdot\frac{(k-a-1)(k-a-2)\cdots(k-a-b)}{k}\quad\text{for }k>t .
\end{equation}
(The right-hand side of \eqref{app:eq-e} also vanishes for $a<k\le t$, but not for $k\le a$.)
\end{enumerate}
\end{lemma}
\begin{proof}
Let $K(x)=x^b(x-1)^a/t!$, a polynomial of degree $t$ with $K^{(t)}\equiv1$. Integrating by parts $t$
times,
\begin{equation}\label{app:eq-parts}
  \int_0^1f\dd x=\int_0^1K^{(t)}f\dd x=\sum_{j=0}^{t-1}(-1)^j\Bigl[K^{(t-1-j)}f^{(j)}\Bigr]_0^1+(-1)^t\int_0^1K\,f^{(t)}\dd x .
\end{equation}
Expanding $K(x)=\frac1{t!}\sum_{l=0}^a\binom al(-1)^{a-l}x^{b+l}$, the derivative of order $m=t-1-j$ at
$0$ is $m!$ times the coefficient of $x^m$: it vanishes unless $l=m-b=a-1-j\ge0$, i.e.\ $j\le a-1$,
and then
\[
  K^{(t-1-j)}(0)=\frac{(t-1-j)!}{t!}\binom a{a-1-j}(-1)^{j+1}=(-1)^{j+1}\alpha_j .
\]
Expanding $K(x)=\frac1{t!}(x-1)^a\bigl(1+(x-1)\bigr)^b=\frac1{t!}\sum_{l=0}^b\binom bl(x-1)^{a+l}$, the
derivative of order $m=t-1-j$ at $1$ vanishes unless $l=m-a=b-1-j\ge0$, i.e.\ $j\le b-1$, and then
$K^{(t-1-j)}(1)=\frac{(t-1-j)!}{t!}\binom b{b-1-j}=\gamma_j$. Hence the boundary terms of
\eqref{app:eq-parts} are
$\sum_{j<b}(-1)^j\gamma_jf^{(j)}(1)-\sum_{j<a}(-1)^j(-1)^{j+1}\alpha_jf^{(j)}(0)=Q_{a,b}[f]$, and
\[
  \int_0^1f\dd x-Q_{a,b}[f]=(-1)^t\int_0^1K\,f^{(t)}\dd x=\frac{(-1)^{t+a}}{t!}\int_0^1x^b(1-x)^af^{(t)}(x)\dd x ,
\]
which is \eqref{app:eq-remainder} since $(-1)^{t+a}=(-1)^b$.

(i) If $\deg f\le t-1$ then $f^{(t)}=0$. The Hermite interpolant $h$ of $f$ (it exists and is unique,
because a polynomial of degree at most $t-1$ with a zero of order $a$ at $0$ and of order $b$ at $1$
vanishes identically) has degree at most $t-1$
and the same data as $f$, so $Q_{a,b}[f]=Q_{a,b}[h]=\int_0^1h$. (ii) The kernel $x^b(1-x)^a$ is
non-negative and $\int_0^1x^b(1-x)^a\dd x=a!\,b!/(t+1)!$ (Beta integral). (iii) Since
$\tilde f^{(j)}(0)=(-1)^jf^{(j)}(1)$ and $\tilde f^{(j)}(1)=(-1)^jf^{(j)}(0)$, the definition
\eqref{app:eq-Q} of $Q_{b,a}[\tilde f]$ gives
$\sum_{j<b}\gamma_j(-1)^jf^{(j)}(1)+\sum_{j<a}(-1)^j\alpha_j(-1)^jf^{(j)}(0)=Q_{a,b}[f]$ (the roles of
$\alpha$ and $\gamma$ are exchanged when $a$ and $b$ are). (iv) For $k\le t$ this is (i). For $k>t$
and $f=x^{k-1}$ we have $f^{(t)}=\frac{(k-1)!}{(k-1-t)!}x^{k-1-t}$, and by \eqref{app:eq-remainder} and the
Beta integral $\int_0^1x^{k-1-a}(1-x)^a\dd x=(k-1-a)!\,a!/k!$,
\[
  e_{a,b}(k)=\frac{(-1)^{b+1}}{t!}\cdot\frac{(k-1)!}{(k-1-t)!}\cdot\frac{(k-1-a)!\,a!}{k!}
   =(-1)^{b+1}\frac{a!}{t!}\cdot\frac1k\cdot\frac{(k-1-a)!}{(k-1-t)!},
\]
and $(k-1-a)!/(k-1-t)!=(k-a-1)(k-a-2)\cdots(k-t)$ has $t-a=b$ factors.
\end{proof}

\subsection{End Layers Give End-Point Derivatives}

\begin{lemma}\label{app:deriv}
For every game $v$, every player $i$ and every $k\ge0$,
\[
  g_i^{(k)}(0)=k!\;\mu_i^{k+1}(v),\qquad g_i^{(k)}(1)=(-1)^k\,k!\;\mu_i^{k+1}(v^*).
\]
The numbers $\mu_i^s(v)$, $s\le a$, are linear combinations of the values $v(S)$, $\abs S\le a$; the
numbers $\mu_i^s(v^*)$, $s\le b$, are linear combinations of the values $v(S)$, $\abs S\ge n-b$.
\end{lemma}
\begin{proof}
By Lemma~\ref{app:owen}(i), $g_i(p)=\sum_s\mu_i^s(v)p^{s-1}$, which gives the derivatives at $0$. By
Lemma~\ref{app:dual}(i), $g_i[v](p)=g_i[v^*](1-p)=\sum_s\mu_i^s(v^*)(1-p)^{s-1}$, which gives the
derivatives at $1$. A dividend $m_v(T)=\sum_{S\subseteq T}(-1)^{\abs T-\abs S}v(S)$ involves only
coalitions of size at most $\abs T$, and
$m_{v^*}(T)=\sum_{S\subseteq T}(-1)^{\abs T-\abs S}\bigl(v(N)-v(N\sm S)\bigr)$ involves only $N$ and
the coalitions $N\sm S$, $S\subseteq T$, of size at least $n-\abs T$.
\end{proof}

\begin{definition}[Hermite rule $H(a,b)$]\label{app:H}
For $a,b\ge1$ with $a+b<n$, the rule $H(a,b)$ is $\hat\phi_i(v)=Q_{a,b}\bigl[g_i[v]\bigr]$, $i\in N$.
By \eqref{app:eq-Q} and Lemma~\ref{app:deriv}, with $t=a+b$,
\begin{equation}\label{app:eq-Hab}
\begin{gathered}
  \hat\phi_i(v)=\sum_{s=1}^{a}\lambda_s(a,b)\,\mu_i^s(v)+\sum_{s=1}^{b}\lambda_s(b,a)\,\mu_i^s(v^*),\\
  \lambda_s(a,b)=\binom as\frac{(s-1)!\,(t-s)!}{t!},
\end{gathered}
\end{equation}
a linear rule on the design $D(a,b)$. Indeed, the coefficient of $\mu_i^s(v)$ is
$\alpha_{s-1}\,(s-1)!=\lambda_s(a,b)$, and that of $\mu_i^s(v^*)$ is
$(-1)^{s-1}\gamma_{s-1}\cdot(-1)^{s-1}(s-1)!=\lambda_s(b,a)$.
\end{definition}

The exact Shapley value is $\sum_{s\ge1}\mu_i^s(v)/s$; the rule \eqref{app:eq-Hab} replaces the weights
$1/s$ of the dividend sums of $v$ by $\lambda_s(a,b)$ for $s\le a$, drops the others, and adds the
symmetric expression for the dual game. The first cases are, with
$g_i(0)=v(\{i\})-v(\emptyset)$, $g_i(1)=v(N)-v(N\sm i)$,
$g_i'(0)=\sum_{j\ne i}[v(\{i,j\})-v(\{i\})-v(\{j\})+v(\emptyset)]$ and
$g_i'(1)=\sum_{j\ne i}[v(N)-v(N\sm i)-v(N\sm j)+v(N\sm\{i,j\})]$:
\begin{align*}
 H(1,1):\quad&\tfrac12g_i(0)+\tfrac12g_i(1),\\
 H(2,1):\quad&\tfrac23g_i(0)+\tfrac16g_i'(0)+\tfrac13g_i(1),\\
 H(2,2):\quad&\tfrac12\bigl(g_i(0)+g_i(1)\bigr)+\tfrac1{12}\bigl(g_i'(0)-g_i'(1)\bigr),\\
 H(3,2):\quad&\tfrac35g_i(0)+\tfrac3{20}g_i'(0)+\tfrac1{60}g_i''(0)+\tfrac25g_i(1)-\tfrac1{20}g_i'(1),\\
 H(3,3):\quad&\tfrac12\bigl(g_i(0)+g_i(1)\bigr)+\tfrac1{10}\bigl(g_i'(0)-g_i'(1)\bigr)+\tfrac1{120}\bigl(g_i''(0)+g_i''(1)\bigr).
\end{align*}
The order-2 rule $H(1,1)$, the average of the first and the last marginal contribution, is
classical; for graph games it is Theorem~1 of \citet{deng1994}. The identity $\phi_i=\frac12g_i(0)+\frac12g_i(1)$ on $\cV_2$ appears as
the equality case of a bound for variance-based Shapley effects in \citet[Prop.~3]{plischke2021}, and it underlies the
exactness of paired sampling for games of interaction order two
\citep[Cor.~2.5 and Prop.~3.1]{mayer2025}; see also \citet{fumagalli2026polyshap}.

\subsection{Proof of Theorem 3 (End-Layer Rules)}\label{appx:endlayer-exact}

\begin{theorem}[Hermite rules]\label{app:hermite}
Let $a,b\ge1$, $t=a+b$ and $n>t$.
\begin{enumerate}
\item[(i)] The rule $H(a,b)$ is exact on $\cV_{a+b}$ for every player. It reads only coalitions
of the design $D(a,b)$, hence at most $\sum_{j\le a}\binom nj+\sum_{j\le b}\binom nj$ coalition values.
\item[(ii)] For $a=\lceil t/2\rceil$ and $b=\lfloor t/2\rfloor$,
\[
  \abs{D(a,b)}-R(n,t)=\begin{cases}2\sum_{j\le t/2-1}\binom{n-1}j,& t\text{ even},\\[3pt]
   \sum_{j\le(t-1)/2}\binom nj,& t\text{ odd},\end{cases}
\]
so that $\abs{D(a,b)}/R(n,t)=1+O(1/n)$ as $n\to\infty$ with $t$ fixed.
\item[(iii)] If $n\ge a+b+2$, then for no player is there a linear rule on $D(a,b)$ that is exact on
$\cV_{a+b+1}$: the interaction degree of exactness of the design $D(a,b)$ is exactly $a+b$. (If
$n=a+b+1$ then $D(a,b)=2^N$.)
\end{enumerate}
\end{theorem}
\begin{proof}
(i) If $v\in\cV_t$ then $g_i$ is a polynomial of degree at most $t-1$ (Lemma~\ref{app:owen}(i)), so
$\hat\phi_i(v)=Q_{a,b}[g_i]=\int_0^1g_i=\phi_i(v)$ by Lemma~\ref{app:quad}(i) and
Lemma~\ref{app:owen}(ii). By Lemma~\ref{app:deriv} the rule reads only coalitions of $D(a,b)$, whose
two parts are disjoint because $a<n-b$.

(ii) For $t=2e$ we have $a=b=e$, $\abs{D(a,b)}=2\sum_{j\le e}\binom nj$ and, by
Theorem~\ref{app:cost}(c), $R(n,t)=2\sum_{j\le e}\binom{n-1}j$; the difference is
$2\sum_{j\le e}\binom{n-1}{j-1}$. For $t=2e+1$ we have $a=e+1$, $b=e$,
$\abs{D(a,b)}=\sum_{j\le e+1}\binom nj+\sum_{j\le e}\binom nj$ and $R(n,t)=\sum_{j\le e+1}\binom nj$. In
both cases the difference is a polynomial in $n$ of degree one less than that of $R(n,t)$.

(iii) Let $n\ge t+2$. By the symmetry of $D(a,b)$ under permutations of the players it suffices to
treat player $1$, and by Lemma~\ref{app:determining} it suffices to exhibit a game
$w\in\cV_{t+1}$ vanishing on $D(a,b)$ with $\phi_1(w)\ne0$. Let $N'=N\sm\{1,2\}$, $\abs{N'}=n-2$, and
\[
  h(s)=\prod_{j=0}^{a-1}(s-j)\prod_{j=n-b-1}^{n-2}(s-j),\qquad w(S)=\bigl(x_1(S)-x_2(S)\bigr)\,h(\abs{S\cap N'}).
\]
Since $\abs{S\cap N'}=\sum_{j\in N'}x_j(S)$ and $\deg h=t$, $w$ is a polynomial of degree at most $t+1$
in $x$, so $w\in\cV_{t+1}$ by Lemma~\ref{app:poly}. If $S$ contains both or none of the players
$1,2$ then $w(S)=0$. Otherwise $\abs{S\cap N'}=\abs S-1$ and $1\le\abs S\le n-1$: if $\abs S\le a$ then
$\abs{S\cap N'}\in\{0,\dots,a-1\}$, and if $\abs S\ge n-b$ then $\abs{S\cap N'}\in\{n-b-1,\dots,n-2\}$; in
both cases $h(\abs{S\cap N'})=0$ (the two sets of roots of $h$ are disjoint because $a-1<n-b-1$). So $w$ vanishes on $D(a,b)$. For $S\subseteq N\sm1$ we have
$\Delta_1w(S)=h(\abs{S\cap N'})$, and under $S_p$ the variable $\abs{S_p\cap N'}$ is binomial
$(n-2,p)$; hence
\begin{align*}
  \phi_1(w)&=\int_0^1\sum_{s=0}^{n-2}\binom{n-2}sp^s(1-p)^{n-2-s}h(s)\dd p\\
  &=\frac1{n-1}\sum_{s=0}^{n-2}h(s)=\frac1{n-1}\sum_{s=a}^{n-b-2}h(s),
\end{align*}
where we used $\binom{n-2}s\int_0^1p^s(1-p)^{n-2-s}\dd p=\frac1{n-1}$ and the roots of $h$.
The last range is non-empty because $n\ge a+b+2$, and for $a\le s\le n-b-2$ the first product in $h(s)$
is positive while the second consists of $b$ negative factors. All terms have the sign $(-1)^b$, so
$\phi_1(w)\ne0$. If $n=a+b+1$ then $n-b=a+1$ and $D(a,b)$ contains every coalition.
\end{proof}

\subsection{Proof of Theorem 4 (Error of an End-Layer Rule)}\label{appx:endlayer-beyond}

\begin{theorem}[Error of $H(a,b)$ on arbitrary games]\label{app:beyond}
Let $a,b\ge1$, $t=a+b<n$, let $v$ be an arbitrary game and $\hat\phi=H(a,b)(v)$. Let $e_{a,b}(k)$ be
the constants of Lemma~\ref{app:quad}(iv).
\begin{enumerate}
\item[(i)] \emph{Error formula.} For every player $i$,
\[
  \hat\phi_i-\phi_i=\sum_{T\ni i,\ \abs T>t}m_v(T)\,e_{a,b}(\abs T)
                   =\sum_{T\ni i,\ \abs T>t}m_{v^*}(T)\,e_{b,a}(\abs T).
\]
\item[(ii)] \emph{Constants.} For $k>t$, $e_{a,b}(k)$ is given by \eqref{app:eq-e}; it is non-zero and has
the sign $(-1)^{b+1}$ for every $k>t$; $\abs{e_{a,b}(k)}$ is strictly increasing in $k>t$;
\[
  e_{a,b}(t+1)=(-1)^{b+1}\frac{a!\,b!}{(t+1)!},\qquad
  \lim_{k\to\infty}\frac{e_{a,b}(k)}{k^{\,b-1}}=(-1)^{b+1}\frac{a!}{(a+b)!}.
\]
In particular, for $k>t$,
\begin{align*}
 e_{1,1}(k)&=\frac{k-2}{2k}, & e_{2,1}(k)&=\frac{k-3}{3k}, \\
 e_{1,2}(k)&=-\frac{(k-2)(k-3)}{6k}, & e_{2,2}(k)&=-\frac{(k-3)(k-4)}{12k}, \\
 e_{3,2}(k)&=-\frac{(k-4)(k-5)}{20k}, & e_{3,3}(k)&=\frac{(k-4)(k-5)(k-6)}{120k}.
\end{align*}
\item[(iii)] \emph{Integral form and a priori bound.}
\begin{align*}
  \hat\phi_i-\phi_i&=\frac{(-1)^{b+1}}{t!}\int_0^1p^b(1-p)^a\,g_i^{(t)}(p)\dd p,\\
  \abs{\hat\phi_i-\phi_i}&\le\frac{a!\,b!}{(t+1)!\,t!}\,\max_{p\in[0,1]}\bigl\lvert g_i^{(t)}(p)\bigr\rvert .
\end{align*}
Equality holds in the bound if and only if $g_i^{(t)}$ is constant, that is, if and only if
$\mu_i^s(v)=0$ for all $s\ge t+2$; in particular for every $v\in\cV_{t+1}$. The bound is in terms of a
derivative of the profile and not of the size of the game; for the latter see (vii).
\item[(iv)] \emph{Structure.} $v\mapsto\hat\phi(v)$ is linear. If $\Delta_iv\equiv c$ is constant
(dummy player) then $\hat\phi_i=c$; in particular $\hat\phi_i=0$ for a null player. If $i$ and $j$ are symmetric
($v(S\cup i)=v(S\cup j)$ for all $S\subseteq N\sm\{i,j\}$) then $\hat\phi_i=\hat\phi_j$. Duality:
$H(a,b)(v)=H(b,a)(v^*)$; in particular the symmetric rules $H(a,a)$ take the same values on $v$ and
on $v^*$.
\item[(v)] \emph{Efficiency gap.} With $M_k=\sum_{\abs T=k}m_v(T)$,
\[
  \sum_{i\in N}\hat\phi_i-\bigl(v(N)-v(\emptyset)\bigr)=\sum_{k=t+1}^{n}k\,e_{a,b}(k)\,M_k .
\]
\item[(vi)] \emph{Threshold games.} For the game $\tau_q(S)=\iv{\abs S\ge q}$ with $a<q\le n-b$,
$\hat\phi_i=0$ for every player, whereas $\phi_i=1/n$; the efficiency gap is $-1$.
\item[(vii)] \emph{Weights and norms.} Write $\hat\phi_i(v)=\sum_{S\in D(a,b)}w^i_S\,v(S)$. For
$\abs S=r\le a$,
\begin{align*}
  w^i_S&=\sum_{s=r}^{a}(-1)^{s-r}\binom{n-r}{s-r}\lambda_s(a,b)\quad(i\in S),\\
  w^i_S&=\sum_{s=r+1}^{a}(-1)^{s-r}\binom{n-r-1}{s-r-1}\lambda_s(a,b)\quad(i\notin S),
\end{align*}
and for $\abs S=n-r$, $r\le b$,
\begin{align*}
  w^i_S&=-\sum_{s=r}^{b}(-1)^{s-r}\binom{n-r}{s-r}\lambda_s(b,a)\quad(i\notin S),\\
  w^i_S&=-\sum_{s=r+1}^{b}(-1)^{s-r}\binom{n-r-1}{s-r-1}\lambda_s(b,a)\quad(i\in S).
\end{align*}
For every game, $\abs{\hat\phi_i(v)}\le\lVert w^i\rVert_1\max_S\abs{v(S)}$, with equality when
$v(S)=\operatorname{sign}(w^i_S)$ on $D(a,b)$; consequently the largest error
$\abs{\hat\phi_i(v)-\phi_i(v)}$ over the games with $\max_S\abs{v(S)}\le1$ lies between
$\lVert w^i\rVert_1-2$ and $\lVert w^i\rVert_1+2$. If the values $v(S)$ are observed with uncorrelated
errors of variance $\sigma^2$, the variance of $\hat\phi_i$ is $\sigma^2\lVert w^i\rVert_2^2$. As
$n\to\infty$ with $a,b$ fixed, and with $q=\max(a,b)$,
\begin{align*}
  \lVert w^i\rVert_1&=\Bigl(\frac{2^a\,b!}{(a+b)!}\iv{a\ge b}+\frac{2^b\,a!}{(a+b)!}\iv{b\ge a}\Bigr)\,n^{q-1}\,\bigl(1+O(1/n)\bigr),\\
  \lVert w^i\rVert_2^2&=2\,\Bigl(\frac{b!^2}{(a+b)!^2}\iv{a\ge b}+\frac{a!^2}{(a+b)!^2}\iv{b\ge a}\Bigr)\,n^{2q-2}\,\bigl(1+O(1/n)\bigr).
\end{align*}
Exactly: $\lVert w^i\rVert_1=2$ and $\lVert w^i\rVert_2^2=1$ for $H(1,1)$;
$\lVert w^i\rVert_1=\frac{2n-4}3$ $(n\ge5)$ and $\lVert w^i\rVert_2^2=\frac{n^2-9n+28}{18}$ for $H(2,1)$ and
$H(1,2)$; $\lVert w^i\rVert_1=\frac{2n-8}3$ $(n\ge7)$ and $\lVert w^i\rVert_2^2=\frac{n^2-13n+48}{36}$ for
$H(2,2)$.
\end{enumerate}
\end{theorem}
\begin{proof}
(i) By Definition~\ref{app:H}, Lemma~\ref{app:owen} and the linearity of $Q_{a,b}$,
\[
 \hat\phi_i-\phi_i=Q_{a,b}[g_i]-\int_0^1g_i=\sum_{T\ni i}m_v(T)\Bigl(Q_{a,b}[p^{\abs T-1}]-\frac1{\abs T}\Bigr)
 =\sum_{T\ni i}m_v(T)\,e_{a,b}(\abs T),
\]
and $e_{a,b}(k)=0$ for $k\le t$. For the second expression, note that Lemma~\ref{app:dual}(i)
and Lemma~\ref{app:quad}(iii) give
\[
  Q_{a,b}\bigl[g_i[v]\bigr]=Q_{b,a}\bigl[g_i[v^*]\bigr],\qquad\text{that is,}\qquad H(a,b)(v)=H(b,a)(v^*),
\]
and $\phi_i(v)=\phi_i(v^*)$ by Lemma~\ref{app:dual}(ii); now apply the first expression to $v^*$ and
the rule $H(b,a)$.

(ii) Formula \eqref{app:eq-e} was proved in Lemma~\ref{app:quad}(iv). For $k>t=a+b$ all $b$ factors
$k-a-1,\dots,k-a-b$ are positive, which gives the sign. Writing
$\abs{e_{a,b}(k)}=\frac{a!}{t!}\cdot\frac{k-a-1}{k}\cdot\prod_{j=a+2}^{a+b}(k-j)$, each factor is positive
and non-decreasing in $k$ and the factor $(k-a-1)/k$ is strictly increasing, so $\abs{e_{a,b}(k)}$ is
strictly increasing. At $k=t+1$ the product is $b!$ and the value is
$(-1)^{b+1}a!\,b!/(t!\,(t+1))$. The product of $b$ factors divided by $k$ is asymptotic to $k^{b-1}$.
The six special cases are \eqref{app:eq-e} with $a!/(a+b)!=\frac12,\frac13,\frac16,\frac1{12},\frac1{20},\frac1{120}$.

(iii) The identity is \eqref{app:eq-remainder} for $f=g_i$. The kernel $p^b(1-p)^a$ is positive on
$(0,1)$ with integral $a!\,b!/(t+1)!$, and $g_i^{(t)}$ is continuous, so the modulus of
$\int_0^1p^b(1-p)^ag_i^{(t)}$ is at most $\frac{a!\,b!}{(t+1)!}\max\abs{g_i^{(t)}}$, with equality if and
only if $g_i^{(t)}$ is constant. Since $g_i(p)=\sum_s\mu_i^s(v)p^{s-1}$, this means $\mu_i^s(v)=0$ for
$s-1>t$. If $v\in\cV_{t+1}$ then $g_i$ has degree at most $t$.

(iv) Linearity is clear from \eqref{app:eq-Hab}. If $\Delta_iv\equiv c$ then $g_i\equiv c$ and
$Q_{a,b}[g_i]=c$ by Lemma~\ref{app:quad}(i). The duality $H(a,b)(v)=H(b,a)(v^*)$ was shown in the
proof of (i). If $i,j$ are symmetric then $\Delta_iv(S)=\Delta_jv(S)$ for $S\subseteq N\sm\{i,j\}$
and $\Delta_iv(S\cup j)=v(S\cup\{i,j\})-v(S\cup j)=v(S\cup\{i,j\})-v(S\cup i)=\Delta_jv(S\cup i)$; the
bijection between subsets of $N\sm i$ and of $N\sm j$ that exchanges $i$ and $j$ preserves sizes, so
$g_i=g_j$ and $\hat\phi_i=\hat\phi_j$.

(v) Sum (i) over $i$: each $T$ with $\abs T>t$ is counted $\abs T$ times, and
$\sum_i\phi_i=v(N)-v(\emptyset)$ by Lemma~\ref{app:owen}.

(vi) Since $\tau_q$ vanishes on all coalitions of size less than $q$, its dividends vanish for
$\abs T<q$, so $\mu_i^s(\tau_q)=0$ for $s\le a<q$. The dual is
$\tau_q^*(S)=1-\iv{n-\abs S\ge q}=\iv{\abs S\ge n-q+1}=\tau_{n-q+1}(S)$, and $b<n-q+1$, so
$\mu_i^s(\tau_q^*)=0$ for $s\le b$. By \eqref{app:eq-Hab}, $\hat\phi_i=0$. By symmetry and efficiency
$\phi_i=(\tau_q(N)-\tau_q(\emptyset))/n=1/n$.

(vii) \emph{Weights.} In \eqref{app:eq-Hab},
$\mu_i^s(v)=\sum_{T\ni i,\ \abs T=s}\sum_{S\subseteq T}(-1)^{s-\abs S}v(S)$. The coefficient of $v(S)$,
$\abs S=r$, is $(-1)^{s-r}$ times the number of $s$-sets $T\supseteq S\cup\{i\}$, which is
$\binom{n-r}{s-r}$ if $i\in S$ and $\binom{n-r-1}{s-r-1}$ if $i\notin S$; multiplying by
$\lambda_s(a,b)$ and summing over $s\le a$ gives the first pair of formulas. For the dual game,
$\mu_i^s(v^*)=-\sum_{T\ni i,\ \abs T=s}\sum_{S'\subseteq T}(-1)^{s-\abs{S'}}v(N\sm S')$, because the
terms $v(N)$ cancel ($\sum_{S'\subseteq T}(-1)^{s-\abs{S'}}=0$ for $s\ge1$); the coefficient of
$v(N\sm S')$ is minus the previous count for $S'$, and $i\in S'$ if and only if $i\notin N\sm S'$.
This gives the second pair. (The two families of coalitions are disjoint because $a<n-b$.)

\emph{Sup and variance.} We have $\abs{\sum_Sw^i_Sv(S)}\le\lVert w^i\rVert_1\max\abs v$, with
equality for $v=\operatorname{sign}(w^i)$. The Shapley value is itself $\sum_S\sigma_i(S)v(S)$, with
$\sigma_i(S)$ the coefficient of $v(S)$ in \eqref{app:eq-shapley}, and
$\sum_S\abs{\sigma_i(S)}=2$ (the weights in \eqref{app:eq-shapley} sum to $1$, and each occurs with both
signs), so $\abs{\phi_i(v)}\le2\max\abs v$; the two-sided estimate follows. The variance statement is
the variance of a linear combination of uncorrelated variables.

\emph{Asymptotics.} Fix $a,b$ and $r$. On the bottom side, the weight of a coalition $S\ni i$ of
size $r\ge1$ is a polynomial in $n$ with leading term $(-1)^{a-r}\lambda_a(a,b)\,n^{a-r}/(a-r)!$, and
there are $\binom{n-1}{r-1}\sim n^{r-1}/(r-1)!$ such coalitions; the weight of a coalition
$S\not\ni i$ of size $r\le a-1$ has leading term $(-1)^{a-r}\lambda_a(a,b)\,n^{a-r-1}/(a-r-1)!$ (it is $0$
for $r=a$), and there are $\binom{n-1}r\sim n^r/r!$ of them. Hence each of these $2a$ classes
contributes a term of order $n^{a-1}$ to $\lVert w^i\rVert_1$, and the bottom side contributes
\begin{multline*}
  \lambda_a(a,b)\,n^{a-1}\Bigl[\sum_{r=1}^{a}\frac1{(r-1)!\,(a-r)!}+\sum_{r=0}^{a-1}\frac1{r!\,(a-1-r)!}\Bigr]\bigl(1+O(1/n)\bigr)\\
  =\frac{2^a\,b!}{(a+b)!}\,n^{a-1}\bigl(1+O(1/n)\bigr),
\end{multline*}
because each sum equals $2^{a-1}/(a-1)!$ and $\lambda_a(a,b)=(a-1)!\,b!/(a+b)!$. In
$\lVert w^i\rVert_2^2$ the class of size $r$ contributes a term of order $n^{2a-r-1}$ ($i\in S$) or
$n^{2a-r-2}$ ($i\notin S$), so only the two coalitions $\{i\}$ and $\emptyset$ matter, each with
squared weight $\bigl(\lambda_a(a,b)\,n^{a-1}/(a-1)!\bigr)^2(1+O(1/n))$: the bottom side contributes
$2\,b!^2\,n^{2a-2}/(a+b)!^2\,(1+O(1/n))$. The top side is the same with $a$ and $b$ exchanged (the
dominant coalitions are $N\sm i$ and $N$), and the larger of the two exponents wins.

\emph{Exact values.} The weights of $H(1,1)$ are $\pm\frac12$ on $\{i\},\emptyset,N,N\sm i$. For
$H(2,1)$ they are $\frac{5-n}6$ on $\{i\}$, $\frac{n-5}6$ on $\emptyset$, $\frac16$ on the $n-1$
pairs $\{i,j\}$, $-\frac16$ on the $n-1$ singletons $\{j\}$, $\frac13$ on $N$ and $-\frac13$ on
$N\sm i$; so $\lVert w^i\rVert_1=\frac{2\abs{n-5}+2(n-1)+4}6$ and
$\lVert w^i\rVert_2^2=\frac{2(n-5)^2+2(n-1)+8}{36}$. $H(1,2)$ has the same weights, up to sign, on the
complementary coalitions. For $H(2,2)$ they are $\pm\frac{7-n}{12}$ on $\{i\},\emptyset,N,N\sm i$ and
$\pm\frac1{12}$ on the $4(n-1)$ coalitions $\{i,j\},\{j\},N\sm j,N\sm\{i,j\}$; so
$\lVert w^i\rVert_1=\frac{4\abs{n-7}+4(n-1)}{12}$ and $\lVert w^i\rVert_2^2=\frac{4(n-7)^2+4(n-1)}{144}$.
\end{proof}

\subsection{Proof of Proposition~\texorpdfstring{\ref{prop:regression}}{5} (A Regression on the End Layers)}\label{appx:endlayer-regression}\label{app:reg}

This section proves Proposition~\ref{prop:regression}. Online Appendix~1 continues it with the
exact condition on the weights for every order of the fit, weights in place of the two
constraints and the variants that fail. The proposition calls
the order of a fit~$d$; in this section it is $k$, and $t$ is $a+b$, as in the rest of this
appendix.

Throughout, $a,b\ge1$, $t=a+b$, $n>t$, $D=D(a,b)$ and $D^\circ=D\sm\{\emptyset,N\}$. The rule
$H(a,b)$ reads a game only on $D$, so we apply it to vectors $y\in\RR^D$:
$\hat\phi_i(y)=\sum_{S\in D}w^i_S\,y_S$ with the weights of Theorem~\ref{app:beyond}(vii), and
$\hat\phi(v)$ stands for $\hat\phi(v|_D)$. The efficiency gap and the rule after the shift are
\[
  \operatorname{gap}(y)=\sum_{i\in N}\hat\phi_i(y)-(y_N-y_\emptyset),\qquad
  \tilde\phi(y)=\hat\phi(y)-\frac{\operatorname{gap}(y)}{n}\,\mathbf 1,\qquad \mathbf 1=(1,\dots,1);
\]
for $y=v|_D$ these are the gap of Theorem~\ref{app:beyond}(v) and the values after the shift
(Equation~\ref{app:eq-shift}). For $0\le k\le n$ let
\[
  R_k=\{v|_D:\ v\in\cV_k\}\subseteq\RR^D,\qquad E=\{u\in\RR^D:\ u_\emptyset=u_N=0\},\qquad R_k^0=R_k\cap E .
\]
Since $\hat\phi$ is exact on $\cV_t$ (Theorem~\ref{app:hermite}(i)) and Shapley values add up to
$v(N)-v(\emptyset)$ (Lemma~\ref{app:owen}),
\begin{equation}\label{app:reg-gapzero}
  \operatorname{gap}(u)=0\qquad\text{for every }u\in R_t .
\end{equation}
The regression weights are numbers $\eta_S>0$, $S\in D^\circ$, and
$\langle u,u'\rangle_\eta=\sum_{S\in D^\circ}\eta_S\,u_S\,u'_S$ is an inner product on $E$. Let
$1\le k\le t$. A \emph{fit of order $k$} of a game $v$ is a minimiser of
\begin{equation}\label{app:reg-ls}
  L_v(g)=\sum_{S\in D^\circ}\eta_S\,\bigl(v(S)-g(S)\bigr)^2\qquad\text{over all }g\in\cV_k\text{ with }
  g(\emptyset)=v(\emptyset),\ g(N)=v(N),
\end{equation}
and the \emph{regression of order $k$} returns the Shapley values $\phi(g)$ of a fit. In
Proposition~\ref{prop:regression} the weights depend on the size only, $\eta_S=\omega_{\abs S}$;
the sizes that occur in $D^\circ$ are $J=\{1,\dots,a\}\cup\{n-b,\dots,n-1\}$, $a+b$ distinct
integers. The first lemma holds for all positive weights.

\begin{lemma}[The regression is the rule applied to the fitted values]\label{app:reg-proj}
Let $1\le k\le t$ and $y=v|_D$.
\begin{enumerate}
\item[(i)] Fits exist, and all fits of $v$ have the same restriction to $D$, a vector $\Pi_ky$ that
depends linearly on $y$. It is the only $u\in\RR^D$ with
\begin{equation}\label{app:reg-char}
  u\in R_k,\qquad y-u\in E,\qquad \langle y-u,\,q\rangle_\eta=0\ \text{ for all }q\in R_k^0 .
\end{equation}
\item[(ii)] Every fit $g$ has $\phi(g)=\hat\phi(\Pi_ky)$. So the regression returns one vector,
$\psi_k(v)=\hat\phi(\Pi_ky)$, whichever fit is taken when the coefficients of the fitted game are
not unique.
\item[(iii)] The residual $r=y-\Pi_ky$ lies in $E$ and satisfies
$\sum_i\hat\phi_i(r)=\operatorname{gap}(r)=\operatorname{gap}(y)$.
\end{enumerate}
\end{lemma}
\begin{proof}
(i) The game $v(\emptyset)+(v(N)-v(\emptyset))\,x_1$ lies in $\cV_1\subseteq\cV_k$ and meets both
constraints. So the set $F$ of the restrictions $g|_D$ of the admissible games is a non-empty affine
subspace of $\RR^D$, a translate of $R_k^0$, and $y-u\in E$ for every $u\in F$. The criterion
$L_v(g)$ depends on $g$ through $g|_D$ only, and equals $\langle y-g|_D,\,y-g|_D\rangle_\eta$, the
squared distance from $y$ in a norm of $E$. A squared Euclidean distance has exactly one minimiser
on a non-empty affine subspace, and the minimiser is characterised by the orthogonality of the
residual to the direction space $R_k^0$; this is \eqref{app:reg-char}. The conditions
\eqref{app:reg-char} are linear in $(y,u)$ and have exactly one solution $u$ for each $y$, so
$u=\Pi_ky$ is linear in $y$. (ii) A fit lies in $\cV_k\subseteq\cV_t$, where $H(a,b)$ is exact
(Theorem~\ref{app:hermite}(i)): $\phi(g)=\hat\phi(g|_D)=\hat\phi(\Pi_ky)$. (iii) $r\in E$ by
\eqref{app:reg-char}; $\operatorname{gap}(\Pi_ky)=0$ by \eqref{app:reg-gapzero}, so
$\operatorname{gap}(r)=\operatorname{gap}(y)$; and
$\sum_i\hat\phi_i(r)=\operatorname{gap}(r)+r_N-r_\emptyset=\operatorname{gap}(r)$.
\end{proof}

\begin{lemma}[The rule against a contrast]\label{app:reg-contrast}
For $z\in\RR^n$ write $z(S)=\sum_{i\in S}z_i$. If $z(N)=0$, then
\[
  \sum_{i\in N}z_i\,w^i_S=c_{\abs S}\,z(S)\quad(S\in D^\circ),\qquad
  \sum_{i\in N}z_i\,w^i_\emptyset=\sum_{i\in N}z_i\,w^i_N=0,
\]
where, with $\lambda_s(a,b)$ as in Definition~\ref{app:H},
\begin{align*}
  c_r&=\sum_{s=r}^{a}(-1)^{s-r}\binom{n-r-1}{s-r}\lambda_s(a,b)&&(1\le r\le a),\\
  c_{n-r}&=\sum_{s=r}^{b}(-1)^{s-r}\binom{n-r-1}{s-r}\lambda_s(b,a)&&(1\le r\le b).
\end{align*}
In particular $c_{n-s}=c_s$ for all $s\in J$ whenever $a=b$; for $H(2,2)$,
$c_1=c_{n-1}=\frac{8-n}{12}$ and $c_2=c_{n-2}=\frac1{12}$.
\end{lemma}
\begin{proof}
By Theorem~\ref{app:beyond}(vii), for $\abs S=r\le a$ the weight $w^i_S$ takes one value $A_r$ for
$i\in S$ and one value $B_r$ for $i\notin S$. Hence
$\sum_iz_iw^i_S=A_rz(S)+B_r(z(N)-z(S))=(A_r-B_r)z(S)$, which is $0$ for $S=\emptyset$, and
\[
  A_r-B_r=\sum_{s=r}^{a}(-1)^{s-r}\Bigl[\binom{n-r}{s-r}-\binom{n-r-1}{s-r-1}\Bigr]\lambda_s(a,b)
        =\sum_{s=r}^{a}(-1)^{s-r}\binom{n-r-1}{s-r}\lambda_s(a,b)
\]
(the second binomial coefficient is $0$ for $s=r$). For $\abs S=n-r$, $r\le b$, the weight is $-A'_r$
for $i\notin S$ and $-B'_r$ for $i\in S$, with $A'_r,B'_r$ the same expressions for $(b,a)$; so
$\sum_iz_iw^i_S=-A'_r(z(N)-z(S))-B'_rz(S)=(A'_r-B'_r)z(S)$, which is $0$ for $S=N$. For $a=b$ the
two formulas coincide, and $\lambda_1(2,2)=\frac12$, $\lambda_2(2,2)=\frac1{12}$ give the values for
$H(2,2)$.
\end{proof}

\begin{lemma}[A sufficient condition on the weights]\label{app:reg-suff}
Let $1\le k\le t$ and $\eta_S=\omega_{\abs S}$ with $\omega_s>0$ for $s\in J$. If there is a
polynomial $f$ of degree at most $k-1$ with $f(s)=c_s/\omega_s$ for all $s\in J$, then
$\psi_k(v)=\tilde\phi(v)$ for every game $v$: every fit of order $k$ has the Shapley values that
$H(a,b)$ returns after the shift.
\end{lemma}
\begin{proof}
Let $y=v|_D$ and $r=y-\Pi_ky$, and let $z\in\RR^n$ with $z(N)=0$. The game
\[
  g_z(S)=z(S)\,f(\abs S)=\Bigl(\sum_iz_ix_i(S)\Bigr)\,f\Bigl(\sum_ix_i(S)\Bigr)
\]
is a polynomial of degree at most $k$ in $x(S)$, so $g_z\in\cV_k$ (Lemma~\ref{app:poly}). Moreover
$g_z(\emptyset)=0$ and $g_z(N)=z(N)f(n)=0$, so $q_z=g_z|_D$ lies in $R_k^0$, and
$q_z(S)=c_{\abs S}\,z(S)/\omega_{\abs S}$ for $S\in D^\circ$. By Lemma~\ref{app:reg-contrast},
$r_\emptyset=r_N=0$ and \eqref{app:reg-char},
\[
  \sum_iz_i\hat\phi_i(r)=\sum_{S\in D}\Bigl(\sum_iz_iw^i_S\Bigr)r_S
  =\sum_{S\in D^\circ}\omega_{\abs S}\,q_z(S)\,r_S=\langle q_z,r\rangle_\eta=0 .
\]
So $\hat\phi(r)$ is orthogonal to every vector of sum zero, that is,
$\hat\phi(r)=\kappa\mathbf 1$ for a number $\kappa$, and $n\kappa=\sum_i\hat\phi_i(r)=\operatorname{gap}(y)$
by Lemma~\ref{app:reg-proj}(iii). By Lemma~\ref{app:reg-proj}(ii) and the linearity of $\hat\phi$,
$\psi_k(v)=\hat\phi(y)-\hat\phi(r)=\hat\phi(y)-\frac{\operatorname{gap}(y)}n\mathbf 1=\tilde\phi(v)$.
\end{proof}

\begin{proof}{\bf of Proposition~\ref{prop:regression}.}
A fit in the sense of the proposition is a fit \eqref{app:reg-ls} with the weights
$\eta_S=\omega_{\abs S}$, and the values of $H(a,b)$ after the shift are $\tilde\phi(v)$.
\emph{Order $a+b$.} The set $J$ has $a+b=k$ elements, and a polynomial of degree at most $k-1$
takes any prescribed values at $k$ points; Lemma~\ref{app:reg-suff} applies.
\emph{Order $2a-1$ for $a=b$ and $\omega_s=\omega_{n-s}$.} By Lemma~\ref{app:reg-contrast} the numbers
$d_s=c_s/\omega_s$ satisfy $d_{n-s}=d_s$, and $s\mapsto n-s$ maps $J$ onto itself. Let $f_0$ be the
polynomial of degree at most $2a-1$ with $f_0(s)=d_s$ on the $2a$ points of $J$. Then
$x\mapsto f_0(n-x)$ has the same degree and the same values on $J$, so it equals $f_0$. A polynomial
that is invariant under $x\mapsto n-x$ has only even powers of $x-\frac n2$; so the degree of $f_0$
is at most $2a-2=k-1$, and Lemma~\ref{app:reg-suff} applies.
\emph{The two estimators.} The Shapley kernel is $\omega_s=(n-1)/\bigl(\binom nss(n-s)\bigr)$, and
$\omega_s=\omega_{n-s}$. KernelSHAP \citep{lundberg2017} fits the games
$g(S)=\beta_0+\sum_{i\in S}\beta_i$, which are the games of $\cV_1$, with $g(\emptyset)=v(\emptyset)$
and $g(N)=v(N)$, and returns $\beta_i=\phi_i(g)$: on the coalitions of $H(1,1)$ it is the
regression of order one on $D(1,1)$, the case $a=b=1$, $k=2a-1$. kADD-SHAP of order $k$
\citep{pelegrina2023} fits the games $g=\sum_{\abs K\le k}\theta_K\,b_K$ and returns the
coefficients $\theta_{\{i\}}$, where $b_K(S)=\beta^{\abs K}_{\abs{S\cap K}}$,
$\beta^m_j=\sum_{l=0}^{j}\binom jl B_{m-l}$ and $B_0=1$, $B_1=-\frac12$, $B_2=\frac16,\dots$ are the
Bernoulli numbers. These are the games of the representation of a game by its Shapley interaction
indices \citep{grabisch1997}: every game $g$ equals $\sum_{K\subseteq N}I_g(K)\,b_K$ with
$I_g(K)=\sum_{T\supseteq K}m_g(T)/(\abs T-\abs K+1)$. Since this holds for every game, the $2^n$ games
$b_K$ span all games and are linearly independent. Each $b_K$ depends on $S$ only through $S\cap K$,
so its order is at most $\abs K$; and for $g\in\cV_k$ every $I_g(K)$ with $\abs K>k$ is zero. So the
games that kADD-SHAP fits are exactly those of $\cV_k$, each with the unique coefficients
$\theta_K=I_g(K)$, and the coefficient it returns is
$I_g(\{i\})=\sum_{T\ni i}m_g(T)/\abs T=\phi_i(g)$ (Lemma~\ref{app:owen}). With the two values matched exactly kADD-SHAP is therefore the
regression of order $k$; on $D(2,2)$ the order three is the case $a=b=2$, $k=2a-1$, and the order
four the case $k=a+b$.
\end{proof}

Without the shift the identity fails wherever the gap is not zero, since the regression's values
add up to $v(N)-v(\emptyset)$. The condition of Lemma~\ref{app:reg-suff} is also necessary, and for
$H(2,1)$ with the Shapley kernel it holds at order two only if $n=4$ (Online Appendix~1).

%% file: appendix/D_hybrid.tex
\section{Proof of Theorem~\texorpdfstring{\ref{thm:oa}}{6}}\label{appx:hybrid}\label{app:sec-oa}

This appendix proves Theorem~\ref{thm:oa} (statement on page~\pageref{thm:oa}). Section~\ref{appx:hybrid-walsh}
introduces the Walsh basis. In it an orthogonal array is described by its character sums
(Lemma~\ref{app:char}), and the midpoint read from an array has an explicit alias formula
(Lemma~\ref{app:banzhaf}); Remark~\ref{app:rem-arrays-used} names the arrays that our
implementation uses. The main text writes $\hat g_i(\tfrac12)$ for the array's estimate
$\hBz_i(A)$ and $g_i(\tfrac12)$ for the midpoint $\Bz_i(v)$. Parts~(a) to~(d) of Theorem~\ref{thm:oa} are
parts~(a) to~(d) of Proposition~\ref{app:oa}, which also gives the constants $e_{\mathrm S}(k)$ and
$e_{\mathrm{AS}}(k)$. Remark~\ref{app:rem-constants} compares these constants, and
Remark~\ref{app:rem-shared} shows that a shared array needs strength~5. Part~(e) is proved in
Section~\ref{appx:hybrid-null}.
The rules of Proposition~\ref{app:oa} are the raw values of the main text, before the shift;
part~(f), the lemma on the shift and the noise factors of Section~\ref{sec:hyb-shift} are proved in
Section~\ref{appx:hybrid-shift}.

\subsection{The Walsh Basis}\label{appx:hybrid-walsh}
Let $\chi_j(S)=2x_j(S)-1\in\{-1,+1\}$ and $\chi_T=\prod_{j\in T}\chi_j$ ($\chi_\emptyset\equiv1$). The
$\chi_T$ are orthonormal for the inner product $\langle f,g\rangle=2^{-n}\sum_Sf(S)g(S)$, so every
game has a unique expansion
\begin{equation}\label{app:eq-walsh}
  v=\sum_{T\subseteq N}\beta_T\,\chi_T,\qquad \beta_T=\beta_T(v)=2^{-n}\sum_{S\subseteq N}\chi_T(S)v(S).
\end{equation}
This is the factorial-effect decomposition used by \citet{zhou2026}; $\beta_{\{i\}}$ is the
main effect of factor $i$ and $\beta_T$, $\abs T\ge2$, a $\abs T$-factor interaction. Note that
$\chi_i\chi_T=\chi_{T\sd\{i\}}$, where $\sd$ is the symmetric difference.

\begin{lemma}[Walsh representation]\label{app:walsh}
For every game $v$ and player $i$:
\begin{enumerate}
\item[(i)] $v\in\cV_t$ if and only if $\beta_T(v)=0$ for all $\abs T>t$;
\item[(ii)] $\Delta_iv(S)=2\sum_{T\ni i}\beta_T\,\chi_{T\sm i}(S)$ for $S\subseteq N\sm i$, and
$g_i(p)=2\sum_{T\ni i}\beta_T(2p-1)^{\abs T-1}$;
\item[(iii)] $g_i(\tfrac12)=2\beta_{\{i\}}$, and
$\phi_i(v)=\sum_{T\ni i}\dfrac{1-(-1)^{\abs T}}{\abs T}\,\beta_T$.
\end{enumerate}
\end{lemma}
\begin{proof}
(i) Since $x_j=(1+\chi_j)/2$ and $\chi_j=2x_j-1$, each $x^T$ is a combination of $\chi_U$, $U\subseteq T$,
and each $\chi_T$ a combination of $x^U$, $U\subseteq T$. Hence
$\operatorname{span}\{\chi_T:\abs T\le t\}=\operatorname{span}\{x^T:\abs T\le t\}=\cV_t$, and the claim
follows from the uniqueness of the expansion \eqref{app:eq-walsh}. (ii) For $S\subseteq N\sm i$ and
$T\ni i$ we have $\chi_T(S\cup i)=\chi_{T\sm i}(S)$ and $\chi_T(S)=-\chi_{T\sm i}(S)$, while for
$T\not\ni i$ the two values agree; this gives the first formula. Under $S_p$ the $\chi_j$,
$j\ne i$, are independent with mean $2p-1$, which gives the second. (iii) Put $p=\frac12$ in (ii), and
integrate: $\int_0^12(2p-1)^{k-1}\dd p=[(2p-1)^k/k]_0^1=(1-(-1)^k)/k$.
\end{proof}

Part (iii) is the factorial-effect representation of the Shapley value, Theorem~1 of \citet{zhou2026}
(only odd-order effects containing $i$ contribute); part (i) is Theorem~5 of \citet{zhou2026}, which
states that the dividends vanish from some size on if and only if the factorial effects do. The
number $\Bz_i(v)=g_i(\tfrac12)=2^{-(n-1)}\sum_{S\subseteq N\sm i}\Delta_iv(S)$ is the \emph{Banzhaf value}~\citep{banzhaf1965}
of player $i$; that it is the value of the profile at $p=\frac12$ is due to \citet{owen1975}, who
showed that the Banzhaf value is the gradient of the multilinear extension at the centre point
$(\frac12,\dots,\frac12)$.

\subsection{Orthogonal Arrays and the Midpoint}

The end layers give derivative information at $p=0$ and $p=1$. An interior node of the profile,
$g_i(\frac12)=\Bz_i(v)$, can be read for all players simultaneously from an orthogonal array.

A (binary) \emph{array} $A$ with $N_A$ rows and columns indexed by a finite set $C$ is a list of
$N_A$ subsets of $C$ (a row is identified with the set of columns in which it has the entry $1$).
It is an \emph{orthogonal array of strength $s$}, $s\le\abs C$, if for every set $U$ of $s$ columns
each of the $2^s$ possible patterns occurs in exactly $N_A/2^s$ rows. For $U\subseteq C$ let
\[
  c_A(U)=\frac1{N_A}\sum_{S\in A}\chi_U(S),\qquad c_A(\emptyset)=1 .
\]

\begin{lemma}\label{app:char}
An array $A$ has strength $s$ if and only if $c_A(U)=0$ for every $U\subseteq C$ with
$1\le\abs U\le s$.
\end{lemma}
\begin{proof}
Let $U'$ be a set of $s$ columns and $\pi\in\{-1,+1\}^{U'}$ a pattern; write
$\pi_U=\prod_{j\in U}\pi_j$. The indicator that a row $S$ shows the pattern $\pi$ on $U'$ is
\[
  \prod_{j\in U'}\frac{1+\pi_j\chi_j(S)}2=2^{-s}\sum_{U\subseteq U'}\pi_U\,\chi_U(S).
\]
Summing over the rows, the number of rows showing $\pi$ is
\[
  2^{-s}N_A\Bigl(1+\sum_{\emptyset\ne U\subseteq U'}\pi_U\,c_A(U)\Bigr).
\]
If all $c_A(U)$ with $1\le\abs U\le s$ vanish this is $N_A/2^s$. Conversely, if $A$ has strength $s$ and
$1\le\abs U\le s$, choose $U'\supseteq U$ with $\abs{U'}=s$; all patterns on $U'$ being equally
frequent, $N_A\,c_A(U)=\frac{N_A}{2^s}\sum_{\pi}\pi_U=0$.
\end{proof}

\begin{lemma}[Banzhaf value from an array]\label{app:banzhaf}
Let $v$ be a game with Walsh coefficients $\beta_T$.
\begin{enumerate}
\item[(i)] \emph{Shared array.} For an array $A$ with columns $N$ and $i\in N$ define
\[
  \hBz_i(A)=\frac2{N_A}\sum_{S\in A}\chi_i(S)\,v(S).
\]
Then
\begin{equation}\label{app:eq-alias}
  \hBz_i(A)=2\sum_{T\subseteq N}\beta_T\,c_A(T\sd\{i\})
          =\Bz_i(v)+2\sum_{T\ne\{i\}}\beta_T\,c_A(T\sd\{i\}).
\end{equation}
If $A$ has strength $s$ and $v\in\cV_{s-1}$, then $\hBz_i(A)=\Bz_i(v)$ for every player $i$.
\item[(ii)] \emph{Per-player background array.} For an array $B$ with columns $N\sm i$ define
$\bar g_i(B)=\frac1{N_B}\sum_{S\in B}\Delta_iv(S)$. Then
\begin{equation}\label{app:eq-alias2}
  \bar g_i(B)=2\sum_{T\ni i}\beta_T\,c_B(T\sm i)=\Bz_i(v)+2\sum_{T\ni i,\ T\ne\{i\}}\beta_T\,c_B(T\sm i).
\end{equation}
If $c_B(U)=0$ for $1\le\abs U\le s'$ (in particular if $B$ has strength $s'$) and $v\in\cV_{s'+1}$, then
$\bar g_i(B)=\Bz_i(v)$.
\end{enumerate}
\end{lemma}
\begin{proof}
(i) Insert \eqref{app:eq-walsh} and use $\chi_i\chi_T=\chi_{T\sd\{i\}}$ to get
$\hBz_i(A)=2\sum_T\beta_T\,c_A(T\sd\{i\})$. The term $T=\{i\}$ is
$2\beta_{\{i\}}=\Bz_i(v)$ by Lemma~\ref{app:walsh}(iii). If $v\in\cV_{s-1}$ then $\beta_T=0$ for
$\abs T\ge s$ (Lemma~\ref{app:walsh}(i)), and for $\abs T\le s-1$, $T\ne\{i\}$, the set $T\sd\{i\}$ is
non-empty of size at most $s$, so $c_A(T\sd\{i\})=0$ by Lemma~\ref{app:char}. (ii) Average
Lemma~\ref{app:walsh}(ii) over the rows of $B$. If $v\in\cV_{s'+1}$, only $T\ni i$ with
$\abs{T\sm i}\le s'$ occur, and $c_B(T\sm i)=0$ unless $T=\{i\}$.
\end{proof}

Formula \eqref{app:eq-alias} is the aliasing pattern of the main effect of factor $i$: with a shared
array of strength $s$, the estimate $\hBz_i$ is contaminated only by effects $\beta_T$ with
$\abs{T\sd\{i\}}>s$, that is, by interactions of order at least $s+2$ containing $i$ and of order at
least $s$ not containing $i$. With a per-player background array \eqref{app:eq-alias2} only
interactions containing $i$ occur, so null players receive exactly $0$.

Lemmas~\ref{app:char} and~\ref{app:banzhaf} are classical and are proved here only to fix the
notation. Lemma~\ref{app:char} is the description of orthogonal arrays by character sums
(\citealp{delsarte1973}; see \citealp{hss1999}). The estimate $\hBz_i(A)$ is the usual contrast estimate of
the main effect of factor $i$ in a two-level design and \eqref{app:eq-alias} is its alias
structure \citep{hss1999,mee2009}; when column $i$ is balanced it is the difference between the mean of $v$
over the rows containing $i$ and the mean over the other rows, which for random rows is the form of
the maximum-sample-reuse estimator of the Banzhaf value of \citet{wangjia2023}.

\begin{remark}[The arrays in use]\label{app:rem-arrays-used}
Our implementation uses binary codes of dual distance at least six, which are orthogonal arrays of
strength~5 \citep{delsarte1973,hss1999}. The \emph{linear arrays}, for $m\ge3$, have as rows the
$2^{2m+1}$ vectors $cG$ (modulo~$2$), $c\in\{0,1\}^{2m+1}$, where the column of $G$ indexed by
$x\in\mathrm{GF}(2^m)$ is $(1,x,x^3)$, written in a basis over $\mathrm{GF}(2)$; they have $2^m$
columns. The \emph{Kerdock arrays}, for $m=3$, $5$, $7$, are the binary images under the Gray map
of the quaternary Kerdock codes of \citet{hammons1994}, with $4^{m+1}$ rows and $2^{m+1}$ columns;
$m=3$ gives the $256\times16$ Nordstrom--Robinson array. One more array is the dual of the extended
quadratic-residue code $[18,9,6]$, with $512$ rows. For $10\le n\le512$ features the array is the
smallest of these with at least $n$ columns: $N_A=256$ up to $16$ features, $512$ up to $18$,
$2{,}048$ up to $32$ (linear), $4{,}096$ up to $64$ (Kerdock), $32{,}768$ up to $128$ (linear),
$65{,}536$ up to $256$ (Kerdock) and $524{,}288$ up to $512$ (linear); on the tabular models of
Section~\ref{sec:eval-equal}, $N_A=256$ at 12 to 16 features, $2{,}048$ at 30 and $32{,}768$ at 79
and 101. Any $n\ge5$ columns of an array of strength~5 form an array of strength~5. By default
feature~$j$ is given column~$j$; with a seed, as in the experiments (Online Appendix~2), the $n$
columns are drawn at random from all columns. Rows that agree on the chosen columns are evaluated
once. Online
Appendix~1 establishes the strength of the linear and the Nordstrom--Robinson arrays and gives the costs
of the rules and the smaller arrays known today.
\end{remark}

\subsection{Proof of Theorem~\texorpdfstring{\ref{thm:oa}}{6}(a)--(d) (The Simpson Rule, the Published Rule and ArraySHAP)}\label{appx:hybrid-rules}

\begin{proposition}[Interior nodes]\label{app:oa}
Let $A$ be an orthogonal array of strength $s$ with $N_A$ rows and columns $N$, and let
$\hBz_i=\hBz_i(A)$ be as in Lemma~\ref{app:banzhaf}(i).
\begin{enumerate}
\item[(a)] \emph{Simpson rule.} The rule
\[
  \hat\phi_i^{\mathrm S}=\tfrac16\bigl[g_i(0)+4\,\hBz_i+g_i(1)\bigr]
\]
is exact on $\cV_{\min(s-1,4)}$ for every player. With $s=5$ it is exact on $\cV_4$ and uses at most
$N_A+2n+2$ coalition values (the rows of $A$, the coalitions of sizes $0,1,n-1,n$).
\item[(b)] \emph{ArraySHAP.} The rule
\[
  \hat\phi_i^{\mathrm{AS}}=\tfrac7{30}\bigl[g_i(0)+g_i(1)\bigr]+\tfrac1{60}\bigl[g_i'(0)-g_i'(1)\bigr]+\tfrac8{15}\,\hBz_i
\]
is exact on $\cV_{\min(s-1,6)}$ for every player. With $s=5$ it is exact on $\cV_4$ and uses at most
$N_A+n^2+n+2$ coalition values (the rows of $A$ and the design $D(2,2)$).
\item[(c)] \emph{Off-class error.} For an arbitrary game,
\begin{align*}
  \hat\phi_i^{\mathrm S}-\phi_i&=\sum_{T\ni i,\ \abs T\ge5}m(T)\,e_{\mathrm S}(\abs T)+\tfrac23\bigl(\hBz_i-\Bz_i\bigr),\\
  \hat\phi_i^{\mathrm{AS}}-\phi_i&=\sum_{T\ni i,\ \abs T\ge7}m(T)\,e_{\mathrm{AS}}(\abs T)+\tfrac8{15}\bigl(\hBz_i-\Bz_i\bigr),
\end{align*}
with
\[
  e_{\mathrm S}(k)=\tfrac16+\tfrac43\,2^{-k}-\tfrac1k\ \ (k\ge2),\qquad
  e_{\mathrm{AS}}(k)=\tfrac7{30}-\tfrac{k-1}{60}+\tfrac{16}{15}\,2^{-k}-\tfrac1k\ \ (k\ge3),
\]
and where $\hBz_i-\Bz_i$ is given by \eqref{app:eq-alias}. Here $0<e_{\mathrm S}(k)<\frac16$ for all $k\ge5$,
$e_{\mathrm S}(5)=\frac1{120}$; and $e_{\mathrm{AS}}(7)=-\frac1{840}$, $e_{\mathrm{AS}}(k)\sim-k/60$ as
$k\to\infty$.
\item[(d)] \emph{The FFD-RD rule of Zhou et al.\ is a Simpson rule.} Let $n\ge4$,
$h=\min\{h:2^h+1\ge n\}$, $q=2^h$, and let $H_h=\bigl((-1)^{\rho\cdot\kappa}\bigr)_{\rho,\kappa\in\{0,1\}^h}$ be the
Sylvester Hadamard matrix of order $q$, with rows and columns ordered so that the first row is
$\rho=0$. For a player $i$ let the non-focal players $j\in N\sm i$ be assigned distinct columns
$\kappa(j)$ of $H_h$, and for each row $\rho$ let
\[
  B_\rho^+=\{j\in N\sm i:\ H_h[\rho,\kappa(j)]=+1\},\qquad B_\rho^-=(N\sm i)\sm B_\rho^+ .
\]
The estimate of Algorithm~1 (general $n$) and Theorem~3 ($n=2^h+1$) of \citet{zhou2026} is
\begin{equation}\label{app:eq-ffd}
\begin{gathered}
  \hat\phi_i^{\mathrm{FFD}}=\sum_{\rho}l_h[\rho]\,\bigl\{\Delta_iv(B_\rho^+)+\Delta_iv(B_\rho^-)\bigr\},\\
  l_h[0]=\frac{2^{h-1}+1}{3\cdot2^h},\qquad l_h[\rho]=\frac1{3\cdot2^h}\ \ (\rho\ne0).
\end{gathered}
\end{equation}
Let $B$ be the array with the $2q$ rows $B_\rho^+,B_\rho^-$, $\rho\in\{0,1\}^h$, and columns $N\sm i$. Then, for
\emph{every} game $v$,
\[
  \hat\phi_i^{\mathrm{FFD}}=\tfrac16\bigl[g_i(0)+4\,\bar g_i(B)+g_i(1)\bigr],
\]
where $\bar g_i(B)$ is the average marginal contribution of the focal player over the $2^{h+1}$
backgrounds (Lemma~\ref{app:banzhaf}(ii)). Moreover $c_B(U)=0$ for $\abs U\in\{1,2,3\}$, i.e.\ $B$ is an orthogonal array of strength $3$, so $\bar g_i(B)=\Bz_i(v)$ and $\hat\phi_i^{\mathrm{FFD}}=\phi_i(v)$ for
$v\in\cV_4$.
\end{enumerate}
\end{proposition}
\begin{proof}
\emph{Quadrature weights.} For a function $f$ put
$Q_{\mathrm S}[f]=\frac16[f(0)+4f(\frac12)+f(1)]$ and
$Q_{\mathrm{AS}}[f]=\frac7{30}[f(0)+f(1)]+\frac1{60}[f'(0)-f'(1)]+\frac8{15}f(\frac12)$. For $f=p^d$,
$d\ge0$,
\begin{align*}
  Q_{\mathrm S}[p^d]&=\tfrac16\bigl(\iv{d=0}+1\bigr)+\tfrac23\,2^{-d},\\
  Q_{\mathrm{AS}}[p^d]&=\tfrac7{30}\bigl(\iv{d=0}+1\bigr)+\tfrac1{60}\bigl(\iv{d=1}-d\bigr)+\tfrac8{15}\,2^{-d}.
\end{align*}
Hence $Q_{\mathrm S}[p^d]=1,\frac12,\frac13,\frac14$ for $d=0,1,2,3$, and $Q_{\mathrm{AS}}[p^d]$ equals
\[
  \tfrac{7+8}{15},\quad \tfrac{7+8}{30},\quad \tfrac{14-2+8}{60},\quad \tfrac{14-3+4}{60},\quad \tfrac{14-4+2}{60},\quad \tfrac{14-5+1}{60}
\]
for $d=0,\dots,5$, that is, $1,\frac12,\frac13,\frac14,\frac15,\frac16$. So $Q_{\mathrm S}[f]=\int_0^1f$ for
polynomials of degree at most $3$ and $Q_{\mathrm{AS}}[f]=\int_0^1f$ for polynomials of degree at
most $5$.

(a), (b). Let $v\in\cV_{\min(s-1,4)}$. Then $\hBz_i=g_i(\frac12)$ by Lemma~\ref{app:banzhaf}(i), and
$g_i$ has degree at most $3$, so $\hat\phi_i^{\mathrm S}=Q_{\mathrm S}[g_i]=\int_0^1g_i=\phi_i$. Likewise
for $v\in\cV_{\min(s-1,6)}$, $\hBz_i=g_i(\frac12)$, $\deg g_i\le5$ and
$\hat\phi_i^{\mathrm{AS}}=Q_{\mathrm{AS}}[g_i]=\phi_i$. The numbers $g_i(0),g_i(1)$ need the coalitions of
sizes $0,1,n-1,n$, and $g_i'(0),g_i'(1)$ in addition those of sizes $2,n-2$
(Lemma~\ref{app:deriv}); $\abs{D(2,2)}=n^2+n+2$.

(c) For any game,
$\hat\phi_i^{\mathrm S}-\phi_i=\bigl(Q_{\mathrm S}[g_i]-\int_0^1g_i\bigr)+\frac23(\hBz_i-g_i(\frac12))$, and
$Q_{\mathrm S}[g_i]-\int_0^1g_i=\sum_{T\ni i}m(T)\bigl(Q_{\mathrm S}[p^{\abs T-1}]-\frac1{\abs T}\bigr)$. For
$k\ge2$ the displayed value of $Q_{\mathrm S}[p^{k-1}]$ gives
$e_{\mathrm S}(k)=\frac16+\frac43\,2^{-k}-\frac1k$, which vanishes for $k\le4$ by exactness. For $k\ge6$,
$\frac16-\frac1k\ge0$ and so $e_{\mathrm S}(k)>0$; $e_{\mathrm S}(5)=\frac16+\frac1{24}-\frac15=\frac1{120}$;
and $e_{\mathrm S}(k)<\frac16$ because $4k<3\cdot2^k$ for all $k\ge1$. ArraySHAP is treated in the
same way: for $k\ge3$, $Q_{\mathrm{AS}}[p^{k-1}]=\frac7{30}-\frac{k-1}{60}+\frac{16}{15}2^{-k}$, the constant
vanishes for $k\le6$ by exactness, and
$e_{\mathrm{AS}}(7)=\frac7{30}-\frac1{10}+\frac1{120}-\frac17=-\frac1{840}$.

(d) \emph{The form \eqref{app:eq-ffd}.} In \citet{zhou2026} the design for the focal player is
$R_1=\bigl(\begin{smallmatrix}1\\-1\end{smallmatrix}\bigr)\otimes
\bigl(\begin{smallmatrix}\mathbf 1&H_h\\ \mathbf 1&-H_h\end{smallmatrix}\bigr)$, whose first column
belongs to the focal player, and the weights are $l=(1,1,-1,-1)^\top\otimes l_h$ with
$l_h=(2^{h-1}+1,1,\dots,1)^\top/(3\cdot2^h)$. The $4q$ rows of $R_1$ form four blocks of $q$ rows
indexed by $\rho$, namely
\[
  (+1,\ H_h[\rho,\cdot]),\qquad(+1,\ -H_h[\rho,\cdot]),\qquad(-1,\ -H_h[\rho,\cdot]),\qquad(-1,\ H_h[\rho,\cdot]),
\]
which are the coalitions $B_\rho^+\cup i$, $B_\rho^-\cup i$, $B_\rho^-$, $B_\rho^+$, with weights
$l_h[\rho]$, $l_h[\rho]$, $-l_h[\rho]$, $-l_h[\rho]$. This gives \eqref{app:eq-ffd}. Permuting the non-focal
columns, deleting $2^h+1-n$ of them and moving the focal column to position $i$
(Algorithm~1 of \citet{zhou2026}) only changes the assignment $j\mapsto\kappa(j)$.

\emph{Simpson form.} The row $\rho=0$ of $H_h$ consists of $+1$'s, so $B_0^+=N\sm i$, $B_0^-=\emptyset$,
and $\Delta_iv(B_0^+)+\Delta_iv(B_0^-)=g_i(1)+g_i(0)$. Since $l_h[\rho]=\frac1{3\cdot2^h}$ for $\rho\ne0$ and
$l_h[0]=\frac1{3\cdot2^h}+\frac16$,
\begin{align*}
  \hat\phi_i^{\mathrm{FFD}}&=\frac16\bigl[g_i(0)+g_i(1)\bigr]+\frac1{3\cdot2^h}\sum_\rho\bigl\{\Delta_iv(B_\rho^+)+\Delta_iv(B_\rho^-)\bigr\}\\
   &=\frac16\bigl[g_i(0)+g_i(1)\bigr]+\frac46\cdot\frac1{2^{h+1}}\sum_{S\in B}\Delta_iv(S),
\end{align*}
which is the claim.

\emph{Strength.} Let $U\subseteq N\sm i$, $U\ne\emptyset$, and $\sigma=\sum_{j\in U}\kappa(j)\in\{0,1\}^h$
(sum modulo 2). For the row $B_\rho^+$ we have $\chi_U(B_\rho^+)=\prod_{j\in U}(-1)^{\rho\cdot\kappa(j)}=(-1)^{\rho\cdot\sigma}$
and $\chi_U(B_\rho^-)=(-1)^{\abs U}\chi_U(B_\rho^+)$. Hence
$2q\,c_B(U)=\bigl(1+(-1)^{\abs U}\bigr)\sum_\rho(-1)^{\rho\cdot\sigma}$. This vanishes if $\abs U$ is odd; if
$\abs U=2$ then $\sigma\ne0$ because the columns $\kappa(j)$ are distinct, and
$\sum_\rho(-1)^{\rho\cdot\sigma}=0$. So $c_B(U)=0$ for $1\le\abs U\le3$; since $\abs{N\sm i}\ge3$ and $2q\ge8$ this
is strength $3$ by Lemma~\ref{app:char}. By Lemma~\ref{app:banzhaf}(ii) with $s'=3$,
$\bar g_i(B)=\Bz_i(v)=g_i(\frac12)$ for $v\in\cV_4$, and then
$\hat\phi_i^{\mathrm{FFD}}=Q_{\mathrm S}[g_i]=\phi_i$ as in (a).
\end{proof}

\begin{remark}[Relation to Zhou et al.]\label{app:rem-zhou}
Zhou et al.\ call their method RD (recursive design); FFD-RD is our label. The order-4 exactness of
FFD-RD is Theorems~3--5 and Corollary~1 of \citet{zhou2026} (their truncation assumption $\beta_T=0$ for
$\abs T\ge5$ is $v\in\cV_4$ by their Theorem~5, our Lemma~\ref{app:walsh}(i); their Theorem~3 and
Corollary~1 are stated for $n=2^h+1$, general $n$ being handled by adding null players). That
$[H_h;-H_h]$ is a fold-over design of even resolution~IV, which is the content of the paragraph
``Strength'' in the proof of (d), is stated in the supplement of \citet{zhou2026} (proof of their
Lemma~2, with a reference to Section~7.2.2 of \citealp{mee2009}). What part (d) adds is the identity with Simpson's rule
on the Owen integral, valid for every game: the midpoint is a Banzhaf value estimated from a
per-player fold-over array of strength $3$ which contains the two end-point backgrounds $\emptyset$
and $N\sm i$ themselves.
By \eqref{app:eq-alias2} its midpoint is aliased exactly with the odd-order interactions containing $i$
of order at least $5$ for which $c_B(T\sm i)\ne0$, in agreement with item~1 of Theorem~2 of \citet{zhou2026}.

\emph{Number of coalitions.} The number of distinct coalitions used by FFD-RD is at most $4n^2-4$,
and at most $2n^2-2$ for $n=2^h+1$ (Theorem~4 of \citet{zhou2026}). The count $2n^2-18$ reported
in \citet{zhou2026} for $n=2^h+1$, $h\le8$, refers to the design without the random permutation of the
non-focal columns (step~4 of their Algorithm~1); our implementation reproduces it for $h=2,3,4$.
With the random permutation the count depends on the permutation and is larger in general: $142$
to $150$ at $n=9$ and $574$ or $576$ at $n=17$ in our runs, within the bound $2n^2-2$ (these counts
are computer results, Online Appendix~1). The identity
and the exactness in (d) do not depend on the permutation. Zhou et al.\ assume $v(\emptyset)=0$;
part (d) does not.

\emph{What is new.} Quadrature of the Owen integral as a computational device is not new: it
underlies multilinear (Owen) sampling \citep{okhrati2021} and quadrature-based computation for
product games \citep{quadrashap2026}. What Proposition~\ref{app:oa} adds is: the reading of the rule of \citet{zhou2026}
as the Simpson member of a family whose nodes are supplied by end layers and orthogonal arrays;
the version (a) with one shared array of strength $5$, which is a variant of their rule; and
ArraySHAP (b), which adds the end-layer derivatives.
\end{remark}

\begin{remark}[Comparison of the constants]\label{app:rem-constants}
With an exact midpoint, Simpson's constants are bounded ($0<e_{\mathrm S}(k)<\frac16$), those of
$H(2,2)$ grow like $-k/12$ (Theorem~\ref{app:beyond}), and those of ArraySHAP vanish up to
$k=6$, are negative for $k\ge7$ and grow like $-k/60$. (For $k\ge7$,
$e_{\mathrm{AS}}(k+1)-e_{\mathrm{AS}}(k)=-\frac1{60}-\frac8{15}2^{-k}+\frac1{k(k+1)}<0$ and
$e_{\mathrm{AS}}(7)<0$.) For $k\ge7$ the closed forms give
\begin{align*}
  \delta(k)&:=\abs{e_{\mathrm{AS}}(k)}-e_{\mathrm S}(k)=\frac{k-1}{60}-\frac25+\frac2k-\frac{12}5\,2^{-k},\\
  \delta(k+1)-\delta(k)&=\frac1{60}-\frac2{k(k+1)}+\frac65\,2^{-k}.
\end{align*}
The increment is positive for $k\ge11$; $\delta(k)<0$ for $k=7,8,9,10$ and for $k=18$, and
$\delta(19)>0$. Hence ArraySHAP's constant is smaller in modulus than Simpson's exactly for
$5\le k\le18$ (both vanish for $k\le4$, and $e_{\mathrm{AS}}(5)=e_{\mathrm{AS}}(6)=0<e_{\mathrm S}$), and
larger for every $k\ge19$: ArraySHAP is not uniformly better than Simpson's rule on
high-order games.
\end{remark}

\begin{remark}[Shared arrays: necessity of strength $5$, and what is lost off-class]\label{app:rem-shared}
Let $n\ge5$ and let $A$ be an array with columns $N$. By \eqref{app:eq-alias} applied to $v=\chi_T$,
the estimate $\hBz_i(A)$ equals $\Bz_i$ on $\cV_4$ for all players if and only if $c_A(T\sd\{i\})=0$
for all $i$ and all $T\ne\{i\}$ with $\abs T\le4$. The sets $T\sd\{i\}$ obtained in this way are
exactly the sets $U$ with $1\le\abs U\le5$, so by Lemma~\ref{app:char} the condition is that $A$ is an
orthogonal array of strength $5$. Since Simpson's rule with an exact midpoint is exact on $\cV_4$,
the Simpson rule with the shared array $A$ is exact on $\cV_4$ for all players \emph{if and only if}
$A$ has strength $5$; in particular $\min(s-1,4)$ in Proposition~\ref{app:oa}(a) cannot be improved: the same argument
with $4$ replaced by $\tau\le4$ shows that exactness on $\cV_\tau$ for all players requires strength
$\tau+1$, and no array helps beyond $\cV_4$ because Simpson's quadrature itself errs on $p^4$
($e_{\mathrm S}(5)=\frac1{120}\ne0$).

Outside its exactness class a rule with a shared array does not, in general, return $0$ for a
null player (by \eqref{app:eq-alias}), nor equal values for symmetric players, because an array is not
invariant under the exchange of two columns (numerical example with the $256\times16$ array, Online Appendix~1). Rules with per-player background arrays return $0$ for null
players (by \eqref{app:eq-alias2}); symmetry is not guaranteed for them either. None of the rules of
Proposition~\ref{app:oa} satisfies efficiency outside its class in general; the shift of
Appendix~\ref{appx:hybrid-shift} restores it.
\end{remark}

\subsection{Proof of Theorem~\texorpdfstring{\ref{thm:oa}}{6}(e) (Null Features)}\label{appx:hybrid-null}

Statement on page~\pageref{thm:oa}. Online Appendix~1 restates the result as a lemma, with the
arrays that return zero to every null feature. In the notation of this appendix the array's estimate
of the midpoint is $\hat g_i(\tfrac12)=\hBz_i(A)$ (Lemma~\ref{app:banzhaf}(i)). A feature $i$ is
\emph{null} in a game $v$ if $v(S\cup i)=v(S)$ for every $S\subseteq N\sm i$; its Shapley value is
then zero, since its marginal contributions $\Delta_iv(S)$ in \eqref{app:eq-shapley} vanish.

\emph{What the rules return.} If $i$ is null, its profile $g_i(p)=\EE[\Delta_iv(S_p)]$ is zero at
every $p$, so the four end-layer readings, the values and the slopes of $g_i$ at $0$ and at $1$,
vanish and the two rules of Proposition~\ref{app:oa} reduce to their midpoint
terms, $\tfrac23\,\hBz_i(A)$ and $\tfrac8{15}\,\hBz_i(A)$. This is the first clause of part~(e). The
Walsh coefficients $\beta_T$ of sets that contain a null feature are zero: for $T\ni i$ the terms of
$S$ and of $S\cup i$, $S\subseteq N\sm i$, cancel in \eqref{app:eq-walsh}, because
$v(S\cup i)=v(S)$ and $\chi_T(S\cup i)=-\chi_T(S)$. Since $T\sd\{i\}=T\cup i$ for $T\not\ni i$,
\eqref{app:eq-alias} becomes
\[
  \hBz_i(A)=2\sum_{T\subseteq N\sm i}\beta_T\,c_A(T\cup i):
\]
the array charges to feature~$i$ every coefficient $\beta_T$ for which $c_A(T\cup i)\ne0$.

\emph{The game.} Since $n\ge6$, an array of strength~5 that is not of strength~6 has a set $U$ of six columns with
$c_A(U)\ne0$: by Lemma~\ref{app:char}, $c_A$ vanishes on every non-empty set of at most five
columns, and not on every non-empty set of at most six. Take one on which $\abs{c_A(U)}$ is largest, a feature
$i\in U$, and $T=U\sm i$. The unanimity game $u_T$, with $u_T(S)=1$ if $T\subseteq S$ and
$u_T(S)=0$ otherwise, has interaction order exactly five, since its only non-zero dividend is
$m(T)=1$ (Section~\ref{appx:guide-dividends}), and every feature $j$ outside $T$ is null in it,
since $T\subseteq S\cup j$ if and only if $T\subseteq S$. Its Walsh coefficients are $2^{-5}$ on the
subsets of $T$ and zero elsewhere, by the uniqueness of \eqref{app:eq-walsh} and
\[
  u_T=\prod_{j\in T}x_j=\prod_{j\in T}\frac{1+\chi_j}2=2^{-5}\sum_{W\subseteq T}\chi_W ,
\]
so that \eqref{app:eq-alias} reads $\hBz_j(A)=2^{-4}\sum_{W\subseteq T}c_A(W\sd\{j\})$. For a
feature $j\notin T$ the sets $W\sd\{j\}=W\cup j$ with $W\ne T$ have one to five elements, where $c_A$
vanishes, so one term of the sum remains: $\hBz_j(A)=2^{-4}\,c_A(T\cup j)$. For a feature $j\in T$
the set $W\sd\{j\}$ is a subset of $T$, of at most five elements, and empty only for $W=\{j\}$; so
\eqref{app:eq-alias} leaves only the term of the set $\{j\}$, and the midpoint is read exactly,
$\hBz_j(A)=2^{-4}$; the profile
of $j$ is $p^4$ (Lemma~\ref{app:owen}(i)), whose value at $\frac12$ is $2^{-4}$, and the weights of
ArraySHAP integrate polynomials of degree at most five exactly (proof of
Proposition~\ref{app:oa}). Before the shift, ArraySHAP therefore returns the exact value
$\tfrac15=\int_0^1p^4\dd p$ to each of the five features of $T$ and
$\tfrac8{15}\cdot2^{-4}c_A(T\cup j)=c_A(T\cup j)/30$ to a null feature~$j$; the Simpson rule returns
$\tfrac23\cdot2^{-4}c_A(T\cup j)=c_A(T\cup j)/24$. Both are non-zero for $j=i$, where $T\cup i=U$.

\emph{After the shift.} ArraySHAP's raw values on $u_T$ sum to
$1+\frac1{30}\sum_{k\notin T}c_A(T\cup k)$, and $u_T(N)-u_T(\emptyset)=1$. The shift of
Theorem~\ref{thm:oa}(f) therefore subtracts $\frac1{30n}\sum_{k\notin T}c_A(T\cup k)$ from every
feature, a sum of $n-5$ terms of modulus at most $\abs{c_A(U)}$, because each $T\cup k$ is a set of
six columns. Hence $\tilde\phi_i=\frac1{30}\bigl[c_A(U)-\frac1n\sum_{k\notin T}c_A(T\cup k)\bigr]$,
and by the triangle inequality
\[
  \abs{\tilde\phi_i}\ \ge\ \frac1{30}\Bigl(1-\frac{n-5}{n}\Bigr)\abs{c_A(U)}=\frac{\abs{c_A(U)}}{6n}>0 .
\]
This is the second clause of part~(e). \qed

The shift cannot repair the null feature for a simple reason: it moves all features by the same
amount, and the five features of $T$ already have their exact values.

The lemma of Online Appendix~1 says which arrays return zero to every null feature: on the games of
interaction order at most $t$, exactly the orthogonal arrays of strength $t+1$; on all games, only
an array that contains every coalition equally often. Online Appendix~1 also gives the values for
the arrays of our implementation. For the $256\times16$ array the non-zero sums $c_A(U)$ on six
columns are $\pm\tfrac12$, so on such a game ArraySHAP gives the null feature the raw value
$\pm\tfrac1{60}$, against $\tfrac15$ for each of the five features that carry the game.

\subsection{The Shift: Theorem~\texorpdfstring{\ref{thm:oa}}{6}(f), the Projection Lemma and Noise}\label{appx:hybrid-shift}

In the main text ArraySHAP ends with the shift, and what Proposition~\ref{app:oa} and
Definition~\ref{app:H} call a rule is there the rule's \emph{raw value}. This section proves what
the main text states about the shift: Equation~\ref{eq:shift} (Lemma~\ref{lem:shift}), part~(f) of Theorem~\ref{thm:oa}, and the
noise factor of Section~\ref{sec:hyb-shift} (Proposition~\ref{prop:noise}). For a game $v$ and a
vector $\hat\phi\in\RR^n$ of estimates of its Shapley values, the \emph{efficiency gap} and the
\emph{shifted} estimates are
\begin{equation}\label{app:eq-shift}
  \operatorname{gap}(\hat\phi)=\sum_{j\in N}\hat\phi_j-\bigl(v(N)-v(\emptyset)\bigr),\qquad
  \tilde\phi_i=\hat\phi_i-\frac{\operatorname{gap}(\hat\phi)}{n}\quad(i\in N).
\end{equation}
We write $\mathbf 1$ for the all-ones vector of $\RR^n$, $P=I-\frac1n\mathbf 1\mathbf 1^\top$ for the
orthogonal projection onto the vectors of sum zero, and $\lVert\cdot\rVert$ for the Euclidean norm.

\begin{lemma}[The shift is a projection]\label{lem:shift}\label{app:shift}
Let $v$ be a game with Shapley values $\phi=\phi(v)$, let $\hat\phi\in\RR^n$ be arbitrary, and let
$\tilde\phi$ be as in \eqref{app:eq-shift}.
\begin{enumerate}
\item[(i)] $\sum_{i}\tilde\phi_i=v(N)-v(\emptyset)$. Moreover $\tilde\phi=\hat\phi$ if and only if
$\operatorname{gap}(\hat\phi)=0$; in particular $\tilde\phi=\phi$ if $\hat\phi=\phi$.
\item[(ii)] $\tilde\phi_i-\phi_i=(\hat\phi_i-\phi_i)-\frac1n\sum_{j}(\hat\phi_j-\phi_j)$ for every
$i$: the shift subtracts from every error the mean of the errors.
\item[(iii)] $\tilde\phi$ is the orthogonal projection of $\hat\phi$ onto the hyperplane
$\{x\in\RR^n:\sum_ix_i=v(N)-v(\emptyset)\}$, which contains $\phi$, and
\[
  \lVert\tilde\phi-\phi\rVert^2=\lVert\hat\phi-\phi\rVert^2-\frac{\operatorname{gap}(\hat\phi)^2}{n}.
\]
\item[(iv)] If $\hat\phi=Wv$ is a linear rule on a design $D$ that contains $\emptyset$ and $N$,
where $v$ also denotes the vector of the values on $D$, then $\tilde\phi=\tilde Wv$ with
\begin{equation}\label{app:eq-shift-W}
  \tilde W=PW+\tfrac1n\,\mathbf 1\,\mathbf d^\top,\qquad
  \mathbf d=\mathbf e_N-\mathbf e_\emptyset\in\RR^D .
\end{equation}
The shifted rule is a linear rule on the same design, and it is exact on every game on which
$\hat\phi$ is exact.
\end{enumerate}
\end{lemma}
\begin{proof}
By Lemma~\ref{app:owen}, $\mathbf 1^\top\phi=v(N)-v(\emptyset)$, so
$\operatorname{gap}(\hat\phi)=\mathbf 1^\top(\hat\phi-\phi)$ and $\operatorname{gap}(\phi)=0$.
(i) $\mathbf 1^\top\tilde\phi=\mathbf 1^\top\hat\phi-\operatorname{gap}(\hat\phi)=v(N)-v(\emptyset)$;
the rest is \eqref{app:eq-shift}. (ii) Subtract $\phi_i$ in \eqref{app:eq-shift}. (iii) By (i),
$\tilde\phi$ lies in the hyperplane, and $\hat\phi-\tilde\phi=\frac1n\operatorname{gap}(\hat\phi)\,\mathbf 1$
is orthogonal to the difference of any two of its points. Hence $\tilde\phi$ is the projection,
$\hat\phi-\tilde\phi$ is orthogonal to $\tilde\phi-\phi$, and by Pythagoras' theorem
$\lVert\hat\phi-\phi\rVert^2=\lVert\tilde\phi-\phi\rVert^2+\lVert\hat\phi-\tilde\phi\rVert^2$, where
$\lVert\hat\phi-\tilde\phi\rVert^2=\operatorname{gap}(\hat\phi)^2/n$. (iv) Since
$\operatorname{gap}(Wv)=\mathbf 1^\top Wv-\mathbf d^\top v$, we get
$\tilde\phi=Wv-\frac1n\mathbf 1\bigl(\mathbf 1^\top W-\mathbf d^\top\bigr)v=\tilde Wv$; exactness is (i).
\end{proof}

Equation~\ref{eq:shift} of the main text is part~(iii). The shift is the additive efficient
normalisation of a value \citep{hammer1992,ruiz1998}. That it is the projection onto the hyperplane
of efficient vectors, and therefore cannot increase the squared error, is proved with the same right
triangle by \citet[Appendix~B]{jethani2022fastshap}; part~(iii) adds the size of the decrease. The
statement concerns the squared error summed over the features: a single feature can be moved away
from its exact value, as the null feature of Section~\ref{appx:hybrid-null} is.

\emph{Proof of Theorem~\ref{thm:oa}(f).} Apply parts (i), (ii) and (iv) to the raw values of
Proposition~\ref{app:oa}. The values of the Simpson rule and of ArraySHAP after the shift add
up to $v(N)-v(\emptyset)$ and are exact on $\cV_{\min(s-1,4)}$ and on $\cV_{\min(s-1,6)}$. By
Proposition~\ref{app:oa}(c), the error of ArraySHAP for feature~$i$ is
\[
  \tilde\phi_i-\phi_i=(q_i-\bar q)+(a_i-\bar a),\qquad
  q_i=\sum_{T\ni i,\ \abs T\ge7}m(T)\,e_{\mathrm{AS}}(\abs T),\qquad
  a_i=\tfrac8{15}\bigl(\hBz_i-\Bz_i\bigr),
\]
with $\bar q$ and $\bar a$ the means of the $q_j$ and of the $a_j$ over the $n$ features: the shift
takes from the quadrature part and from the array part of the error their means. The same holds for
the Simpson rule with $e_{\mathrm S}$, $\abs T\ge5$ and $\frac23$. \qed

\begin{proposition}[Noise factors after the shift]\label{prop:noise}\label{app:noise-shift}
Let $\hat\phi=Wv$ be a linear rule on a design $D$ of distinct coalitions that contains $\emptyset$
and $N$, let $w^i$ be the rows of $W$ and $\tilde w^i$ those of $\tilde W$ in
\eqref{app:eq-shift-W}. If the values on $D$ carry uncorrelated errors of mean zero and variance
$\sigma^2$, one for each coalition of $D$, the shifted value of feature~$i$ has variance
$\sigma^2\lVert\tilde w^i\rVert^2$; the number $\lVert\tilde w^i\rVert^2$ is the \emph{noise factor}
of the shifted rule.
\begin{enumerate}
\item[(a)] \emph{Exchangeable features.} If $\lVert w^i\rVert^2=\kappa$ for every $i$,
$\langle w^i,w^j\rangle=g$ for all $i\ne j$, and $w^i_N-w^i_\emptyset$ does not depend on $i$, then
$\tilde W\tilde W^\top=(\kappa-g)P+\frac2{n^2}\mathbf 1\mathbf 1^\top$, that is,
\begin{equation}\label{app:eq-shift-exch}
  \lVert\tilde w^i\rVert^2=\Bigl(1-\frac1n\Bigr)(\kappa-g)+\frac2{n^2},\qquad
  \langle\tilde w^i,\tilde w^j\rangle=\frac2{n^2}-\frac{\kappa-g}n\quad(i\ne j).
\end{equation}
\item[(b)] \emph{The rules.} Let $n\ge5$ and
\[
  \hat\phi_i=\omega_0\bigl[g_i(0)+g_i(1)\bigr]+\omega_1\bigl[g_i'(0)-g_i'(1)\bigr]
     +\omega_{1/2}\,\hBz_i(A),
\]
where, if $\omega_{1/2}\ne0$, $A$ is an array with columns $N$ and $N_A$ distinct rows, none of
which has $1$, $2$, $n-2$ or $n-1$ elements, and with pairwise orthogonal columns
($c_A(\{i,j\})=0$ for $i\ne j$; strength~$2$ suffices). Then the hypotheses of (a) hold with
\[
  \kappa-g=2\bigl(\omega_0-(n-2)\,\omega_1\bigr)^2+2(n-2)\,\omega_1^2+\frac{4\,\omega_{1/2}^2}{N_A}.
\]
Hence the noise factor is the same for every feature and equals
\begin{align*}
  &\frac{n-1}{2n}+\frac2{n^2}
     &&\text{for }H(1,1),\ (\omega_0,\omega_1,\omega_{1/2})=(\tfrac12,0,0),\\
  &\frac{(n-1)(n^2-15n+62)}{72\,n}+\frac2{n^2}
     &&\text{for }H(2,2),\ (\tfrac12,\tfrac1{12},0),\\
  &\Bigl(1-\frac1n\Bigr)\Bigl(\frac1{18}+\frac{16}{9N_A}\Bigr)+\frac2{n^2}
     &&\text{for the Simpson rule},\ (\tfrac16,0,\tfrac23),\\
  &\frac{(n-1)(n^2-31n+254)}{1800\,n}+\frac{256\,(n-1)}{225\,n\,N_A}+\frac2{n^2}
     &&\text{for ArraySHAP},\ (\tfrac7{30},\tfrac1{60},\tfrac8{15}).
\end{align*}
\end{enumerate}
\end{proposition}
\begin{proof}
The shifted value of feature~$i$ is $\langle\tilde w^i,v\rangle$ by Lemma~\ref{app:shift}(iv), and
a linear combination of uncorrelated errors of variance $\sigma^2$ has variance $\sigma^2$ times the
sum of the squared coefficients.

(a) The hypotheses say that $WW^\top=(\kappa-g)I+g\,\mathbf 1\mathbf 1^\top$ and that $W\mathbf d$
is a multiple of $\mathbf 1$. Since $P\mathbf 1=0$ and $P^2=P=P^\top$, this gives
$PWW^\top P=(\kappa-g)P$ and $PW\mathbf d=0$. With $\mathbf d^\top\mathbf d=2$,
\[
  \tilde W\tilde W^\top=PWW^\top P+\tfrac1n\bigl(PW\mathbf d\,\mathbf 1^\top+\mathbf 1\,\mathbf d^\top W^\top P\bigr)
   +\tfrac{2}{n^2}\,\mathbf 1\mathbf 1^\top=(\kappa-g)P+\tfrac2{n^2}\,\mathbf 1\mathbf 1^\top ,
\]
and the diagonal and off-diagonal entries of $P$ are $1-\frac1n$ and $-\frac1n$.

(b) \emph{Weights.} Since $n\ge5$, the coalitions with at most two and with at least $n-2$
elements are distinct. By the expressions for $g_i(0)$, $g_i(1)$, $g_i'(0)$ and $g_i'(1)$ that
follow Definition~\ref{app:H}, the end-layer part of $\hat\phi_i$ has the following weights, where
$\eta=\omega_0-(n-1)\,\omega_1$ and $j$ runs over the features other than $i$:
\[
\begin{array}{c|cccc|cccc}
 S & \emptyset & \{i\} & \{j\} & \{i,j\} & N & N\sm i & N\sm j & N\sm\{i,j\}\\\hline
 \varepsilon^i_S & -\eta & \eta & -\omega_1 & \omega_1 & \eta & -\eta & \omega_1 & -\omega_1
\end{array}
\]
and $\varepsilon^i_S=0$ on the other coalitions. By Lemma~\ref{app:banzhaf}(i) the array adds
$\theta\,\chi_i(S)$ on each of its rows, with $\theta=2\omega_{1/2}/N_A$. The rows are distinct, so
every coalition of $D$ is read once and
$w^i_S=\varepsilon^i_S+\theta\,\nu(S)\,\chi_i(S)$, where $\nu(S)=1$ if $S$ is a row of $A$ and
$\nu(S)=0$ otherwise. By the hypothesis on the sizes of the rows, the only coalitions that can carry
both kinds of weight are $\emptyset$ and $N$.

\emph{Norms and inner products.} Because $\chi_i(\emptyset)=-1$, $\chi_i(N)=1$ and
$\sum_{S\in A}\chi_i(S)\chi_j(S)=N_A\,c_A(\{i,j\})=0$ for $i\ne j$,
\begin{align*}
  \lVert w^i\rVert^2&=4\eta^2+4(n-1)\,\omega_1^2+\theta^2N_A+2\theta\eta\,\bigl(\nu(\emptyset)+\nu(N)\bigr),\\
  \langle w^i,w^j\rangle&=2(\eta-\omega_1)^2+2(n-2)\,\omega_1^2+2\theta\eta\,\bigl(\nu(\emptyset)+\nu(N)\bigr)
  \qquad(i\ne j).
\end{align*}
In the second line the coalitions $\emptyset$, $\{i\}$, $\{j\}$, $\{i,j\}$ and the $n-2$ singletons
$\{k\}$, $k\ne i,j$, contribute $\eta^2-2\eta\,\omega_1+\omega_1^2+(n-2)\,\omega_1^2$, their
complements contribute the same, and the pairs $\{i,k\}$, $\{j,k\}$ and their complements contribute
nothing. Neither expression depends on the features, and
$w^i_N-w^i_\emptyset=2\eta+\theta\,(\nu(\emptyset)+\nu(N))$ does not either, so (a) applies, with
\[
  \kappa-g=2\eta^2+4\eta\,\omega_1+2(n-1)\,\omega_1^2+\theta^2N_A
          =2(\eta+\omega_1)^2+2(n-2)\,\omega_1^2+\frac{4\,\omega_{1/2}^2}{N_A},
\]
and $\eta+\omega_1=\omega_0-(n-2)\,\omega_1$.

\emph{The four rules.} For $H(1,1)$, $\kappa-g=\frac12$. For $H(2,2)$,
$\kappa-g=\frac{2(8-n)^2+2(n-2)}{144}=\frac{n^2-15n+62}{72}$. For the Simpson rule,
$\kappa-g=\frac1{18}+\frac{16}{9N_A}$. For ArraySHAP, $\omega_0-(n-2)\,\omega_1=\frac{16-n}{60}$
and
\[
  \kappa-g=\frac{(n-16)^2+(n-2)}{1800}+\frac{256}{225\,N_A}=\frac{n^2-31n+254}{1800}+\frac{256}{225\,N_A}.
\]
Insert into \eqref{app:eq-shift-exch}.
\end{proof}

\begin{remark}[Sizes and the arrays in use]\label{app:rem-shift-size}
\emph{Sizes.} With the array sizes of our implementation, $N_A=256$ for $n=12$, $14$ and $16$,
$N_A=2048$ for $n=30$ and $N_A=32{,}768$ for $n=79$ and $101$, ArraySHAP's factor is $0.0312$,
$0.0226$, $0.0193$, $0.123$, $2.22$ and $4.03$ at these six sizes. That of $H(2,2)$ after the shift
is $0.345$, $0.629$, $1.02$, $6.88$, $70.2$ and $120$, larger by the factors $11.1$, $27.9$, $53.1$,
$55.9$, $31.6$ and $29.9$. ArraySHAP's factor decreases in $N_A$; for every $N_A\ge256$ it is
below one if and only if $n\le58$, and it grows like $n^2/1800$, where that of $H(2,2)$ grows like
$n^2/72$.

\emph{The arrays in use.} Whether the rows of an array have $1$, $2$, $n-2$ or $n-1$ elements
depends on which of its columns the features are assigned to. Where an array of our implementation
has such rows, the factor computed from the weights is larger than the formula, by at most $1.2\%$
for $12\le n\le64$ in the $31$ assignments that we checked. Computed in this way, the factor was
below one at every size $5\le n\le58$ and above one at $n=59,\dots,64$. Online Appendix~1 gives the
sizes at which the hypotheses hold, the factor before the shift, and the expected squared error
when the coalition values are noisy.
\end{remark}

%% file: appendix/E_interactions.tex
\section{Proofs of Propositions~\texorpdfstring{\ref{prop:split}}{7} and~\texorpdfstring{\ref{prop:pairs}}{8}}\label{appx:interactions}\label{app:sec-inter}

This appendix proves Propositions~\ref{prop:split} and~\ref{prop:pairs} (statements on pages~\pageref{prop:split}
and~\pageref{prop:pairs}). Lemma~\ref{app:gK} extends the profile from one player to a coalition~$K$,
so that the Shapley interaction index $I_K$ is the area under the profile $g_K$, as the Shapley value
is the area under~$g_i$. Proposition~\ref{prop:split} is parts~(a) to~(c) of Proposition~\ref{app:split}.
Proposition~\ref{prop:pairs} combines three statements. Its part~(a) is the trapezoid rule of
Proposition~\ref{app:pairoa}(c), written $\hat I^{\,\mathrm{mid}}_{ij}$ in the main text, with the
value for a null player from Remark~\ref{app:rem-pairs}. Its part~(b) is Corollary~\ref{app:sii} with
$a=b=1$. Its part~(c) is Proposition~\ref{app:pairoa}(d) with $\tau=3$ and $\tau=4$, for the Simpson
pair rule, written $\hat I^{\,A}_{ij}$ in the main text. Lemma~\ref{app:rowsum} proves what
Section~\ref{sec:int-pairs} states about the row-sum adjustment of ArraySHAP's pair index.

\emph{Conventions.} Definition~\ref{app:H} introduces the rule $H(a,b)$ for $n>a+b$. In this
appendix $\hat\phi_i^{H(a,b)}$ denotes $Q_{a,b}[g_i]$ for every $n\ge2$. If $n\le a+b$ the profile $g_i$
has degree at most $n-1\le a+b-1$, so that $\hat\phi_i^{H(a,b)}=\phi_i$ by Lemma~\ref{app:quad}(i); the
closed forms of Appendix~\ref{app:sec-end} for $H(1,1)$, $H(2,1)$, $H(2,2)$ are still the value of
$Q_{a,b}[g_i]$, and the error formula and the efficiency gap of Theorem~\ref{app:beyond}(i),(v) hold
with empty sums. With this convention the identities below that involve $H(1,1)$, $H(2,1)$,
$H(1,2)$ or $H(2,2)$ hold for every $n\ge2$. The statistics of this appendix are typeset in
sans-serif ($\mathsf A_i$, $\mathsf B_i$, $\mathsf C_i$, $\mathsf E_{ij}$, $\mathsf F_{ij}$, $\mathsf R_i$,
$\mathsf G$) to distinguish them from the arrays $A$ and $B$.

\subsection{Profiles of Pairs and of Larger Coalitions}

For a non-empty $K\subseteq N$ and $S\subseteq N\sm K$ let
\[
  \Delta_Kv(S)=\sum_{L\subseteq K}(-1)^{\abs K-\abs L}\,v(S\cup L),
\]
so that $\Delta_{\{i\}}=\Delta_i$ and $\Delta_{\{i,j\}}=\Delta_{ij}$ (as in the proof of
Corollary~\ref{app:sii}), and define
\[
  g_K(p)=\sum_{T\supseteq K}m(T)\,p^{\abs T-\abs K},\qquad
  I_K(v)=\int_0^1g_K(p)\dd p=\sum_{T\supseteq K}\frac{m(T)}{\abs T-\abs K+1}.
\]
Thus $g_{\{i\}}=g_i$, $I_{\{i\}}=\phi_i$, $g_{\{i,j\}}=g_{ij}$ and $I_{\{i,j\}}=I_{ij}$, the profile and
the index of Corollary~\ref{app:sii}; for triples we write $g_{ijk}$ and $I_{ijk}$. The number
$I_K(v)$ is the \emph{Shapley interaction index} of the coalition $K$ and $g_K(\frac12)$ its
\emph{Banzhaf interaction index}~\citep{grabisch1997,grabischroubens1999}.

\begin{lemma}[Profile of a coalition]\label{app:gK}
For every game $v$ and every non-empty $K\subseteq N$:
\begin{enumerate}
\item[(i)] For $S\subseteq N\sm K$,
\[
  \Delta_Kv(S)=\sum_{T\supseteq K}m(T)\,\iv{T\sm K\subseteq S},\qquad\text{and}\qquad g_K(p)=\EE\bigl[\Delta_Kv(S_p)\bigr],
\]
where $S_p$ is a random subset of $N\sm K$ which contains each player independently with
probability $p$. In particular
\[
  g_K(0)=\Delta_Kv(\emptyset)=m(K),\qquad
  g_K(1)=\Delta_Kv(N\sm K)=\sum_{T\supseteq K}m(T);
\]
$g_K(0)$ is a linear combination of the values $v(L)$, $L\subseteq K$, and $g_K(1)$ of the values
$v(N\sm L)$, $L\subseteq K$.
\item[(ii)] For every $r\ge0$,
\[
  \frac1{r!}\,g_K^{(r)}(p)=\sum_{L\supseteq K,\ \abs L=\abs K+r}g_L(p).
\]
In particular $\sum_{j\notin K}g_{K\cup j}(p)=g_K'(p)$, and for $r\ge1$
\[
  \sum_{L\supseteq K,\ \abs L=\abs K+r}I_L(v)=\frac1{r!}\Bigl[g_K^{(r-1)}(1)-g_K^{(r-1)}(0)\Bigr].
\]
\item[(iii)] In the Walsh basis, $\Delta_Kv(S)=2^{\abs K}\sum_{T\supseteq K}\beta_T\,\chi_{T\sm K}(S)$ for
$S\subseteq N\sm K$, $g_K(p)=2^{\abs K}\sum_{T\supseteq K}\beta_T\,(2p-1)^{\abs T-\abs K}$, and
$g_K(\tfrac12)=2^{\abs K}\beta_K$. In particular $g_{ij}(\frac12)=4\beta_{\{i,j\}}$.
\item[(iv)] Let $Q$ be a linear functional on polynomials. Then
\[
  Q[g_K]-I_K(v)=\sum_{T\supseteq K}m(T)\Bigl(Q\bigl[p^{\abs T-\abs K}\bigr]-\frac1{\abs T-\abs K+1}\Bigr).
\]
In particular, for the functional $Q_{a,b}$ of Lemma~\ref{app:quad} and its constants $e_{a,b}$,
\[
  Q_{a,b}[g_K]-I_K(v)=\sum_{T\supseteq K,\ \abs T\ge\abs K+a+b}m(T)\,e_{a,b}\bigl(\abs T-\abs K+1\bigr):
\]
the constant of a dividend of size $k$ in a rule for $I_K$ is the constant of a dividend of size
$k-\abs K+1$ in the same rule for the Shapley value.
\end{enumerate}
\end{lemma}
\begin{proof}
(i) Let $S\subseteq N\sm K$ and $L\subseteq K$. By \eqref{app:eq-moebius},
$v(S\cup L)=\sum_Tm(T)\iv{T\subseteq S\cup L}$, and $\iv{T\subseteq S\cup L}=\iv{T\sm K\subseteq S}\,\iv{T\cap K\subseteq L}$
because $S\cap K=\emptyset$ and $L\subseteq K$. For a fixed $T$,
\[
  \sum_{L:\ T\cap K\subseteq L\subseteq K}(-1)^{\abs K-\abs L}=(1-1)^{\abs{K\sm T}}=\iv{K\subseteq T},
\]
which gives the first formula. Since $\Pr[T\sm K\subseteq S_p]=p^{\abs T-\abs K}$ for $T\supseteq K$,
taking expectations gives $g_K(p)=\EE[\Delta_Kv(S_p)]$. For $p=0$ the set $S_p$ is empty and for $p=1$
it is $N\sm K$. Finally $\Delta_Kv(\emptyset)=\sum_{L\subseteq K}(-1)^{\abs K-\abs L}v(L)=m(K)$ by the
definition of the dividends, and
$\Delta_Kv(N\sm K)=\sum_{L'\subseteq K}(-1)^{\abs{L'}}v(N\sm L')$ (put $L'=K\sm L$).

(ii) Differentiating, $\frac1{r!}g_K^{(r)}(p)=\sum_{T\supseteq K}m(T)\binom{\abs T-\abs K}{r}p^{\abs T-\abs K-r}$
(the binomial coefficient is $0$ if $\abs T-\abs K<r$). The number of sets $L$ with
$K\subseteq L\subseteq T$ and $\abs L=\abs K+r$ is $\binom{\abs T-\abs K}{r}$, and for each of them
$\abs T-\abs L=\abs T-\abs K-r$. Hence the right-hand side equals
$\sum_{L\supseteq K,\ \abs L=\abs K+r}\ \sum_{T\supseteq L}m(T)p^{\abs T-\abs L}$. The case $r=1$ is the
statement on $g_K'$. For $r\ge1$, integrating over $[0,1]$ gives
$\sum_LI_L=\frac1{r!}\int_0^1g_K^{(r)}=\frac1{r!}\bigl[g_K^{(r-1)}(1)-g_K^{(r-1)}(0)\bigr]$.

(iii) Let $S\subseteq N\sm K$, $L\subseteq K$ and $T\subseteq N$. Since $S\cap K=\emptyset$, the value
$\chi_T(S\cup L)$ is the product of $\chi_{T\sm K}(S)$ and of $\prod_{j\in T\cap K}\chi_j(L)$, and
\begin{align*}
  \sum_{L\subseteq K}(-1)^{\abs K-\abs L}\prod_{j\in T\cap K}\chi_j(L)
  &=\prod_{j\in T\cap K}\bigl(1\cdot1+(-1)(-1)\bigr)\prod_{j\in K\sm T}\bigl(1+(-1)\bigr)\\
  &=2^{\abs K}\,\iv{K\subseteq T},
\end{align*}
where each factor collects the two cases $j\in L$ (sign $+1$) and $j\notin L$ (sign $-1$). Hence
$\Delta_K\chi_T(S)=2^{\abs K}\iv{K\subseteq T}\chi_{T\sm K}(S)$, and the first formula follows from
\eqref{app:eq-walsh} by linearity. Under $S_p$ the variables $\chi_j$, $j\notin K$, are independent with
mean $2p-1$, which gives the second formula; put $p=\frac12$ for the third.

(iv) By linearity, $Q[g_K]=\sum_{T\supseteq K}m(T)\,Q[p^{\abs T-\abs K}]$, and $I_K$ is the sum of the
numbers $m(T)/(\abs T-\abs K+1)$ over the same sets. By Lemma~\ref{app:quad}(iv) the number
$Q_{a,b}[p^{k-1}]-\frac1k$ equals $e_{a,b}(k)$, which vanishes for $k\le a+b$; put
$k=\abs T-\abs K+1$.
\end{proof}

Part (i) for $\abs K=1$ is Lemma~\ref{app:owen}(i), and parts (i), (ii) express that $g_K(p)$ is the
partial derivative of Owen's multilinear extension with respect to the variables in $K$, taken on
the diagonal $(p,\dots,p)$~\citep{owen1972}. Part (iv) extends Corollary~\ref{app:sii} to arbitrary games:
the estimate $Q_{a,b}[g_{ij}]$ of that corollary has the error
$\sum_{T\supseteq\{i,j\},\ \abs T\ge a+b+2}m(T)\,e_{a,b}(\abs T-1)$.

\subsection{Proof of Proposition~\texorpdfstring{\ref{prop:split}}{7} (Order Split and Row Sums)}\label{appx:interactions-split}

For a player $i$ put
\[
  \mathsf A_i=g_i(1)-g_i(0)-g_i'(0),\qquad \mathsf B_i=g_i'(1)-g_i'(0).
\]
Recall from Appendix~\ref{app:sec-end} that $g_i(0),g_i(1)$ are read from the coalitions of sizes
$0,1,n-1,n$ and $g_i'(0),g_i'(1)$ from those of sizes at most $2$ and at least $n-2$.

\begin{proposition}[Order split, row sums and order totals]\label{app:split}
Let $v$ be an arbitrary game and $i\in N$.
\begin{enumerate}
\item[(a)] \emph{Order split.}
\[
  \phi_i=g_i(0)+\tfrac12\,g_i'(0)+\rho_i,\qquad
  \rho_i=\sum_{T\ni i,\ \abs T\ge3}\frac{m(T)}{\abs T}=\sum_{k\ge3}\frac{\mu_i^k(v)}k,
\]
where $g_i(0)=m(\{i\})=v(\{i\})-v(\emptyset)$ and $g_i'(0)=\sum_{j\ne i}m(\{i,j\})$ are computed from
the coalitions of size at most $2$. Consequently, for any estimate $\hat\phi_i$ of $\phi_i$ the number
$\hat\rho_i=\hat\phi_i-g_i(0)-\frac12g_i'(0)$ satisfies $\hat\rho_i-\rho_i=\hat\phi_i-\phi_i$.
\item[(b)] \emph{Row sums.} $\sum_{j\ne i}g_{ij}(p)=g_i'(p)$ for all $p$, and
\[
  \sum_{j\ne i}I_{ij}(v)=g_i(1)-g_i(0)=\bigl[v(N)-v(N\sm i)\bigr]-\bigl[v(\{i\})-v(\emptyset)\bigr].
\]
\item[(c)] \emph{Pair end values.} For $j\ne i$,
\begin{align*}
  g_{ij}(0)&=m(\{i,j\})=v(\{i,j\})-v(\{i\})-v(\{j\})+v(\emptyset),\\
  g_{ij}(1)&=v(N)-v(N\sm i)-v(N\sm j)+v(N\sm\{i,j\}),\\
  g_{ij}(1)-g_{ij}(0)&=\sum_{T\supsetneq\{i,j\}}m(T).
\end{align*}
\item[(d)] \emph{Order totals.} $\mathsf A_i=\sum_{k\ge3}\mu_i^k(v)$,
$\mathsf B_i=\sum_{k\ge3}(k-1)\,\mu_i^k(v)$, and
\[
  3\mathsf A_i-\mathsf B_i=\mu_i^3(v)-\sum_{k\ge5}(k-4)\,\mu_i^k(v),\qquad
  \mathsf B_i-2\mathsf A_i=\mu_i^4(v)+\sum_{k\ge5}(k-3)\,\mu_i^k(v).
\]
In particular, if $v\in\cV_4$ then $3\mathsf A_i-\mathsf B_i=\mu_i^3(v)$ and
$\mathsf B_i-2\mathsf A_i=\mu_i^4(v)$ are the sums of the dividends of size $3$ and of size $4$
containing $i$.
\item[(e)] \emph{The rule $H(2,2)$ by orders.} For every game,
\[
  \hat\phi_i^{H(2,2)}=g_i(0)+\tfrac12\,g_i'(0)+\tfrac13\bigl(3\mathsf A_i-\mathsf B_i\bigr)+\tfrac14\bigl(\mathsf B_i-2\mathsf A_i\bigr),
\]
that is, the estimate of $\rho_i$ derived from $H(2,2)$ as in (a) is $\frac12\mathsf A_i-\frac1{12}\mathsf B_i$.
\end{enumerate}
The numbers $g_i(0)$, $g_i(1)$, $g_i'(0)$, $g_i'(1)$, $g_{ij}(0)$, $g_{ij}(1)$, $\mathsf A_i$, $\mathsf B_i$ are
linear combinations of the values $v(S)$, $S\in D(2,2)$, and are therefore known exactly, for every
game, to any rule that reads $D(2,2)$.
\end{proposition}
\begin{proof}
(a) By Lemma~\ref{app:owen}(ii), $\phi_i=\sum_{k\ge1}\mu_i^k/k$, and by Lemma~\ref{app:deriv},
$\mu_i^1=g_i(0)$ and $\mu_i^2=g_i'(0)$; these are $m(\{i\})$ and $\sum_{j\ne i}m(\{i,j\})$ by the
definition of $\mu_i^s$. The statement on $\hat\rho_i$ is immediate, because
$\hat\rho_i-\rho_i=(\hat\phi_i-g_i(0)-\frac12g_i'(0))-(\phi_i-g_i(0)-\frac12g_i'(0))$.

(b) Lemma~\ref{app:gK}(ii) with $K=\{i\}$ and $r=1$ gives $\sum_{j\ne i}g_{ij}=g_i'$ and
$\sum_{j\ne i}I_{ij}=g_i(1)-g_i(0)$; the values $g_i(1)=v(N)-v(N\sm i)$ and $g_i(0)=v(\{i\})-v(\emptyset)$
are those of Appendix~\ref{app:sec-end}.

(c) Lemma~\ref{app:gK}(i) with $K=\{i,j\}$.

(d) Since $g_i(p)=\sum_k\mu_i^kp^{k-1}$, we have $g_i(1)=\sum_{k\ge1}\mu_i^k$, $g_i(0)=\mu_i^1$,
$g_i'(0)=\mu_i^2$ and $g_i'(1)=\sum_{k\ge2}(k-1)\mu_i^k$. Hence $\mathsf A_i=\sum_{k\ge3}\mu_i^k$ and
$\mathsf B_i=\sum_{k\ge3}(k-1)\mu_i^k$, so that
$3\mathsf A_i-\mathsf B_i=\sum_{k\ge3}(4-k)\mu_i^k$ and $\mathsf B_i-2\mathsf A_i=\sum_{k\ge3}(k-3)\mu_i^k$.
If $v\in\cV_4$ then $\mu_i^k=0$ for $k\ge5$.

(e) The right-hand side is $g_i(0)+\frac12g_i'(0)+\frac12\mathsf A_i-\frac1{12}\mathsf B_i
=\frac12\bigl(g_i(0)+g_i(1)\bigr)+\frac1{12}\bigl(g_i'(0)-g_i'(1)\bigr)$, which is $H(2,2)$
(Appendix~\ref{app:sec-end}).
\end{proof}

\begin{remark}[Reading]\label{app:rem-reading}
(1) In the language of explanations, $g_i(0)$ is the effect of feature $i$ alone and $g_i(1)$ its
effect in the full context; $g_{ij}(0)$ and $g_{ij}(1)$ are the interaction of the pair when all
other features are absent, respectively present. Part (b) says that, for every game, the
difference between the effect in full context and the effect alone is the sum of the pairwise
interaction indices of $i$ with all other features; part (c) that the difference
$g_{ij}(1)-g_{ij}(0)$ is the total of the dividends of the coalitions that strictly contain the pair.
None of this assumes a low interaction order. (2) By (a), every Shapley estimate that reads the
coalitions of size at most $2$ splits, at no cost and without changing its error, into a main
effect, a pairwise part and a higher-order part; by (e), $H(2,2)$ is the rule that evaluates the
higher-order part as if the game were in $\cV_4$. (3) Applying (a) to the dual game and using
Lemma~\ref{app:dual}(ii) and Lemma~\ref{app:deriv} ($\mu_i^1(v^*)=g_i(1)$, $\mu_i^2(v^*)=-g_i'(1)$)
gives the split from the top, $\phi_i=g_i(1)-\frac12g_i'(1)+\sum_{k\ge3}\mu_i^k(v^*)/k$.
\end{remark}

\subsection{Proof of Proposition~\texorpdfstring{\ref{prop:pairs}}{8} (Pair Rules)}\label{appx:interactions-pairs}

The rows of the array that supplies the Banzhaf values of all players
(Lemma~\ref{app:banzhaf}) also supply an interior node of every pair profile.

\begin{proposition}[Pair midpoint and pair rules]\label{app:pairoa}
Let $v$ be a game with Walsh coefficients $\beta_T$, let $A$ be an array with $N_A$ rows and columns
$N$, and for $i\ne j$ define
\[
  \hat g_{ij}(A)=\frac4{N_A}\sum_{S\in A}\chi_i(S)\,\chi_j(S)\,v(S).
\]
\begin{enumerate}
\item[(a)] \emph{Aliasing.}
\[
  \hat g_{ij}(A)=4\sum_{T\subseteq N}\beta_T\,c_A\bigl(T\sd\{i,j\}\bigr)
   =g_{ij}(\tfrac12)+4\sum_{T\ne\{i,j\}}\beta_T\,c_A\bigl(T\sd\{i,j\}\bigr).
\]
If $A$ has strength $s\ge2$ and $v\in\cV_{s-2}$, then $\hat g_{ij}(A)=g_{ij}(\frac12)$ for all pairs.
\item[(b)] \emph{Converse.} Let $1\le\tau\le n-2$. Then $\hat g_{ij}(A)=g_{ij}(\frac12)$ for all
$v\in\cV_\tau$ and all pairs $\{i,j\}$ if and only if $A$ is an orthogonal array of strength $\tau+2$.
\item[(c)] \emph{Trapezoid and Simpson rules for the pairwise index.} Let
\[
  \hat I^{\mathrm T}_{ij}=\tfrac12\bigl[g_{ij}(0)+g_{ij}(1)\bigr],\qquad
  \hat I^{\mathrm S}_{ij}=\tfrac16\bigl[g_{ij}(0)+4\,\hat g_{ij}(A)+g_{ij}(1)\bigr].
\]
For every game,
\begin{align*}
  \hat I^{\mathrm T}_{ij}-I_{ij}&=\sum_{T\supseteq\{i,j\},\ \abs T\ge4}m(T)\,\frac{\abs T-3}{2(\abs T-1)},\\
  \hat I^{\mathrm S}_{ij}-I_{ij}&=\sum_{T\supseteq\{i,j\},\ \abs T\ge6}m(T)\,e_{\mathrm S}(\abs T-1)+\tfrac23\bigl(\hat g_{ij}(A)-g_{ij}(\tfrac12)\bigr),
\end{align*}
where $\frac{k-3}{2(k-1)}=e_{1,1}(k-1)$, and
$e_{\mathrm S}(k-1)=\frac16+\frac83\,2^{-k}-\frac1{k-1}$ is the constant of
Proposition~\ref{app:oa}(c); it equals $\frac1{120}$ for $k=6$ and lies in $(0,\frac16)$ for all
$k\ge6$. Consequently $\hat I^{\mathrm T}_{ij}$ (which is the estimate $Q_{1,1}[g_{ij}]$ of
Corollary~\ref{app:sii} and needs no array) is exact on $\cV_3$, and if $A$ has strength $s$ then
$\hat I^{\mathrm S}_{ij}$ is exact on $\cV_{\min(s-2,5)}$ for all pairs; for $s=5$ this is $\cV_3$.
\item[(d)] \emph{Necessity of the strength.} Let $1\le\tau\le5$ and $n\ge\tau+2$. The Simpson rule
$\hat I^{\mathrm S}_{ij}$ is exact on $\cV_\tau$ for all pairs if and only if $A$ has strength
$\tau+2$. In particular, for $n\ge5$ it is exact on $\cV_3$ for all pairs if and only if $A$ has
strength $5$. If $n\ge6$, there is no array for which it is exact on $\cV_6$ for all pairs.

These statements concern all pairs simultaneously. For a single pair $\{i,j\}$ and $1\le\tau\le5$,
the rule $\hat I^{\mathrm S}_{ij}$ is exact on $\cV_\tau$ if and only if $c_A(T\sd\{i,j\})=0$ for all
$T\ne\{i,j\}$ with $\abs T\le\tau$; and an array (with repeated rows) can make the rule of one pair
exact on all games: for $n=6$ and the array with $160$ rows in which every coalition $S$ with
$\chi_{\{3,4,5,6\}}(S)=+1$ occurs twice and every other coalition three times,
$\hat I^{\mathrm S}_{12}(v)=I_{12}(v)$ for every game $v$.
\item[(e)] \emph{Per-pair background array.} For an array $B$ with columns $N\sm\{i,j\}$ let
$\bar g_{ij}(B)=\frac1{N_B}\sum_{S\in B}\Delta_{ij}v(S)$. Then
\[
  \bar g_{ij}(B)=4\sum_{T\supseteq\{i,j\}}\beta_T\,c_B\bigl(T\sm\{i,j\}\bigr),
\]
and if $c_B(U)=0$ for $1\le\abs U\le s'$ then $\bar g_{ij}(B)=g_{ij}(\frac12)$ for $v\in\cV_{s'+2}$, and
$\frac16[g_{ij}(0)+4\bar g_{ij}(B)+g_{ij}(1)]=I_{ij}(v)$ for $v\in\cV_{\min(s'+2,5)}$.
\end{enumerate}
\end{proposition}
\begin{proof}
(a) Insert \eqref{app:eq-walsh} and use $\chi_i\chi_j\chi_T=\chi_{T\sd\{i,j\}}$ to get
$\hat g_{ij}(A)=4\sum_T\beta_T\,c_A(T\sd\{i,j\})$. The term $T=\{i,j\}$ is
$4\beta_{\{i,j\}}c_A(\emptyset)=g_{ij}(\frac12)$ by Lemma~\ref{app:gK}(iii). If $v\in\cV_{s-2}$ then
$\beta_T=0$ for $\abs T>s-2$ (Lemma~\ref{app:walsh}(i)), and for $\abs T\le s-2$, $T\ne\{i,j\}$, the set
$T\sd\{i,j\}$ is non-empty of size at most $s$, so that $c_A(T\sd\{i,j\})=0$ by Lemma~\ref{app:char}.

(b) ``If'' is (a) with $s=\tau+2$. For ``only if'', apply (a) to the games $v=\chi_T$,
$\abs T\le\tau$, which lie in $\cV_\tau$ and have $g_{ij}(\frac12)=4\iv{T=\{i,j\}}$: the hypothesis gives
$c_A(T\sd\{i,j\})=0$ for all pairs $\{i,j\}$ and all $T\ne\{i,j\}$ with $\abs T\le\tau$. Every set $U$
with $1\le\abs U\le\tau+2$ is of the form $T\sd\{i,j\}$ with such $T$: if $\abs U\ge2$, choose
$i,j\in U$ and $T=U\sm\{i,j\}$, of size $\abs U-2\le\tau$; if $U=\{a\}$, choose $i=a$, $j\ne a$ and
$T=\{j\}$, of size $1\le\tau$. Hence $c_A(U)=0$ for $1\le\abs U\le\tau+2\le n$, and $A$ has strength
$\tau+2$ by Lemma~\ref{app:char}.

(c) By Lemma~\ref{app:gK}(iv) with $K=\{i,j\}$ and $Q=Q_{1,1}$ (the trapezoid rule),
$\hat I^{\mathrm T}_{ij}-I_{ij}=\sum_{T\supseteq\{i,j\},\ \abs T\ge4}m(T)\,e_{1,1}(\abs T-1)$, and
$e_{1,1}(k-1)=\frac{k-3}{2(k-1)}$ by Theorem~\ref{app:beyond}(ii). For Simpson's rule write
$\hat I^{\mathrm S}_{ij}=Q_{\mathrm S}[g_{ij}]+\frac23\bigl(\hat g_{ij}(A)-g_{ij}(\frac12)\bigr)$, with
$Q_{\mathrm S}$ as in the proof of Proposition~\ref{app:oa}. By Lemma~\ref{app:gK}(iv) the constant of a
dividend of size $k\ge3$ in $Q_{\mathrm S}[g_{ij}]-I_{ij}$ is
$Q_{\mathrm S}[p^{k-2}]-\frac1{k-1}=e_{\mathrm S}(k-1)$, where
$e_{\mathrm S}(k')=\frac16+\frac43\,2^{-k'}-\frac1{k'}$ for $k'\ge2$; for $k=2$ it is
$Q_{\mathrm S}[1]-1=0$. By Proposition~\ref{app:oa}(c) and its proof, $e_{\mathrm S}(k')=0$ for
$k'\le4$, $e_{\mathrm S}(5)=\frac1{120}$ and $0<e_{\mathrm S}(k')<\frac16$ for $k'\ge5$. This gives the
two error formulas. If $v\in\cV_3$ the first sum is empty. If $A$ has strength $s$ and
$v\in\cV_{\min(s-2,5)}$, the sum in the second formula is empty and
$\hat g_{ij}(A)=g_{ij}(\frac12)$ by (a).

(d) Let $1\le\tau\le5$ and $n\ge\tau+2$. On $\cV_\tau\subseteq\cV_5$ the sum in the error formula of
$\hat I^{\mathrm S}_{ij}$ is empty, so $\hat I^{\mathrm S}_{ij}=I_{ij}$ on $\cV_\tau$ for all pairs if and
only if $\hat g_{ij}(A)=g_{ij}(\frac12)$ on $\cV_\tau$ for all pairs, that is, by (b), if and only if $A$
has strength $\tau+2$. Now let $n\ge6$ and suppose that $\hat I^{\mathrm S}_{ij}$ is exact on $\cV_6$ for
all pairs. It is then exact on $\cV_2$, so $A$ has strength $4$ by what was just proved, and
$c_A(U)=0$ for $\abs U=4$. Let $\abs T=6$, $\{i,j\}\subseteq T$ and $v=\chi_T\in\cV_6$. By
Lemma~\ref{app:gK}(iii), $g_{ij}(p)=4(2p-1)^4$, so $I_{ij}(v)=\frac45$ and
$Q_{\mathrm S}[g_{ij}]=\frac46(1+0+1)=\frac43$; by (a), $\hat g_{ij}(A)=4c_A(T\sm\{i,j\})=0=g_{ij}(\frac12)$.
Hence $\hat I^{\mathrm S}_{ij}-I_{ij}=\frac43-\frac45=\frac8{15}\ne0$, a contradiction.

\emph{One pair.} Let $1\le\tau\le5$. By (a) and (c), on $\cV_\tau$ the error of
$\hat I^{\mathrm S}_{ij}$ is
\[
  \hat I^{\mathrm S}_{ij}-I_{ij}=\tfrac83\sum_{T\ne\{i,j\},\ \abs T\le\tau}\beta_T\,c_A\bigl(T\sd\{i,j\}\bigr),
\]
a linear form in the Walsh coefficients $\beta_T$, $\abs T\le\tau$, which are arbitrary on $\cV_\tau$
(Lemma~\ref{app:walsh}(i)); it vanishes on $\cV_\tau$ if and only if all its coefficients do. For the
example let $n=6$ and $U_0=\{3,4,5,6\}$. The multiplicity of the row $S$ is
$\frac52-\frac12\chi_{U_0}(S)$, so $N_A=\frac52\cdot64=160$ and, for $U\ne\emptyset$,
$\sum_{S\in A}\chi_U(S)=-\frac12\sum_{S\subseteq N}\chi_{U_0}(S)\chi_U(S)=-32\,\iv{U=U_0}$: thus
$c_A(U_0)=-\frac15$ and $c_A(U)=0$ for every other non-empty $U$. Since $T\sd\{1,2\}=U_0$ only for
$T=N$, (a) gives $\hat g_{12}(A)=g_{12}(\frac12)-\frac45\beta_N$. By linearity it suffices to consider
the games $v=\chi_T$. If $T\ne N$ then $\hat g_{12}(A)=g_{12}(\frac12)$ and
$g_{12}(p)=4\iv{T\supseteq\{1,2\}}(2p-1)^{\abs T-2}$ has degree at most $3$
(Lemma~\ref{app:gK}(iii)), so $\hat I^{\mathrm S}_{12}=Q_{\mathrm S}[g_{12}]=I_{12}$. If $T=N$ then
$g_{12}(p)=4(2p-1)^4$, $I_{12}=\frac45$, $\hat g_{12}(A)=-\frac45$ and
$\hat I^{\mathrm S}_{12}=\frac16\bigl(4-\frac{16}5+4\bigr)=\frac45$.

(e) Average Lemma~\ref{app:gK}(iii) with $K=\{i,j\}$ over the rows of $B$. If $v\in\cV_{s'+2}$, only
sets $T\supseteq\{i,j\}$ with $\abs{T\sm\{i,j\}}\le s'$ occur, and $c_B(T\sm\{i,j\})=0$ unless
$T=\{i,j\}$; the term $T=\{i,j\}$ is $4\beta_{\{i,j\}}=g_{ij}(\frac12)$. The last statement follows as
in (c).
\end{proof}

Formula (a) is the alias structure of the contrast estimate of a two-factor interaction in a
two-level design~\citep{hss1999,mee2009}: with a shared array of strength $s$ the estimate $\hat g_{ij}$ is
contaminated only by effects $\beta_T$ with $\abs{T\sd\{i,j\}}>s$, that is, by interactions of order
at least $s+3$ containing the pair, of order at least $s+1$ containing exactly one of $i,j$, and of
order at least $s-1$ containing neither.

\begin{remark}[What the array adds for pairs]\label{app:rem-pairs}
With an array of strength $5$ the Simpson rule $\hat I^{\mathrm S}_{ij}$ has the same exactness class
$\cV_3$ as the trapezoid rule $\hat I^{\mathrm T}_{ij}$, which needs no array; an exactness class
$\cV_4$ requires strength $6$ ($n\ge6$) and an exactness class $\cV_5$ strength $7$ ($n\ge7$), by
Proposition~\ref{app:pairoa}(d). Strength $5$ cannot be lowered: for $n=5$ and the array $A$ of the
$16$ coalitions of even size (strength exactly $4$, $c_A(N)=-1$), the game $v=\chi_{\{3,4,5\}}\in\cV_3$
has $g_{12}\equiv0$, so $I_{12}=0=\hat I^{\mathrm T}_{12}$, whereas $\hat g_{12}(A)=4c_A(N)=-4$ and
$\hat I^{\mathrm S}_{12}=-\frac83$. The two rules differ outside
$\cV_3$. On $\cV_4$,
\[
  \hat I^{\mathrm T}_{ij}-I_{ij}=\tfrac16\sum_{T\supseteq\{i,j\},\ \abs T=4}m(T),\qquad
  \hat I^{\mathrm S}_{ij}-I_{ij}=\tfrac83\sum_{\abs T=4,\ T\cap\{i,j\}=\emptyset}\beta_T\,c_A\bigl(T\cup\{i,j\}\bigr)
\]
for an array of strength $5$: the first is $e_{1,1}(3)=\frac16$ times the total of the order-$4$
dividends containing the pair, and in the second only sets $T\ne\{i,j\}$ with $\abs T\le4$ and
$\abs{T\sd\{i,j\}}\ge6$ contribute, which are the sets of size $4$ disjoint from the pair (there are
none if $n=5$, and the sum is then empty). Thus the
trapezoid error involves only dividends that contain the pair, whereas the Simpson error is an
alias of interactions that contain neither player. In particular, if $i$ is a null player then
$g_{ij}\equiv0$ and $\hat I^{\mathrm T}_{ij}=0=I_{ij}$, while $\hat I^{\mathrm S}_{ij}=\frac23\hat g_{ij}(A)$
does not vanish in general (for the game $\chi_T$ and a set $U=T\cup\{i,j\}$ of size $6$ with
$c_A(U)\ne0$ it equals $\frac83c_A(U)$; for the $256\times16$ array of
Online Appendix~1, $c_A(U)=\pm\frac12$ for $448$ of the $8008$ sets $U$ of size $6$ and
$c_A(U)=0$ for the others, so that the value is $\pm\frac43$ for these sets;
computer count, Online Appendix~1). We make no claim about which of the
two rules has the smaller error on a given game outside $\cV_3$.
\end{remark}

ArraySHAP's pair index of Section~\ref{sec:int-pairs} adjusts the array estimate
$\hat I^{\mathrm S}_{ij}$ so that the indices of each feature add up as
Proposition~\ref{app:split}(b) requires; the adjustment is an orthogonal projection.

\begin{lemma}[The row-sum adjustment]\label{app:rowsum}
Let $n\ge3$, let $\hat I=(\hat I_{ij})$ be a symmetric $n\times n$ matrix with zero diagonal, and let
$\theta\in\RR^n$. Put
\[
  r_i=\theta_i-\sum_{j\ne i}\hat I_{ij},\qquad r=\sum_ir_i,\qquad
  \delta_i=\frac1{n-2}\Bigl(r_i-\frac r{2(n-1)}\Bigr),
\]
and $\tilde I_{ij}=\hat I_{ij}+\delta_i+\delta_j$ for $i\ne j$, $\tilde I_{ii}=0$. Let $\mathcal M_\theta$
be the affine space of the symmetric $n\times n$ matrices with zero diagonal and row sums
$\theta_1,\dots,\theta_n$, with the inner product $\langle X,Y\rangle=\sum_{i<j}X_{ij}Y_{ij}$.
\begin{enumerate}
\item[(i)] $\tilde I\in\mathcal M_\theta$, and $\delta$ is the only vector $\delta'\in\RR^n$ for
which the matrix with the entries $\hat I_{ij}+\delta'_i+\delta'_j$ ($i\ne j$) and a zero diagonal
lies in $\mathcal M_\theta$.
\item[(ii)] $\tilde I$ is the orthogonal projection of $\hat I$ onto $\mathcal M_\theta$: for every
$J\in\mathcal M_\theta$,
\[
  \sum_{i<j}\bigl(\tilde I_{ij}-J_{ij}\bigr)^2=\sum_{i<j}\bigl(\hat I_{ij}-J_{ij}\bigr)^2-\sum_{i<j}(\delta_i+\delta_j)^2 .
\]
So $\tilde I$ is the point of $\mathcal M_\theta$ nearest to $\hat I$, and $\tilde I=\hat I$ if
$\hat I\in\mathcal M_\theta$.
\end{enumerate}
With $\theta_i=g_i(1)-g_i(0)$, the matrix of the pairwise indices $I_{ij}$ lies in $\mathcal M_\theta$
(Proposition~\ref{app:split}(b)): the adjustment never increases the summed squared error of pair
estimates, and it leaves exact ones unchanged.
\end{lemma}
\begin{proof}
(i) The row sums of the matrix $(\delta'_i+\delta'_j)_{i\ne j}$ are
$\sum_{j\ne i}(\delta'_i+\delta'_j)=(n-2)\delta'_i+\sum_l\delta'_l$, and the adjusted matrix lies in
$\mathcal M_\theta$ if and only if they equal $r_1,\dots,r_n$. Summing these $n$ equations gives
$(2n-2)\sum_l\delta'_l=r$, so $\sum_l\delta'_l=\frac r{2(n-1)}$ and, as $n\ge3$,
$\delta'_i=\frac1{n-2}\bigl(r_i-\frac r{2(n-1)}\bigr)=\delta_i$. Conversely, we have
$\sum_i\delta_i=\frac1{n-2}\bigl(r-\frac{nr}{2(n-1)}\bigr)=\frac r{2(n-1)}$, hence
$\sum_{j\ne i}(\delta_i+\delta_j)=(n-2)\delta_i+\sum_l\delta_l=r_i$, and the row sums of $\tilde I$ are
$\theta_i$.

(ii) Let $J\in\mathcal M_\theta$ and $D_{ij}=\tilde I_{ij}-J_{ij}$; by (i) the row sums of $D$
vanish, so $\sum_{i<j}D_{ij}(\delta_i+\delta_j)=\sum_i\delta_i\sum_{j\ne i}D_{ij}=0$, and therefore
\[
  \sum_{i<j}\bigl(\hat I_{ij}-J_{ij}\bigr)^2=\sum_{i<j}\bigl(D_{ij}-\delta_i-\delta_j\bigr)^2
  =\sum_{i<j}D_{ij}^2+\sum_{i<j}(\delta_i+\delta_j)^2 .
\]
The matrices $D$ of this form are the differences of points of $\mathcal M_\theta$, so
$\hat I-\tilde I$ is orthogonal to $\mathcal M_\theta$ and $\tilde I$ is the orthogonal projection.
If all $r_i$ vanish then all $\delta_i$ vanish. The last statement is (ii) with $J_{ij}=I_{ij}$, whose
row sums are $g_i(1)-g_i(0)$ by Proposition~\ref{app:split}(b).
\end{proof}

For $i\ne j$ the \emph{pairwise Shapley interaction index} \citep{grabisch1997}, axiomatized by
\citet{grabischroubens1999}, has the M\"obius form \citep{grabisch1997}
$I_{ij}(v)=\sum_{T\supseteq\{i,j\}}\dfrac{m(T)}{\abs T-1}$.

\begin{corollary}[Interaction index from end layers]\label{app:sii}
Let $a,b\ge1$, $t=a+b+1\le n$, and for $i\ne j$ let
$g_{ij}(p)=\sum_{T\supseteq\{i,j\}}m(T)p^{\abs T-2}$. Then $I_{ij}(v)=\int_0^1g_{ij}$, the number
$\hat I_{ij}(v)=Q_{a,b}[g_{ij}]$ is a linear combination of the values $v(S)$ with $\abs S\le a+1$ or
$\abs S\ge n-b-1$, and $\hat I_{ij}(v)=I_{ij}(v)$ for all $v\in\cV_{a+b+1}$. In particular the
coalitions $D(2,2)$ of the rule $H(2,2)$ give all pairwise interaction indices exactly on $\cV_3$.

This is best possible on these coalitions: if $n\ge a+b+4$, no linear combination of the values
$v(S)$ with $\abs S\le a+1$ or $\abs S\ge n-b-1$ equals $I_{ij}$ on $\cV_{a+b+2}$. (For $n\le a+b+3$
these are all the coalitions.) In particular, for $n\ge6$ the coalitions $D(2,2)$ do not determine
the pairwise indices on $\cV_4$.
\end{corollary}
\begin{proof}
$\int_0^1p^{k-2}\dd p=\frac1{k-1}$ gives $I_{ij}=\int_0^1g_{ij}$. As in Lemma~\ref{app:owen}, with
$\Delta_{ij}v(S)=v(S\cup\{i,j\})-v(S\cup i)-v(S\cup j)+v(S)=\sum_{T\supseteq\{i,j\}}m(T)\iv{T\sm\{i,j\}\subseteq S}$
for $S\subseteq N\sm\{i,j\}$, we have $g_{ij}(p)=\EE[\Delta_{ij}v(S_p)]$, where now $S_p$ is a $p$-random
subset of $N\sm\{i,j\}$. For such $S$ put $S'=N\sm(S\cup\{i,j\})$; then
$\Delta_{ij}v^*(S)=-\bigl[v(S')-v(S'\cup j)-v(S'\cup i)+v(S'\cup\{i,j\})\bigr]=-\Delta_{ij}v(S')$, hence
$g_{ij}[v^*](p)=-g_{ij}[v](1-p)$. Therefore
$g_{ij}^{(k)}(0)=k!\sum_{T\supseteq\{i,j\},\abs T=k+2}m_v(T)$ depends only on coalitions of size at most
$k+2$, and $g_{ij}^{(k)}(1)=-(-1)^kk!\sum_{T\supseteq\{i,j\},\abs T=k+2}m_{v^*}(T)$ only on coalitions of
size at least $n-k-2$ (as in Lemma~\ref{app:deriv}); $Q_{a,b}$ uses $k<a$ at $0$ and $k<b$ at $1$. If
$v\in\cV_{a+b+1}$ then $\deg g_{ij}\le a+b-1$ and $Q_{a,b}[g_{ij}]=\int_0^1g_{ij}$ by
Lemma~\ref{app:quad}(i). For $D(2,2)$ take $a=b=1$.

\emph{Sharpness.} Let $n\ge a+b+4$. By symmetry we may take $\{i,j\}=\{1,2\}$. Let
$N''=N\sm\{1,2,3,4\}$, $\abs{N''}=n-4$, and
\begin{align*}
  h(s)&=\prod_{l=0}^{a-1}(s-l)\prod_{l=n-b-3}^{n-4}(s-l),\\
  w(S)&=\bigl(x_1(S)-x_3(S)\bigr)\bigl(x_2(S)-x_4(S)\bigr)\,h(\abs{S\cap N''}).
\end{align*}
Then $w$ is a polynomial of degree at most $a+b+2$ in $x$, so $w\in\cV_{a+b+2}$. If $w(S)\ne0$ then
$S$ contains exactly one of the players $1,3$ and exactly one of $2,4$, so $\abs{S\cap N''}=\abs S-2$;
if $\abs S\le a+1$ this number lies in $\{0,\dots,a-1\}$, and if $\abs S\ge n-b-1$ it lies in
$\{n-b-3,\dots,n-4\}$, and in both cases $h$ vanishes. So $w$ vanishes on all coalitions of size at
most $a+1$ or at least $n-b-1$. For $S\subseteq N\sm\{1,2\}$,
\begin{align*}
  \Delta_{12}w(S)&=h(\abs{S\cap N''})\bigl[(1-x_3)(1-x_4)+(1-x_3)x_4+x_3(1-x_4)+x_3x_4\bigr](S)\\
  &=h(\abs{S\cap N''}),
\end{align*}
and under $S_p$ the variable $\abs{S_p\cap N''}$ is binomial $(n-4,p)$, so
\[
  I_{12}(w)=\int_0^1\EE\bigl[h(\abs{S_p\cap N''})\bigr]\dd p=\frac1{n-3}\sum_{s=0}^{n-4}h(s)=\frac1{n-3}\sum_{s=a}^{n-b-4}h(s).
\]
The last range is non-empty because $n\ge a+b+4$, and all its terms have the sign $(-1)^b$. Hence
$I_{12}(w)\ne0$ although $w$ vanishes on the coalitions in question.
\end{proof}